\documentclass{article}
\usepackage[T1]{fontenc}
\usepackage{microtype,graphicx,booktabs,multirow}
\usepackage{hyperref}
\usepackage{xurl,placeins}

\newif\ifdevelopmenthistoryinbody
\developmenthistoryinbodyfalse
\usepackage[preprint]{icml2027}
\newcommand{\preprintdate}{21 December 2026}
\makeatletter
\renewcommand{\ICML@preprint}{\textit{Preprint. \preprintdate.}}
\makeatother
\newcommand{\codeurl}{https://github.com/absentia-labs/relational-distillation}
\newcommand{\codelabel}{\texttt{github.com/absentia-labs/\allowbreak
  relational-distillation}}
\newcommand{\codetag}{v1.0}
\hypersetup{pdfsubject={Preprint}}
\usepackage{amsmath,amssymb,mathtools,amsthm}
\usepackage{algorithm,algorithmic}
\usepackage{longtable,array}
\usepackage[capitalize,noabbrev]{cleveref}
\newcommand{\R}{\mathbb R}
\newcommand{\E}{\mathbb E}
\newcommand{\norm}[1]{\left\lVert #1\right\rVert}

\newcommand{\off}{\operatorname{off}}
\newcommand{\diag}{\operatorname{diag}}
\newcommand{\tr}{\operatorname{tr}}

\newcommand{\clip}{\operatorname{clip}}

\newcommand{\argmin}{\operatorname*{arg\,min}}
\newcommand{\argmax}{\operatorname*{arg\,max}}
\newtheorem{theorem}{Theorem}
\newtheorem{proposition}{Proposition}

\newtheorem{corollary}{Corollary}
\icmltitlerunning{Correspondence, Not Similarity}
\begin{document}
\twocolumn[
\icmltitle{Correspondence, Not Similarity:\texorpdfstring{\\}{ }What Transfers in Relational Distillation}
\begin{icmlauthorlist}
\icmlauthor{Fariborz Taherkhani}{abs}
\icmlauthor{Rohola Zandie}{abs}
\icmlauthor{Farhan Khodaee}{abs}
\end{icmlauthorlist}
\vskip 0.07in
{\centering\small Code and data: \href{\codeurl}{\codelabel}\par}
\icmlaffiliation{abs}{Absentia Labs}
\icmlcorrespondingauthor{Fariborz Taherkhani}{fariborztaherkhani@gmail.com}
\icmlkeywords{molecular representation learning, relational distillation, tabular foundation models, transfer learning, evaluation}
\vskip 0.3in
]
\printAffiliationsAndNotice{}
\begin{abstract}
Relational distillation trains a student to reproduce a teacher's pairwise
similarities. Gains are usually measured against supervision alone,
conflating three ingredients: a relational penalty, a specific
teacher--student correspondence, and a teacher worth distilling. We separate
them with a fixed readout: frozen MiniMol similarities distilled into a
supervised CheMeleon encoder, every arm scored identically by TabPFN. A
conditional local risk decomposition ranks donor assignments only by teacher
mismatch projected through supervised curvature; where that projection
annihilates same-molecule mismatch, identity is optimal. Three controls test
this on 58 benchmark tasks and nine ExpansionRx transfer endpoints, five
paired repetitions. Against validation-selected ordinary adaptation, real
correspondence improves 42--45/58 task means and cuts primary-scale transfer
error by 1.2--1.3\%. Cycle-matched random guidance improves 26/58, last of
seven transfer arms: the gain needs the correspondence, not the penalty. No
cohort or scale resolves structural reassignment ahead of same-molecule
guidance, as predicted. Both guided arms close only 18--39\% of the
primary-cohort gap to the frozen teacher, the strongest arm. The question is
whether the correspondence is real, not the molecule.
\end{abstract}

\section{Introduction}
\label{sec:intro}
Molecular property prediction increasingly pairs a pretrained
representation with a predictor fitted to scarce assay labels: CheMeleon
learns graph representations from classical descriptors
\citep{burns2025chemeleon}, and recent work feeds molecular encoders to
tabular foundation models
\citep{benhicham2026tfm,banaszewski2026monroe}.
A representation intervention must then be evaluated under a matched
downstream procedure, since changing the predictor, feature budget or
context can change the conclusion.

Relational distillation is one such intervention. It encourages a student
to reproduce similarities between teacher examples
\citep{park2019rkd,tung2019similarity}, including in molecular learning
\citep{zhou2025mmfrl}. When such a method improves on supervised training,
the improvement is usually attributed to the transferred relational
knowledge. That attribution bundles three separable ingredients:

\begin{enumerate}
\itemsep0pt
\item a quadratic penalty on the student's pairwise geometry, which
  shrinks the supervised estimate whatever its target;
\item a \emph{correspondence} fixing which teacher example supplies each
  student input's relational target;
\item the teacher itself, which may simply be the better representation.
\end{enumerate}

Separating them requires controls that change one ingredient at a time.
Permuting teacher rows holds the teacher bank and its Gram spectrum fixed
while changing correspondence, isolating (2) from (3) --- but a permutation
also changes combinatorial structure, and a single long cycle is not
comparable to a near-involution. Conjugating the fixed assignment by a
uniform relabeling preserves its cycle type exactly while scrambling
molecular identity, removing that confound.

We therefore ask three questions, each answered by one contrast under an
identical readout.
\textbf{(Q1) Does the relational penalty need a correspondence at all,
or is it acting as a generic regularizer?}
Compare structure-assigned donors against a cycle-matched random
correspondence.
\textbf{(Q2) Does reassigning donors by structural similarity improve on
using each molecule's own teacher vector?}
Compare structural reassignment against same-molecule guidance.
\textbf{(Q3) Is distilling the teacher better than using the teacher
directly?}
Compare every adapted encoder against the frozen teacher's own features.

The theory makes these questions falsifiable rather than exploratory.
A conditional local risk decomposition (\cref{thm:risk}) shows that all
donor assignments share one variance-reduction term and are ranked solely
by teacher mismatch projected through supervised curvature and the
prediction metric. Matching teacher spectra cannot discriminate assignments
at all, and maximizing donor similarity need not minimize that projected
mismatch. Where the projection annihilates
same-molecule mismatch, that assignment attains the minimum, so the
decomposition predicts Q2's answer: reassignment cannot reduce risk below
identity in this model. A companion
identity (\cref{thm:cycle}) gives the exact mean target of a random donor
cycle and shows it is near-constant, so the penalty reduces to the frame
potential of \cref{eq:frame-potential}---which is why a random control can
still help and must not be read as a null condition.

We test all three on a pipeline held fixed end to end. Cosine-Gram
guidance flows from frozen MiniMol \citep{minimol2025} into a supervised
CheMeleon encoder; every adapted encoder exports its native
2,048-dimensional features to the same TabPFN procedure, with no teacher
at inference. The evaluation spans 58 benchmark tasks (30 MoleculeACE,
28 Polaris/TDC) and nine held-out ExpansionRx endpoints, five paired
repetitions each, and 2,563 TabPFN fits.

The answers are consistent across both evaluations and both scoring
scales. Guidance with a real correspondence improves 42--45 of 58 task means
over validation-selected ordinary adaptation and reduces transfer error by
1.2--1.3\% on the primary scale; cycle-matched random guidance improves 26
and scores last of the seven
transfer arms, so the benefit is not attributable to the penalty alone (Q1).
Structural reassignment is never resolved ahead of same-molecule guidance---no
cohort or scale separates the two with an interval excluding zero---and it
loses 34 of 58 benchmark tasks to it, as predicted (Q2). Both close only
18--39\% of the primary-cohort gap to the frozen teacher, which leads every
arm and is ahead of structural guidance by margins excluding zero on both
scales (Q3).

We contribute four things. A risk decomposition that ranks correspondences
by projected teacher mismatch and exactly characterizes the random-cycle
control. A control design that separates penalty, correspondence and
teacher, one ingredient at a time. A closed form that makes the
decomposition's own ranking variable measurable on the executed banks in
$O(nd^2+d^3)$, so the mechanism is tested and not only its consequence---and
cheaply enough to screen a correspondence in seconds rather than train it.
And answers to all three questions at scale, consistent across both
evaluations and both scoring scales. We claim no new state of the art: the
simplest use of the teacher beats distilling it---that is the finding, not a
shortfall.

\section{Related Work}
\label{sec:related}
\paragraph{Relational distillation and regularization.}
Our objective belongs to established relation-transfer methods:
probabilistic transfer \citep{passalis2018pkt}, distance and angle matching
\citep{park2019rkd}, instance-correlation and relationship-graph matching
\citep{peng2019cckd,liu2019irg}, and similarity-preserving distillation
\citep{tung2019similarity}, which normalizes a Gram's rows where we
normalize feature rows before forming one. Distillation also has known
connections to spectral regularization and bias--variance tradeoffs
\citep{mobahi2020selfdistillation,menon2021distillation,das2023noise}.
Unlike randomly initialized teachers \citep{sarnthein2023random}, our
random control permutes a trained teacher's fixed vectors; the local risk
result specializes classical regularization and is not a general theory of
distillation.

\paragraph{Molecular teacher transfer.}
MMFRL transfers relational information from auxiliary modalities into
molecular encoders \citep{zhou2025mmfrl}, and GLACIER already distills
fixed MiniMol and MolFormer embeddings through projected contrastive
objectives \citep{nguyen2026glacier}: neither molecular relational
learning nor using MiniMol as a teacher is new. Our intervention reassigns
whole-molecule teacher identities with the teacher bank and the downstream
prediction procedure held fixed. ``Structure'' here means a 2D Morgan
fingerprint, never conformer coordinates.

\paragraph{Correspondence and downstream prediction.}
Kernel alignment \citep{cortes2012alignment,kornblith2019cka}, graph
matching \citep{vogelstein2015faq} and Gromov--Wasserstein learning
\citep{xu2019gromov} compare or optimize pairwise geometry; our assignment
instead maximizes individual state--donor similarities, and the two
criteria need not agree. Molecular in-context prediction with TabPFN
\citep{hollmann2025tabpfn,tabpfn35_2026} is
established \citep{benhicham2026tfm,banaszewski2026monroe,lee2026molpair},
and we assess encoder adaptation within it. \Cref{app:related} gives the broader literature, objective-level
comparisons and the distinction between prior methods and executed
baselines.

\section{Method and Controlled Comparisons}
\label{sec:method}
\begin{figure*}[t]
\centering
\includegraphics[width=0.80\textwidth]{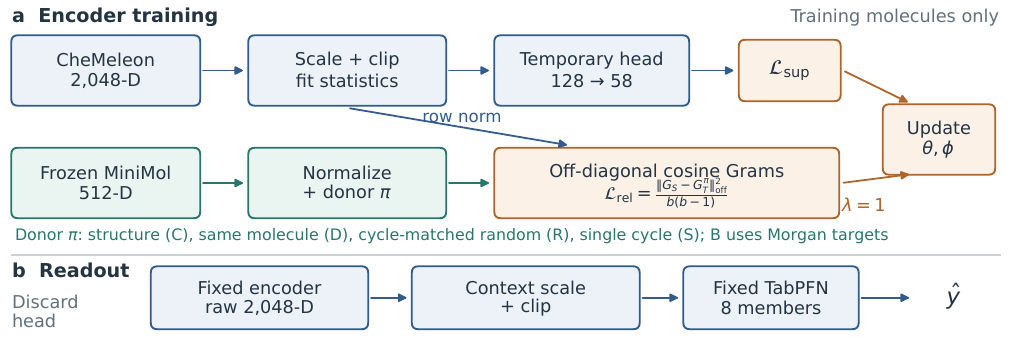}
\caption{Encoder adaptation and downstream evaluation. A temporary
multi-task head supplies label supervision; frozen teacher vectors define
cosine-similarity targets. After adaptation the native features feed an
identical TabPFN procedure for every arm, and ExpansionRx labels enter only
the downstream context.}
\label{fig:method}
\end{figure*}

The intervention adds a relational penalty during shared supervised
encoder adaptation. Teacher vectors, donor assignments and training
normalizers are fixed before adaptation; the final predictor is fitted
after the encoder has been frozen. \Cref{fig:method} is the pipeline and
\cref{tab:arms} the key to the arm letters used throughout.

\subsection{Shared Supervised Adaptation}
Let $x_i$ denote one of $n$ unique eligible training molecular states,
and $f_\theta(x_i)\in\R^{2048}$ the CheMeleon representation. The
original directed bond message-passing network and mean atom pooling
retain 8,714,240 encoder parameters. Guidance adds no trainable
alignment module; its Gram matrices compare 2,048-dimensional student
and 512-dimensional teacher rows directly. An
encoder-training normalization, fixed at initialization using eligible
training states, gives
\begin{equation}
 z_i=\clip\!\left((f_\theta(x_i)-\mu_0)/s_0,-6,6\right).
 \label{eq:normalization}
\end{equation}
A temporary
$2048\to128\to T$ ReLU head predicts $T=58$ tasks, comprising regression
and binary classification. Regression labels are standardized using the
eligible training labels for each task; standard deviations have a
$10^{-3}$ floor.

To balance tasks and handle repeated measurements, let $c_{it}$ be the
number of labels for state $i$ and task $t$, $\bar y_{it}$ their mean, and
$N_t=\sum_i c_{it}$. A uniform state minibatch $I$ of size $b$ uses
\begin{equation}
 \widehat{\mathcal L}_{\rm sup}
 =\frac{n}{bT}\sum_{i\in I}\sum_{t=1}^T
 \frac{c_{it}}{N_t}\ell_t(h_\phi(z_i)_t,\bar y_{it}),
 \label{eq:supervision}
\end{equation}
where $\ell_t$ is squared error or binary cross-entropy with logits.
Missing labels have $c_{it}=0$. Compression of repeated regression labels
changes the objective by a parameter-independent within-state variance
term, and preserves its gradients (\cref{app:compression}).

\subsection{Teacher Assignment and Guidance}
Let $v_i\in\R^{512}$ be the frozen MiniMol vector for $x_i$. Feature-wise
standardization and clipping use only the eligible training bank.
The normalized vector $u_i$ is obtained by dividing by the larger of its
Euclidean norm and $10^{-6}$. Student vectors
$a_i=z_i/\max(\norm{z_i}_2,10^{-6})$ use the same row-normalization rule.

For chirality-aware, radius-two, 2,048-bit Morgan fingerprints $m_i$
\citep{rogers2010ecfp}, computed with RDKit \citep{rdkit},
define Tanimoto similarity $s_{ij}$. The structure assignment solves
\begin{equation}
 \pi_C=\argmax_{\substack{\pi\ \mathrm{bijection}\\\pi(i)\ne i}}
       \sum_{i=1}^{n}(s_{i,\pi(i)}-\eta_{i,\pi(i)}) .
 \label{eq:assignment}
\end{equation}
Here $\eta_{ij}$ are fixed uniform tie-breaking draws from
$[0,10^{-10}]$, solved by linear assignment: one donor per state, every
donor used once, structure only and no activity labels. Across the five training populations, mean donor Tanimoto is
0.608--0.611, compared with 0.116--0.117 for the random control. The random control $\pi_S$ is a seeded random cyclic permutation,
and the same-molecule control uses $\pi_D(i)=i$. Saved permutations confirm S has one cycle,
whereas 80.2--80.7\% of C states belong to reciprocal pairs. Thus C--S
also changes cycle structure.

The cycle-matched control R removes that confound. For each repetition we
draw a uniform state relabeling $\sigma$ and use
$\pi_R=\sigma\circ\pi_C\circ\sigma^{-1}$, which is conjugate to $\pi_C$ and
therefore has exactly its cycle type, while the molecular identity of every
donor is randomized. The randomization is recorded before fitting and
similarity never selects or redraws it; realized donor Tanimoto for R
matches the random control rather than C. \Cref{app:cycle} derives its exact mean target; \cref{sec:q1} reports
it.
C's motivation is to retain chemically nearby teacher information while
changing its identity; under an additional teacher-smoothness assumption,
high donor similarity bounds deviation from same-molecule guidance
(\cref{eq:perturbation}) without implying lower prediction error.

We match off-diagonal cosine similarities:
\begin{equation}
 \widehat{\mathcal L}_{\pi}
 =\frac{1}{b(b-1)}
 \sum_{\substack{i,j\in I\\i\ne j}}
 \big(a_i^\top a_j-u_{\pi(i)}^\top u_{\pi(j)}\big)^2 .
 \label{eq:gram}
\end{equation}
We optimize $\widehat{\mathcal L}_{\rm sup}
+\lambda\widehat{\mathcal L}_{\pi}$, with $\lambda=1$ in the main
benchmark and transfer studies. The direct-structure control replaces
$u_{\pi(i)}^\top u_{\pi(j)}$ by $s_{ij}$. The teacher remains fixed. Spectrum preservation holds for the full teacher bank,
not necessarily a minibatch (\cref{prop:alignment,prop:batch}).

\begin{table}[t]
\centering
\caption{The nine encoder conditions, in eight rows: F1 and F3 differ only
in learning rate. All feed one TabPFN recipe, T on transfer only
(\cref{app:protocol}). The last column marks the question each arm answers
by its contrast with C, the reference arm every question is asked against.}
\label{tab:arms}
\small
\begin{tabular}{@{}llc@{}}
\toprule
Arm & Adaptation target & Role\\
\midrule
C0 & Frozen CheMeleon & Q3\\
T & Frozen MiniMol, native 512-d & Q3\\
F1/F3 & Ordinary supervision, two rates & Q3\\
C & Structure-assigned MiniMol similarities & reference\\
D & Same-molecule MiniMol similarities & Q2\\
R & Cycle-matched random reassignment & Q1\\
S & Random single-cycle reassignment & Q1\\
B & Direct Morgan--Tanimoto similarities & context\\
\bottomrule
\end{tabular}
\end{table}

\subsection{Matched Downstream Prediction}
Every trained arm starts from the same foundation checkpoint.
F3, C, S, B and the transfer control D use paired initial heads,
minibatch orders and peak
encoder/head learning rates of $3\cdot10^{-4}/9\cdot10^{-4}$.
F1 uses one third of these rates. Training runs for 20 epochs of a
30-epoch cosine schedule with two warmup epochs. We discard the
temporary head and export the raw native features.

For each task, a fresh scaler fitted to its downstream training context
standardizes the raw features, clips to $[-6,6]$, and supplies them to a
fixed TabPFN v3.5 eight-member predictor
\citep{hollmann2025tabpfn,tabpfn35_2026}. All arms receive the same
task-specific context labels, full feature width, feature-coverage rule
and predictor seed. TabPFN has no role in encoder backpropagation, and the teacher is absent
at inference. The fixed readout isolates the complete adaptation
intervention under this predictor, not a predictor-independent measure of
representation quality.
\Cref{app:architecture} gives message-passing equations, normalization
populations, and the full executed algorithm.

\section{When Can Relational Guidance Improve Prediction?}
\label{sec:theory}
The relevant question is how a relation target interacts with supervised
estimation and a prediction task. We analyze this interaction in a fixed
local model, then connect it to the nonlinear objective. The analysis
specializes classical quadratic regularization and local sensitivity
\citep{hoerl1970ridge,koh2017influence}; it does not assume that a smaller
distillation loss guarantees a better TabPFN predictor.

\subsection{What the Random-Donor Control Preserves}
\label{sec:cycle}
Random reassignment does not remove the relational penalty: the
full-bank spectrum is unchanged while the correspondence changes. S's
exact randomization links each state to its successor in a uniform
ordering, a uniform single $n$-cycle.

Let $A\in\R^{n\times2048}$ and $U\in\R^{n\times512}$ collect the
row-normalized student and teacher vectors of \cref{sec:method}, let
$\off(\cdot)$ zero a matrix's diagonal, let $G_\pi$ have entries
$u_{\pi(i)}^\top u_{\pi(j)}$ and write
$\mathcal L_\pi(A)=\|\off(AA^\top-G_\pi)\|_F^2/m$ for the full-bank
guidance loss under assignment $\pi$. Let $G=UU^\top$,
$\rho_i=\sum_{j\ne i}G_{ij}$,
$T_G=\sum_i\rho_i$, $m=n(n-1)$, and $\mu=T_G/m$.

\begin{theorem}[Mean target of a random donor cycle]
\label{thm:cycle}
For $n\ge3$, fixed $A,U$, and a uniform single $n$-cycle $\pi$,
the mean off-diagonal target is
\begin{equation}
 \bar G^{\rm cyc}_{ij}
 =\E_\pi G_{\pi(i),\pi(j)}
 =\frac{T_G-\rho_i-\rho_j}{(n-1)(n-2)},\quad i\ne j.
 \label{eq:cycle-mean}
\end{equation}
Set its diagonal to zero. Then
\begin{equation}
 \E_\pi\mathcal L_\pi(A)
 =\frac{\|\off(AA^\top)-\bar G^{\rm cyc}\|_F^2}{m}+c_U,
 \label{eq:cycle-risk}
\end{equation}
where $c_U=(\|\off G\|_F^2-\|\bar G^{\rm cyc}\|_F^2)/m\ge0$
is independent of $A$. For teacher rows of norm at most one,
$|\bar G^{\rm cyc}_{ij}-\mu|\le4/(n-2)$.
\end{theorem}

The approximation to a constant has an exact bank-specific diagnostic.
Let $r_i=\rho_i/(n-1)$ be each state's off-diagonal teacher row mean and
$s_{\rm row}^2=n^{-1}\sum_i(r_i-\mu)^2$. Then
\begin{equation}
 \left[\frac1m\sum_{i\ne j}(\bar G^{\rm cyc}_{ij}-\mu)^2\right]^{1/2}
 =\frac{\sqrt2\,s_{\rm row}}{\sqrt{(n-1)(n-2)}}.
 \label{eq:cycle-rms}
\end{equation}
Thus the cycle and unrestricted-permutation mean targets coincide exactly
if and only if the teacher row means are equal. This concerns target
\emph{means}, not the variation of a realized cycle. Under an unrestricted
uniform permutation the mean is exactly $\mu$. If student rows have unit
norm, its expected loss, up to a constant, is
\begin{equation}
 \frac{\|A^\top A\|_F^2-2\mu\|\textstyle\sum_i a_i\|_2^2}{m}.
 \label{eq:frame-potential}
\end{equation}
The first term is the classical frame potential
\citep{benedetto2003frames}; the second acts on the representation centroid.
The random control thus carries a geometric regularization without any
molecule-specific correspondence.
The identities concern a \emph{fixed} student averaged over assignments.
S trains with one fixed cycle, so they do not identify the loss at its
assignment-dependent trained solution. Proofs and exhaustive small-bank
checks appear in \cref{app:cycle}.

\subsection{From Molecular Relations to a Local Estimator}
Let $m=n(n-1)$ and collect the ordered off-diagonal similarities into
\begin{equation}
 r(\theta)=\frac{(a_i(\theta)^\top a_j(\theta))_{i\ne j}}{\sqrt m},
 \qquad t_P=\frac{(u_{\pi(i)}^\top u_{\pi(j)})_{i\ne j}}{\sqrt m}.
 \label{eq:relation-vector}
\end{equation}
Then the full guidance loss is $\|r(\theta)-t_P\|^2$.
Every permutation preserves the teacher spectrum and $\|t_P\|$.
These invariances alone do not determine predictive risk
(\cref{prop:alignment,prop:gram-insufficiency}).

For $v\in\R^p$, use $r(\theta_{\rm ref}+v)\approx r_0+Jv$
at a fixed reference, with $J\in\R^{m\times p}$.
The parameter vector can include the temporary head; its columns in $J$
are zero. Consider the following explicit quadratic statistical model:
\begin{equation}
 \widehat v_P=\argmin_v
 \frac12\|v-v_*\|_H^2-\xi^\top(v-v_*)
 +\frac\alpha2\|Jv-b_P\|^2,
 \label{eq:quadratic-model}
\end{equation}
where $\alpha\ge0$, $H\succ0$, $b_P=t_P-r_0$, $\E\xi=0$, and
$\operatorname{Cov}(\xi)=\sigma^2H$. All matrices, targets and assignments
are fixed independently of this observation noise. Here $v_*$ is the
noise-free supervised parameter, and $\|w\|_H^2=w^\top Hw$.
The coefficient $\alpha=2\lambda$ matches the full squared guidance loss.
The noise condition holds for full-rank homoscedastic linear least squares;
it is an assumption for neural adaptation.

Let $Q=\E_x[\ell(x)\ell(x)^\top]\succeq0$ describe a fixed linear
prediction problem with error $\ell(x)^\top(\widehat v_P-v_*)$.
It may describe a shifted input population. Define
\begin{equation}
 \begin{split}
 V&=JH^{-1/2},\quad K=V^\top V,\quad S_\alpha=(I+\alpha K)^{-1},\\
 M&=H^{-1/2}QH^{-1/2},\quad \delta_P=b_P-Jv_*.
 \end{split}
 \label{eq:theory-definitions}
\end{equation}
Positive definiteness is required on the analyzed parameter subspace;
it is not asserted for the full overparameterized encoder.

\begin{theorem}[Conditional prediction risk]
\label{thm:risk}
Under \cref{eq:quadratic-model}, the expected excess squared prediction
error is exactly
\begin{equation}
 \begin{split}
 \mathcal E_P(\alpha)
 &=\sigma^2\tr(MS_\alpha^2)+\alpha^2\delta_P^\top W_\alpha\delta_P,\\
 W_\alpha&=VS_\alpha MS_\alpha V^\top\succeq0.
 \end{split}
 \label{eq:risk-law}
\end{equation}
Consequently, at the same $\alpha>0$, assignment P improves over P'
if and only if $\delta_P^\top W_\alpha\delta_P<
\delta_{P'}^\top W_\alpha\delta_{P'}$.
\end{theorem}

The first term is identical for all donor assignments. Their ranking is
determined by teacher mismatch after projection through supervised
curvature and the prediction metric. That projection moves with $\alpha$,
so the ranking holds at a weight and not across weights
(\cref{app:theory-checks}). In particular, a difference in
$\ker(V^\top)$ changes neither the fitted local estimator nor its risk.
The teacher spectrum is the same for every assignment, so it cannot
discriminate among them at all; donor Tanimoto does vary across assignments,
but maximizing it is not the same as minimizing this projected mismatch. If
same-molecule guidance has $V^\top\delta_D=0$, reassignment cannot improve
its risk in this model.

\begin{corollary}[Weak guidance and teacher bias]
\label{cor:weak-guidance}
If $\sigma^2\tr(MK)>0$, every fixed donor target improves on ordinary
adaptation for sufficiently small positive $\alpha$, since
\begin{equation}
 \mathcal E'_P(0)=-2\sigma^2\tr(MK)<0.
 \label{eq:weak-guidance}
\end{equation}
For a given $\alpha>0$, improvement holds exactly when
\begin{equation}
 \alpha^2\delta_P^\top W_\alpha\delta_P
 <\sigma^2\tr\{M(I-S_\alpha^2)\}.
 \label{eq:benefit-condition}
\end{equation}
\end{corollary}

This separates noise reduction from teacher bias. Together with
\cref{thm:cycle}, it provides two distinct explanations for a nontrivial
random control: an exact geometric objective identity, and a conditional
statistical shrinkage effect. It does not imply improvement at the
executed weight $\lambda=1$.

\paragraph{Three predictions.}
The decomposition commits to outcomes in advance. \emph{(P1)} At fixed
$\alpha$ the bias term $\alpha^2\delta_P^\top W_\alpha\delta_P$ grows with
projected mismatch, so donors with no molecular relation to their
recipients can violate \cref{eq:benefit-condition} and fall below ordinary
adaptation, despite retaining the frame potential of
\cref{eq:frame-potential}. \emph{(P2)} If $V^\top\delta_D=0$, no
reassignment reduces risk below same-molecule guidance; donor Tanimoto
never enters the criterion. \emph{(P3)} The risk is relative to the
student's own supervised solution, so a better teacher used directly may
still dominate. \Cref{sec:q1,sec:q2,sec:q3} test these in order;
agreement supports the mechanism without verifying its assumptions for
the executed nonlinear pipeline. \Cref{app:theory-risk} gives a finite sufficient interval, modewise optimal
weights, and a counterexample when the noise condition fails.

\subsection{Scope Beyond the Local Model}
For a smooth supervised loss $S$, consider
$S(\theta)+\alpha\|r(\theta)-t_P\|^2/2$.
A local sensitivity result gives
\[
 \theta_P(\alpha)=\theta_0+
 \alpha H_0^{-1}J_0^\top\{t_P-r(\theta_0)\}+O(\alpha^2).
\]
Here $H_0\succ0$ is supervised curvature and $J_0$ the relation Jacobian
at a supervised stationary point. For a differentiable risk $\mathcal R$,
the donor-dependent first-order term is $\alpha c^\top t_P$, with
$c=J_0H_0^{-1}\nabla\mathcal R(\theta_0)$. This is a weighted
\emph{pairwise} assignment criterion; Morgan donor selection instead
optimizes a sum of individual state--donor similarities. The two objectives
need not agree. We never use test-risk gradients to choose donors.

\Cref{app:selection,app:nonlinear} give a fixed-family selection bound,
full nonlinear assumptions, and a quantitative approximation error; the
selection rule is a theoretical extension, not an executed algorithm, and
clipping can violate local smoothness. Equal normalized Grams leave raw
magnitudes unidentified---\cref{prop:gram-insufficiency} constructs
equal-Gram features with different optimal risks---and neither result
guarantees accuracy of the nonlinear TabPFN readout.

\section{Evaluation Design}
\label{sec:design}
\subsection{Development, Benchmark and Transfer}
Three campaigns stand behind the results, named here by their internal
identifiers so the delivered records can be matched to them: the benchmark
study M52, the transfer study M53, and the control study M54 that answers
Q1--Q3.
Later evaluations inherit earlier design decisions: a three-property
development comparison selected the rate and recipe (M48), and M51/M52
change task sharing and readout together, so neither factor is isolated;
\cref{app:history} traces the sequence.

The benchmark study (M52) contains 30 MoleculeACE
\citep{vantilborg2022cliffs} and 28 Polaris/TDC tasks
\citep{polaris2025,huang2021tdc}
(47 regression, 11 classification). Five split seeds are paired with
five encoder initializations; all tasks retain their published test
population, so repetitions are not independent test datasets. Its six arms
are C0, F1, F3, C, S and B; the five that are trained require 25 shared
encoder fits, and the suite requires 1,740
TabPFN fits. The ordinary reference selects F1 or F3 per task by mean validation
normalized MSE/BCE across the five repetitions, before test scoring;
C versus F3 is the same-rate contrast. That validation signal ranks F3 ahead
of both guided arms (\cref{app:readout}), so the selection was not made
against a comparator the signal disfavoured; on test the selected arm
averages 0.6477 MoleculeACE RMSE against fixed F3's 0.6474, and
\cref{tab:cliff-detail} reports C's gains against both.

The transfer study (M53) reuses the five C, F3 and B encoders, trains
five matched D encoders with the original M52 inputs and schedule, and
evaluates four arms on nine endpoints and five seeds (180 TabPFN fits).
As run, M53 omitted the frozen baselines, the random control and
validation selection between ordinary rates; M54 supplies the first two.
Each endpoint's released ExpansionRx training labels enter only as
downstream context and never update the encoder. It is a retrospective
evaluation of a released time split \citep{sheridan2013timesplit} with
project-level prediction locking, not an official blind challenge
submission.

The control study (M54) adds the conditions that answer Q1--Q3 while
changing nothing else: the five existing D checkpoints re-exported onto all
58 benchmark tasks, five cycle-matched R encoders trained and evaluated on
both suites, and frozen CheMeleon and MiniMol features on the nine transfer
endpoints (643 unique new TabPFN fits). Contexts, scalers, TabPFN build,
predictor seed and scoring definitions are those of M52/M53; prior
predictions and the ordinary arms' validation selections are inherited, not
refitted. Frozen conditions are deterministic and reuse one fit per endpoint. Immutable test locks preceded any new scoring.

\subsection{Data Boundaries and Exposure}
Shared encoder adaptation excludes any state, connectivity parent or
scaffold appearing in any task's official test set or the
seed-specific validation sets. A state is excluded entirely when any canonical alias intersects a
blocked set. Teacher statistics and donors use only the surviving
encoder-training states.

Each M52 TabPFN context retains the task's official fit rows, which
preserves the original within-task split properties and differs from the
stricter shared-encoder boundary. \Cref{sec:limits,app:protocol} account
for the remaining exposure: inspected prior scores, the preparation
script's use of held-out identities, and archived development identities
intersecting 48 task test populations.

ExpansionRx \citep{expansionrx2026} is a released ADMET dataset of nine
drug-discovery endpoints---lipophilicity, kinetic solubility, two
microsomal clearance assays, two Caco-2 permeability measures and three
protein- and tissue-binding endpoints (\cref{app:transfer-metric})---split
by time. It
contains 5,326 released training and 2,282 test rows.
No test connectivity parent overlaps the M52 inventory, and the
test-parent exclusion removes no ExpansionRx training rows. The
additional scaffold-disjoint diagnostic contains 1,649 test rows.
Endpoint contexts contain
222--5,128 labeled examples, and test support is reported per endpoint.

\subsection{Metrics, Uncertainty and Verification}
For ExpansionRx endpoint $t$, let $s_t$ be the training context's mean
absolute deviation from its median. For arm $a$, seed $r$ and the set
$O_t$ of observed test labels, define
\begin{equation}
 e_{art}=\frac{1}{|O_t|s_t}
 \sum_{i\in O_t}|\hat y_{arit}-y_{it}|,\qquad
 E_a=\frac{1}{5\cdot9}\sum_{r,t}e_{art}.
 \label{eq:metric}
\end{equation}
We call $E_a$ the normalized mean absolute error, nMAE; it is the
study-specific \emph{raw-scale} metric and the primary one. Challenge
evaluation instead transforms
non-LogD targets and predictions and normalizes by a test-derived
denominator \citep{openadmet2026scoring}; scores on that \emph{organizer
scale} are relative absolute error, RAE, and are reported throughout as a
secondary, post-hoc sensitivity (\cref{app:sensitivity}).
The prespecified primary comparison is
$E_{\rm F3}-E_{\rm C}$,
with relative reduction $100(1-E_{\rm C}/E_{\rm F3})$.
Scores are averaged across fitted repetitions; predictions are not
ensembled. Scaffold-cluster bootstrap intervals use 2,000 joint resamples
across endpoints with the fitted seeds fixed
\citep{bouthillier2021variance,ash2025comparison}. The C--D and C--B
comparisons and the additional scaffold cohort are secondary. We add a
post-hoc sensitivity, which we call the \emph{crossed} interval, that
independently resamples the five paired fitted
repetitions and all test scaffolds, using common weights across arms and
endpoints (10,000 draws; \cref{app:crossed}); with five repetitions these
intervals describe sensitivity to observed fitting variation, not
coverage on new campaigns. The three M54 contrasts C--R, C--C0 and C--T
were fixed in the M54 plan and locked before any new scoring, but they are
not part of the M53 prespecification and inherit its inspected populations;
we report them as directional controls with marginal intervals and no
multiplicity adjustment.

Prediction and selection manifests were locked before test scoring; an
offline audit reproduces every reported aggregate from saved predictions,
hashes and pinned labels. Structural donor construction needs a dense
state-pair similarity matrix and a global assignment over roughly 12,600
states per repetition. Verification details, runtimes and full settings
appear in \cref{app:protocol}.

\section{Results}
\label{sec:results}
\begin{figure*}[t]
\centering
\includegraphics[width=\textwidth]{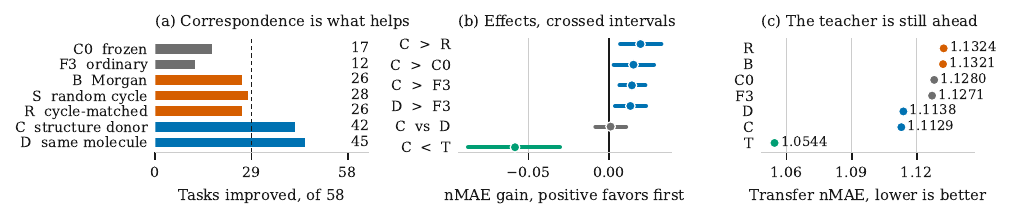}
\caption{The three controls. (a) Benchmark task means improved over the
validation-selected ordinary arm: the three arms whose targets are not the
teacher's own relations (B, S, R) sit at or below half, both arms that carry
a MiniMol correspondence (C, D) above it by
margins that survive resampling the tasks and the repetitions
(\cref{app:task-variation}).
(b) Transfer contrasts with 95\% crossed repetition--scaffold intervals;
positive favors the first arm. (c) Transfer error per arm, with the frozen
teacher T ahead of all six students. Panels (a) and (c) are not directly
comparable.}
\label{fig:results}
\end{figure*}

We report the three questions in turn; \cref{fig:results} summarizes all
three, \cref{tab:benchmark} the benchmark arms and
\cref{tab:transfer-contrasts} every transfer contrast the text quotes.
Task-win counts are
descriptive: tasks share molecular populations and repetitions reuse each
task's published test population, so counts are not independent Bernoulli
trials and carry no $p$-values. Transfer intervals are the crossed
repetition--scaffold percentile intervals of \cref{sec:design}; the
scaffold-disjoint cohort and the scaffold-only column are in
\cref{tab:crossed-full}.

\begin{table}[t]
\centering
\caption{Benchmark summary over 58 tasks and five paired repetitions.
MoleculeACE columns are task-averaged RMSE on its 30 datasets; win columns
count tasks whose five-repetition mean improves on the validation-selected
ordinary arm F and on D.}
\label{tab:benchmark}
\small
\setlength{\tabcolsep}{2.5pt}
\begin{tabular}{@{}lrrcc@{}}
\toprule
& \multicolumn{2}{c}{MoleculeACE RMSE $\downarrow$}& \multicolumn{2}{c}{Tasks improved} \\
\cmidrule(lr){2-3}\cmidrule(lr){4-5}
Arm & Overall & Cliff & vs.\ F & vs.\ D \\
\midrule
C0 \,frozen student & 0.6526 & 0.7647 & 17/58 & 10/58 \\
F1 \,ordinary, low rate & 0.6496 & 0.7602 & 10/58 & 8/58 \\
F3 \,ordinary & 0.6474 & 0.7550 & 12/58 & 14/58 \\
B \,Morgan targets & 0.6487 & 0.7557 & 26/58 & 12/58 \\
S \,single cycle & 0.6471 & 0.7556 & 28/58 & 15/58 \\
R \,cycle-matched & 0.6486 & 0.7570 & 26/58 & 12/58 \\
C \,structure donor & 0.6461 & 0.7517 & 42/58 & 24/58 \\
\textbf{D \,same-molecule} & \textbf{0.6443} & \textbf{0.7501} & \textbf{45/58} & --- \\
\bottomrule
\end{tabular}

\end{table}

\subsection{Q1: The Penalty Alone Does Not Explain the Gain}
\label{sec:q1}
Cycle-matched random guidance R uses the identical objective, teacher bank,
guidance weight, schedule and paired minibatch order as structural guidance
C, and preserves C's cycle type exactly. Only which molecule
donates each relational target differs.

R does not reproduce C's benefit. On the benchmark it improves 26 of 58 task
means over validation-selected ordinary adaptation where C improves 42, and
C beats it head to head on 40 of 58 tasks; its task-averaged MoleculeACE
RMSE of 0.6486 is worse than ordinary adaptation at the same rate (0.6474),
and its cliff RMSE 0.26\% worse than F3. On transfer R scores last of the
seven arms on both scales (\cref{tab:transfer}), though its margin over B on
the raw scale is far inside the interval widths that follow: C improves on
it by 1.72\% nMAE on 8 of 9 endpoints and by 2.31\% RAE, both crossed
intervals excluding zero, and by 2.07\% on the scaffold-disjoint cohort.

The earlier arm S could not supply this control: S is a single long cycle
while C places 80.2--80.7\% of states in reciprocal pairs, so C--S
confounds correspondence with cycle structure. S's task-averaged RMSE of
0.6471 is close to C's, which is why the mean alone settles nothing here: S
improves only 28 of 58 task means, below half and far from C's 42.
Conjugation removes the confound and the gain does not survive it: a
correspondence without molecular meaning retains the frame-potential
regularization of \cref{eq:frame-potential} and still fails to help.

\subsection{Q2: Structural Reassignment Does Not Beat Identity}
\label{sec:q2}
\Cref{thm:risk} ranks donor assignments by teacher mismatch projected
through supervised curvature and the prediction metric, and
same-molecule guidance cannot be improved upon by reassignment wherever
the projection annihilates its mismatch; high donor Tanimoto
(\cref{sec:method}) does not enter that criterion.

The prediction is not contradicted on either evaluation. On the benchmark, D
improves 45 of
58 task means over the validation-selected ordinary arm against C's 42, and
in the head-to-head contrast C wins only 24 of 58 and 9 of 30 MoleculeACE
tasks. D attains the lowest task-averaged MoleculeACE RMSE of any arm,
0.6443, a 0.52\% reduction against the validation-selected comparator's
0.6477, compared with 0.25\% for C; against that same comparator D reduces
activity-cliff RMSE by 0.77\% and wins 25 of 30 datasets, against 0.57\%
for C (0.64\% and 0.44\% against fixed F3; \cref{tab:cliff-detail}).
On transfer, the raw-scale C--D difference is 0.00094 nMAE (0.08\%) with
crossed interval $[-0.00846,0.01054]$, and on the organizer scale it is
$-0.00642$ RAE, favoring D, with $[-0.01488,0.00089]$. C wins 5 of 9
endpoints on the raw scale and 3 of 9 on the organizer scale.

Structural reassignment is thus at best equal to identity: behind it on both
benchmark summaries and on both organizer-scale cohorts, ahead of it only on
the raw transfer scale and there by 0.08\% and 0.32\%. No cohort or scale
favors it with an interval excluding zero, and the crossed intervals do not
establish equivalence either. D is also cheaper---no dense state-pair
similarity matrix, no global assignment over ${\sim}$12,600 states---so
nothing measured favors reassignment.

\paragraph{The ranking variable itself.}
Measured on the executed banks, the quantity \cref{thm:risk} ranks by
reproduces this ordering without observing any score. With the relation
Jacobian formed as the theorem asks, projected mismatch at ordinary
adaptation is
lowest for D, $0.25\%$ higher for C and a further $1.71\%$ higher for R. C
stays below R in every seed, whereas the sign of D--C does not hold in
every seed---the separation
structure the intervals show---and R and S remain indistinguishable despite
their opposite cycle types (\cref{app:mismatch}, with the closed forms and
what the identification does not establish).

\subsection{Q3: Guidance Recovers Only Part of the Teacher}
\label{sec:q3}
Guidance does help, and the controls now place that help against both ends
of the range. Against frozen CheMeleon C0, structure guidance improves 44 of
58 benchmark tasks and reduces transfer nMAE by 0.01515 (1.34\%) with
crossed interval $[0.00292,0.02788]$, so guided adaptation is doing real
work on the raw scale; on the organizer scale that interval spans zero
(\cref{tab:crossed-full}). Against ordinary adaptation at the matched rate, C reduces
transfer nMAE by 0.01417 (1.26\%, $[0.00648,0.02249]$) and D by 0.01323
(1.17\%, $[0.00374,0.02291]$); on the organizer scale D retains a positive
interval $[0.00335,0.02008]$ while C's spans zero.

\begin{table}[t]
\centering
\caption{ExpansionRx transfer, nine endpoints and five paired repetitions;
lower is better on both scales. Frozen conditions are deterministic across
repetitions.}
\label{tab:transfer}
\small
\setlength{\tabcolsep}{2.5pt}
\begin{tabular}{@{}lrrrr@{}}
\toprule
& \multicolumn{2}{c}{Primary (2{,}282)}& \multicolumn{2}{c}{Scaffold (1{,}649)} \\
\cmidrule(lr){2-3}\cmidrule(lr){4-5}
Arm & nMAE & RAE & nMAE & RAE \\
\midrule
C0 \,frozen student & 1.12804 & 0.73412 & 1.32703 & 0.82810 \\
F3 \,ordinary & 1.12706 & 0.73523 & 1.32548 & 0.82945 \\
B \,Morgan targets & 1.13211 & 0.74201 & 1.32956 & 0.83608 \\
R \,cycle-matched & 1.13240 & 0.74720 & 1.33169 & 0.84433 \\
C \,structure donor & 1.11289 & 0.72992 & 1.30414 & 0.82026 \\
D \,same-molecule & 1.11383 & 0.72349 & 1.30827 & 0.81461 \\
\midrule
\textbf{T \,frozen teacher} & \textbf{1.05444} & \textbf{0.70520} & \textbf{1.24232} & \textbf{0.79559} \\
\bottomrule
\end{tabular}

\end{table}

\begin{table*}[t]
\centering
\caption{Primary-cohort transfer contrasts; positive favors the first arm.
Bold intervals exclude zero. \Cref{tab:crossed-full} adds the
scaffold-disjoint cohort and the scaffold-only column.}
\label{tab:transfer-contrasts}
\small
\begin{tabular}{@{}lrcrc@{}}
\toprule
& \multicolumn{2}{c}{Raw nMAE}& \multicolumn{2}{c}{Organizer RAE} \\
\cmidrule(lr){2-3}\cmidrule(lr){4-5}
Contrast & Gain & 95\% crossed & Gain & 95\% crossed \\
\midrule
C$-$R & +0.01952 & \textbf{[+0.00693,\,+0.03245]} & +0.01729 & \textbf{[+0.00897,\,+0.02491]} \\
C$-$C0 & +0.01515 & \textbf{[+0.00292,\,+0.02788]} & +0.00420 & [-0.00364,\,+0.01208] \\
C$-$F3 & +0.01417 & \textbf{[+0.00648,\,+0.02249]} & +0.00532 & [-0.00077,\,+0.01185] \\
D$-$F3 & +0.01323 & \textbf{[+0.00374,\,+0.02291]} & +0.01174 & \textbf{[+0.00335,\,+0.02008]} \\
C$-$D & +0.00094 & [-0.00846,\,+0.01054] & -0.00642 & [-0.01488,\,+0.00089] \\
C$-$T & -0.05844 & \textbf{[-0.08760,\,-0.03056]} & -0.02472 & \textbf{[-0.04195,\,-0.00911]} \\
\bottomrule
\end{tabular}

\end{table*}

The frozen teacher is nonetheless better than every adapted student: its own
512-dimensional features in the identical procedure give 1.05444 nMAE
against C's 1.11289, a 5.54\% gap whose crossed interval excludes zero on
both scales, and 4.98\% on the scaffold-disjoint cohort
(\cref{tab:transfer,tab:crossed-full}). Relative to ordinary adaptation,
guidance closes 19.5\% (C) and 18.2\% (D) of the distance to the teacher on
the raw scale, and 17.7\% and 39.1\% on the organizer scale.

Three caveats bound this. First, it compares 2,048- against 512-wide
pipelines rather than equal widths, and the readout's 768-column member
budget holds the teacher whole while splitting the student
(\cref{app:coverage}). Second, the frozen arms' repetition slots are
duplicate predictions, not independent fits. Third, T is scored on transfer
alone, because the teacher bank was exported over the adaptation states
only, so MiniMol features for the benchmark's own context and query rows
were never computed. None changes the practical direction:
a practitioner holding both checkpoints should use the teacher.

\ifdevelopmenthistoryinbody
  \section{Development History and Its Constraints}
\label{sec:history}
The development sequence constrains how much these numbers can be
generalized. A three-property comparison on ESOL, FreeSolv and
Lipophilicity selected the higher learning rate and the structure-guided
recipe, reducing context-variance-normalized MSE by 5.84\% over tuned
ordinary adaptation on three encoder seeds (M48). A subsequent single-task
neural-head evaluation on the 58-task suite won only 25 of 58 tasks against
validation-selected ordinary fine-tuning (M51). Restoring shared adaptation
with fixed TabPFN readouts produced the configuration reported here (M52),
whose outcomes were inspected before the present controls were designed.
M51 and M52 change task sharing and readout together and so cannot isolate
either factor. Earlier unsuccessful architecture, alignment and spectral
interventions appear in \cref{app:history}. The development gain was
measured on the condition later shown to be no better than identity, which
is itself an argument for running correspondence controls before fixing a
recipe.

\fi

\section{Limitations and Scientific Scope}
\label{sec:limits}
Effect sizes are modest: at most 1.6\% on the primary transfer cohort and
0.52\% on
task-averaged MoleculeACE RMSE, and no benchmark contrast is a significance
test. Resampling the 58 tasks and the five repetitions keeps every win
fraction we read as positive above one half, but C--R only by one task
(\cref{app:task-variation}), so the benchmark side of Q1 corroborates while
the transfer intervals carry it, both short of a confirmatory test.
The negative answers are bounded the same way: the crossed C--D
intervals exclude neither zero nor a practically irrelevant difference, so
Q2's answer is ``not better,'' not ``equivalent''; the narrower
scaffold-only intervals do exclude zero on the organizer scale, favoring
same-molecule guidance.

All three evaluations are retrospective on inspected populations: M52
followed inspected outcomes and retains official task-specific context
overlaps, with archived development identities intersecting 48 task test
populations; M53 is one
released time split with audited exclusions; M54 extends both without new
blinding, and upstream pretraining membership remains incompletely known.
Every arm reads the same contexts, so it bounds levels and not contrasts.
The crossed bootstrap quantifies neither new-campaign variation nor
benchmark reuse, so a prospective campaign with a predeclared contrast and
effect threshold is the missing confirmatory test.

Scope is limited by what was held fixed: one teacher family and student
backbone, one guidance weight $\lambda=1$ and schedule
(\cref{app:lambda}), a
512-d against 2,048-d comparison rather than equal widths, and one readout
family, though a deterministic linear readout on the same features
reproduces Q1's and Q2's answers on validation (\cref{app:readout}). The permutation identities
concern fixed representations and the risk law requires fixed local
operators with a specified noise covariance, so neither guarantees the
executed nonlinear pipeline: confirmed predictions are consistency evidence,
not verified assumptions.

\section{Conclusion}
Reported relational-distillation gains bundle three ingredients, and
separating them changed what the evidence supports. Correspondence
matters: cycle-matched random reassignment keeps the objective, teacher
bank, spectrum and cycle type, yet finishes at or behind ordinary adaptation
on every cohort and scale.
Which molecule supplies it does not: no cohort or scale favors reassignment
over same-molecule guidance with an interval excluding zero, as predicted,
and identity costs less.
The teacher is better still---frozen MiniMol leads every arm on both scales,
ahead of structural guidance by margins excluding zero, and on the primary
cohort the best adapted arm trails it by 2.6--5.5\%, of which guidance
recovers 18--39\%.
Reported gains need a cycle-preserving randomization and the teacher as
controls. The quantity that ordered them needs only the teacher bank and
the unadapted student, so the next correspondence can be screened in seconds
instead of trained (\cref{app:mismatch}).

\section*{Impact Statement}
This study concerns molecular property prediction and the reliability of
representation evaluations. Better predictions may help prioritize
laboratory measurements, but the measured average improvements are small,
depend on the endpoint, and provide no evidence of clinical safety or
therapeutic efficacy. Reporting failed controls, split exposure and
uncertainty can reduce overinterpretation and unnecessary experimental
expense. The work uses released molecular datasets and pretrained models.

\section*{Code and Data Availability}
The source of this paper, the locked result records every number comes
from, the table and figure generators and the full verification suite are
available at
\href{\codeurl}{\codelabel}, tagged \texttt{\codetag} for this
preprint, released under CC BY 4.0 except for the bundled \LaTeX{} styles and
the third-party measurements reproduced there for checking, which keep their
own terms. The
arXiv source package of this preprint carries the \LaTeX{} sources and
figures; the records and scripts are in that repository. The ExpansionRx
data are the released challenge distribution \citep{expansionrx2026}; the
benchmark tasks are MoleculeACE \citep{vantilborg2022cliffs} and
Polaris/TDC \citep{polaris2025,huang2021tdc} as published. Trained encoder
checkpoints are not redistributed, and the training code belongs to a private
repository that is not released; the predictions those encoders produced are
here, with the hashes that pin them.

\section*{Reproducibility Statement}
Everything needed to recheck this paper ships with it. Every figure, and
every table the paper builds from the result files, is written by a script
in \texttt{scripts/} from the locked records in \texttt{data/}; the few
small tables typed by hand are named in \cref{app:taskresults}. Every
numeric claim in the prose is re-derived from those same records by
\texttt{audit\_prose\_numbers.py}. The archived
verifier records are recomputed and compared with the delivered copies by
\texttt{replay\_records.py}, and the closed-form mismatch identities are
checked against their materialized definitions by
\texttt{verify\_mismatch\_closed\_form.py}.
\Cref{app:architecture,app:protocol} specify the executed pipeline and its
settings at the level needed to reproduce it, and \cref{app:verification}
lists the full verification chain. What each reference's description rests
on---full text, or an abstract with publisher metadata---is recorded per
entry, with the gaps named, in
\texttt{data/LITERATURE\_SOURCE\_AUDIT.json}.

\bibliography{references}
\bibliographystyle{icml2027}
\clearpage
\appendix
\onecolumn
\section*{Guide to the Appendices}
The appendices are long because the study is a chain of controls, and a
reader usually wants one link of it. They divide as follows.

\emph{Proofs and objective identities.} \Cref{app:proofs} proves the donor
invariances, the conditional risk law and the conditions it needs, the exact
random-cycle target, a fixed-family selection bound, and the nonlinear
scope; \cref{app:jacobian} gives the relation Jacobian of the implemented
representation and \cref{app:theory-checks} a counterexample when the noise
condition fails.

\emph{The mechanism, measured.} \Cref{app:mismatch} evaluates the quantity
\cref{thm:risk} ranks by on the executed banks, in raw and projected form,
with the $O(nd^2+d^3)$ closed forms and what the identification does not
establish. \Cref{app:coverage} measures how much of each
representation the fixed readout actually showed one ensemble member, which
bears on Q3 and, because every adapted arm is the same width, on neither Q1
nor Q2.

\emph{What was run.} \Cref{app:architecture} is the executable data flow and
\cref{app:protocol} the settings, donor populations, transfer metric,
resources and verification chain. \Cref{app:taskresults} prints every one of
the 58 benchmark tasks and nine transfer endpoints.

\emph{Whether the conclusions move.} Five appendices try to break them, each
on a different axis: \cref{app:sensitivity} changes the endpoint scale,
\cref{app:crossed} resamples the fitted repetitions and the test scaffolds,
\cref{app:task-variation} resamples the task collection,
\cref{app:readout} replaces the readout, and \cref{app:lambda} changes the
guidance weight. Each states in advance what would count as a failure, and
reports the parts that failed; \cref{app:lambda}'s two both did.

\emph{Where it sits.} \Cref{app:related} positions the method against the
closest prior work by what each transfers and under which correspondence.
\Cref{app:history} records what was tried before this design and why the
earlier versions were not enough.
\ifdevelopmenthistoryinbody\else
\Cref{sec:history}, which opens the appendices, states what that sequence
means for how far these numbers generalize.
\fi

\ifdevelopmenthistoryinbody\else
  \section{Development History and Its Constraints}
\label{sec:history}
The development sequence constrains how much these numbers can be
generalized. A three-property comparison on ESOL, FreeSolv and
Lipophilicity selected the higher learning rate and the structure-guided
recipe, reducing context-variance-normalized MSE by 5.84\% over tuned
ordinary adaptation on three encoder seeds (M48). A subsequent single-task
neural-head evaluation on the 58-task suite won only 25 of 58 tasks against
validation-selected ordinary fine-tuning (M51). Restoring shared adaptation
with fixed TabPFN readouts produced the configuration reported here (M52),
whose outcomes were inspected before the present controls were designed.
M51 and M52 change task sharing and readout together and so cannot isolate
either factor. Earlier unsuccessful architecture, alignment and spectral
interventions appear in \cref{app:history}. The development gain was
measured on the condition later shown to be no better than identity, which
is itself an argument for running correspondence controls before fixing a
recipe.

\fi
\section{Proofs and Objective Details}
\label{app:proofs}
The following derivations establish invariances of the implemented
objective and prediction results for explicitly stated local models.
They separate exact donor-control identities from statistical and
smoothness assumptions that have not been verified for the full pipeline.

\subsection{Exact invariances of donor assignments}
Let $A$ collect normalized student rows, $U$ collect normalized teacher
rows, $G=UU^\top$, and $G_P=PGP^\top$ for a permutation matrix $P$.
Define
\begin{equation}
 \mathcal L_P(A)=\frac{\|\off(AA^\top-G_P)\|_F^2}{n(n-1)}.
 \label{eq:global}
\end{equation}
\begin{proposition}[Equal spectra, different correspondence]
\label{prop:alignment}
Bijective donor assignments preserve the eigenvalues of $G$, the centered
covariance of $U$, and the multiset of off-diagonal Gram entries. For
fixed $A$ and assignments $P,Q$,
\begin{equation}
 \mathcal L_P(A)-\mathcal L_Q(A)
 =\frac{-2\langle\off(AA^\top),\off(G_P-G_Q)\rangle_F}{n(n-1)}.
 \label{eq:alignment}
\end{equation}
These statements include zero normalized rows.
\end{proposition}
\paragraph{Proof.}
For a permutation matrix $P$, $P^\top P=I$, so $PGP^\top$ is orthogonally
similar to $G$ and has the same eigenvalues. Let $H=I-\mathbf1\mathbf1^\top/n$.
Since $P\mathbf1=\mathbf1$, $P^\top HP=H$ and
$(PU)^\top H(PU)=U^\top HU$. This proves the centered covariance claim.
The mapping $(i,j)\mapsto(\pi(i),\pi(j))$ permutes ordered distinct pairs,
so the multiset of off-diagonal Gram entries and its squared Frobenius
norm are preserved, including when some rows have norm below one.
Writing $K=\off(AA^\top)$ and $T_P=\off(PGP^\top)$,
\[
 n(n-1)\{\mathcal L_P(A)-\mathcal L_Q(A)\}
 =\|K-T_P\|_F^2-\|K-T_Q\|_F^2
 =-2\langle K,T_P-T_Q\rangle_F .
\]
This also shows why an arbitrary minibatch need not preserve the
teacher spectrum: it selects a principal submatrix whose entries depend
on the assignment. Only the full-bank similarity transformation is exact.

\subsection{Uniform-state minibatches}
\begin{proposition}[Fixed-representation unbiasedness]
\label{prop:batch}
For fixed $A,U,P$, sample $b\ge2$ distinct state indices uniformly.
The expectation of the minibatch loss in \cref{eq:gram} is
$\mathcal L_P(A)$. Minibatch Gram spectra need not agree across assignments.
\end{proposition}
\paragraph{Proof.}
Set $d_{ij}=(a_i^\top a_j-u_{\pi(i)}^\top u_{\pi(j)})^2$ for $i\ne j$.
For a uniformly sampled subset $I$ of size $b$,
$\Pr(i,j\in I)=b(b-1)/(n(n-1))$. Linearity of expectation gives
\[
 \E\!\left[\frac1{b(b-1)}\sum_{i\ne j}\mathbf1\{i,j\in I\}d_{ij}\right]
 =\frac1{n(n-1)}\sum_{i\ne j}d_{ij}.
\]
The identity holds for a fixed encoder, fixed bank and fixed assignment.
For independent fresh subset sampling it also holds conditionally on
parameters chosen before sampling. Our implementation instead reshuffles
states once per epoch. Its later batches are sampled from the remaining
states and share history with the current parameters.

\subsection{Donor perturbation bound}
For $\delta_i=\|u_{\pi(i)}-u_i\|$, the loss satisfies
\begin{equation}
 |\sqrt{\mathcal L_P(A)}-\sqrt{\mathcal L_I(A)}|
 \le2\sqrt{n^{-1}\sum_i\delta_i^2}.
 \label{eq:perturbation}
\end{equation}
All normalized teacher rows have norm at most one. Thus
\[
 |u_{\pi(i)}^\top u_{\pi(j)}-u_i^\top u_j|
 \le \|u_{\pi(i)}-u_i\|_2+\|u_{\pi(j)}-u_j\|_2
 =\delta_i+\delta_j .
\]
Squaring, applying $(x+y)^2\le2x^2+2y^2$, and averaging over distinct
ordered pairs gives
\[
 \frac{\|\off(G_P-G)\|_F^2}{n(n-1)}
 \le \frac4n\sum_i\delta_i^2 .
\]
The reverse triangle inequality for the normalized Frobenius norm proves
\cref{eq:perturbation}. If a separate assumption
$\|u_i-u_j\|_2\le L\sqrt{1-s_{ij}}$ holds, the right-hand side is at most
$2L\sqrt{n^{-1}\sum_i(1-s_{i,\pi(i)})}$. The assignment minimizes this
structural surrogate up to the implemented numerical tie perturbation.
No such global teacher-smoothness constant was estimated in the study.

\subsection{Equal spectrum allows different predictive risk}
Let three states be equally likely, with scalar labels $(0,0,1)$ and
teacher rows $u_1=u_2=e_1$, $u_3=e_2$ for orthogonal unit vectors $e_1,e_2$.
The same-molecule representation has zero Bayes squared error.
Permuting rows two and three gives $(e_1,e_2,e_1)$ with the same Gram
spectrum. The shared feature $e_1$ then carries labels zero and one,
whose optimal prediction is $1/2$, yielding population MSE $1/6$.
The construction demonstrates that matching a spectrum cannot determine
predictive utility. Reversing the roles of the representations and label
assignment also reverses which mapping is preferable.

\subsection{Repeated-label compression}
\label{app:compression}
For $c$ observed labels $y_1,\ldots,y_c$ on one state and one regression
task, with mean $\bar y$,
\[
 \sum_{j=1}^{c}(p-y_j)^2
 =c(p-\bar y)^2+\sum_{j=1}^{c}(y_j-\bar y)^2.
\]
The second term is independent of the predictor, so the compressed loss
used by the training code has the same gradient. Binary cross-entropy
with logits is affine in its target, so aggregating repeated binary labels
to a count-weighted mean is exact. Summing \cref{eq:supervision} over all
states gives equal task weighting after division by $N_t$.

\subsection{Exact random-cycle expectation}
\label{app:cycle}
\paragraph{Proof of \cref{thm:cycle}.}
There are $(n-1)!$ directed cycles through $n$ labeled states. Fix distinct
$i,j$ and candidate successors $a,b$. A cycle can include the two edges
$i\to a$ and $j\to b$ exactly when $a\ne i$, $b\ne j$, $a\ne b$, and
$(a,b)\ne(j,i)$. These conditions exclude self-edges, a repeated image,
and a closed two-cycle. Each admissible pair forms one or two directed
paths. Contracting the two fixed edges leaves $n-2$ objects, with
$(n-3)!$ possible cycles, including the case $n=3$. Therefore each
admissible pair has probability $1/\{(n-1)(n-2)\}$.

Sum $G_{ab}$ over distinct ordered $a,b$. The total is $T_G$.
Removing row $a=i$ and column $b=j$ subtracts $\rho_i+\rho_j$ and
adds back $G_{ij}$, counted in both removals. Excluding the remaining
two-cycle subtracts $G_{ji}=G_{ij}$. Hence the admissible sum is
$T_G-\rho_i-\rho_j$, proving \cref{eq:cycle-mean}.
Permutations preserve $\|\off G\|_F^2$. Expanding the square gives
\[
 \E_\pi\mathcal L_\pi(A)
 =m^{-1}\{\|\off(AA^\top)\|_F^2+
 \|\off G\|_F^2-2\langle\off(AA^\top),\bar G^{\rm cyc}\rangle\},
\]
and completing the square proves \cref{eq:cycle-risk}.
Jensen's inequality gives $c_U\ge0$.
Write $r_i=\rho_i/(n-1)$. Direct substitution yields
\[
 \bar G^{\rm cyc}_{ij}-\mu
 =\frac{2\mu-r_i-r_j}{n-2}.
\]
All $G_{ij},r_i,\mu$ lie in $[-1,1]$ for rows of norm at most one;
the stated bound follows. This includes zero and norm-floored teacher
rows. At $n\approx12{,}600$, the uniform bound is about $3.2\cdot10^{-4}$
per target entry. It is not a bound on a single sampled cycle's target
or on the resulting predictive error.

\paragraph{Exact finite-bank deviation from the constant target.}
Set $c_i=r_i-\mu$, so $\sum_i c_i=0$, and let
$\Delta G=\bar G^{\rm cyc}-\mu(\mathbf1\mathbf1^\top-I)$.
Its off-diagonal entries are $-(c_i+c_j)/(n-2)$ and its diagonal is zero.
Consequently,
\begin{align}
 \Delta G&=\frac{2\operatorname{diag}(c)-c\mathbf1^\top-\mathbf1c^\top}{n-2},
 \nonumber\\
 \|\Delta G\|_F^2
 &=\frac{\sum_{i\ne j}(c_i+c_j)^2}{(n-2)^2}
 =\frac{2\|c\|^2}{n-2}.
 \label{eq:cycle-correction-norm}
\end{align}
The last equality uses
$\sum_{i\ne j}c_ic_j=-\sum_i c_i^2$.
Since $\|c\|^2=ns_{\rm row}^2$ and $m=n(n-1)$, this proves
\cref{eq:cycle-rms}, including the equal-row-mean characterization.
For teacher rows of norm at most one, $r_i\in[-1,1]$ implies
$s_{\rm row}\le1$. The identity separates bank size from the actual
dispersion of teacher row means. No teacher-bank value of $s_{\rm row}$
is inferred from the saved donor permutations alone.

\paragraph{Gradient identity.}
The finite assignment average commutes with differentiation. For
unconstrained student-row coordinates,
\[
 \E_\pi\nabla_A\mathcal L_\pi(A)
 =\frac{4}{m}\{\off(AA^\top)-\bar G^{\rm cyc}\}A.
\]
At points where normalization is differentiable, applying the same
normalization Jacobian proves the corresponding encoder-gradient
identity. This statement does not require a linearized neural model.
It must not be substituted for the actual gradient after the student
has become statistically dependent on the sampled assignment.

\paragraph{Unrestricted permutations and frame potential.}
For a uniform permutation over all $n!$ possibilities, the image of
$(i,j)$ is uniform over distinct ordered pairs, so its mean target is
$\mu$. For unit student rows,
$\|\off(AA^\top)\|_F^2=\|A^\top A\|_F^2-n$ and
$\sum_{i\ne j}a_i^\top a_j=\|\sum_i a_i\|^2-n$.
Substitution yields \cref{eq:frame-potential}, with the omitted constant
$\{(2\mu-1)n+\|\off G\|_F^2\}/m$.
Unit norm is essential for this constant-diagonal simplification;
\cref{thm:cycle} itself imposes no unit-norm assumption on student rows.
For a fixed student, the difference between the cycle and unrestricted
mean gradients is $-4\Delta G A/m$. The exact correction norm gives
\[
 \|\E_{\rm cyc}\nabla_A\mathcal L-
       \E_{\rm perm}\nabla_A\mathcal L\|_F
 \le \frac{4\|A\|_2}{n(n-1)}
       \sqrt{\frac{2n}{n-2}}\,s_{\rm row}.
\]
This follows from \cref{eq:cycle-correction-norm} and
$\|BA\|_F\le\|B\|_F\|A\|_2$.
These are objective identities, not evidence that random donors should
outperform matched donors.

\paragraph{A correspondence-only control that preserves cycle lengths.}
The saved C permutations have a different cycle structure from S. A
follow-up control can fix $\pi_0$ and draw
$\pi=\sigma\circ\pi_0\circ\sigma^{-1}$ for a uniform relabeling $\sigma$.
This randomizes the molecules occupying cycles while preserving their
lengths. This is the R arm, trained in M54 with its randomization recorded
before fitting; \cref{sec:q1} reports it.

\begin{proposition}[Mean under a fixed cycle class]
\label{prop:cycle-class}
Let $n\ge4$, let $\pi_0$ have no fixed points, and let $\gamma_2$ be the
fraction of states in two-cycles. Under uniform conjugation,
\begin{equation}
 \mathbb E_\sigma G_{\pi(i),\pi(j)}
 =\bar G^{\rm cyc}_{ij}
 +\frac{\gamma_2\{T_G-(n-1)(\rho_i+\rho_j)+(n-1)(n-2)G_{ij}\}}
 {(n-1)(n-2)(n-3)},\qquad i\ne j.
 \label{eq:cycle-class}
\end{equation}
Its mean depends on the cycle class only through the proportion of states
in reciprocal pairs. The realized target and higher moments need not.
\end{proposition}
\paragraph{Proof.}
Conjugation makes all nonself successors equiprobable. The event
$\pi(i)=j,\pi(j)=i$ has probability $\gamma_2/(n-1)$.
For each $a\notin\{i,j\}$, either path
$(\pi(i),\pi(j))=(j,a)$ or $(a,i)$ has probability
$(1-\gamma_2)/\{(n-1)(n-2)\}$.
The remaining probability for four distinct states is
$(n-3+\gamma_2)/(n-1)$, uniformly distributed over
$(n-2)(n-3)$ successor pairs. The Gram-entry sums for these three cases
are $G_{ij}$, $\rho_i+\rho_j-2G_{ij}$, and
$T_G-2\rho_i-2\rho_j+2G_{ij}$. Weighting these sums proves the formula.
For $\gamma_2=0$ it reduces to the single-cycle mean even if there are
several cycles of length at least three. Their target distributions and
training trajectories need not be equal. The numerical script enumerates
uniform conjugation for six cycle classes as an additional check.

\paragraph{Executable checks.}
\texttt{scripts/verify\_random\_cycle.py} enumerates all 5,912 single
cycles for bank sizes three through eight. It checks the target mean,
loss decomposition, and gradient identity with nonunit and zero teacher
rows, the unrestricted-permutation identity through size seven, and
finite-difference gradients. It also demonstrates that the realized
cycle targets remain variable around their mean and checks the exact
finite-bank correction norm, its normalized RMS value, the refined
gradient bound and constant-row-mean examples. These finite examples
validate arithmetic implementations of the proofs and are not additional
molecular performance experiments.

\subsection{The relation Jacobian of the implemented representation}
\label{app:jacobian}
The local analysis uses the same normalized off-diagonal cosine vector as
the training objective. For $m=n(n-1)$, its Jacobian row for an ordered
pair is
\begin{equation}
 J_{ij}=m^{-1/2}\{a_j^\top Da_i+a_i^\top Da_j\},\qquad i\ne j.
 \label{eq:actual-jacobian}
\end{equation}
Write $D_s=\operatorname{diag}(s_0)$ and let $D_{c,i}$ be diagonal with
entry one inside the clipping interval and zero outside it. At points
away from clipping thresholds,
\[
 Dz_i=D_{c,i}D_s^{-1}Df_\theta(x_i),\qquad
 Da_i=\begin{cases}
 (I-a_ia_i^\top)Dz_i/\|z_i\|,&\|z_i\|>\varepsilon,\\
 Dz_i/\varepsilon,&\|z_i\|<\varepsilon,
 \end{cases}\quad \varepsilon=10^{-6}.
\]
The formulas exclude norm-floor equality, activation switches and clipping
thresholds when classical derivatives are required. They show explicitly
how the local operator depends on the encoder, normalization and eligible
states. Teacher vectors and assignments have no parameter derivatives.
If the parameterization also contains the supervised head, its columns
in $J$ vanish. This Jacobian is not the frozen teacher Gram matrix.

\subsection{Exact conditional risk and its assumptions}
\label{app:theory-risk}
The statistical model in \cref{eq:quadratic-model} is conditional on fixed
input-dependent quantities $H,J,b_P,Q,v_*$. In particular, none of them
is selected using the same random noise $\xi$ being averaged. The result
requires finite second moments, not Gaussianity. It is a well-specified
linear prediction model for the local parameter $v$; it does not assume
that the nonlinear molecular predictor is globally linear or that its
epoch-20 checkpoint is an exact minimizer.

\paragraph{A concrete finite-sample instance.}
Let $y=Xv_*+\epsilon$, where $X\in\R^{N\times p}$ has full column rank,
$\E\epsilon=0$ and $\operatorname{Cov}(\epsilon)=\tau^2I$. For the normalized
least-squares loss $\|Xv-y\|^2/(2N)$,
\[
 H=X^\top X/N,\qquad \xi=X^\top\epsilon/N,\qquad
 \operatorname{Cov}(\xi)=(\tau^2/N)H.
\]
Thus $\sigma^2=\tau^2/N$ in the theorem. For prediction on an independent
input population with feature vector $\ell(x)$ and conditional mean
$\ell(x)^\top v_*$, $Q=\E_x\ell(x)\ell(x)^\top$ gives the excess squared
risk. Irreducible test-label noise, if present, adds a common constant.
The distribution of $x$ may differ from the training design, provided this
same parameter specifies the conditional mean and $Q$ is finite.
The setting does not cover arbitrary changes in the label function.

\paragraph{Proof of Theorem~\ref{thm:risk}.}
Let $e=\widehat v_P-v_*$ and $\delta_P=b_P-Jv_*$. The first-order
optimality equation, with a positive-definite coefficient matrix, is
\[
 (H+\alpha J^\top J)e=\xi+\alpha J^\top\delta_P.
\]
Set $q=H^{-1/2}\xi$. Then $\E q=0$, $\operatorname{Cov}(q)=\sigma^2I$, and
\begin{equation}
 H^{1/2}e=S_\alpha(q+\alpha V^\top\delta_P).
 \label{eq:whitened-solution}
\end{equation}
Writing $z=H^{1/2}e$ and $M=H^{-1/2}QH^{-1/2}$, so that $e^\top Qe=z^\top Mz$,
and substituting \cref{eq:whitened-solution},
\[
 \E z^\top Mz=\E q^\top S_\alpha MS_\alpha q
 +\alpha^2\delta_P^\top VS_\alpha MS_\alpha V^\top\delta_P,
\]
since the cross term is linear in $q$ and $\E q=0$. With
$\operatorname{Cov}(q)=\sigma^2I$ the first expectation is
$\sigma^2\tr(S_\alpha MS_\alpha)$, giving
\[
 \mathcal E_P(\alpha)=\sigma^2\tr(S_\alpha MS_\alpha)
 +\alpha^2\delta_P^\top VS_\alpha MS_\alpha V^\top\delta_P.
\]
Cyclicity of the trace yields \cref{eq:risk-law}. No commutation between
$M$ and $S_\alpha$ is required. Subtracting the expression for a second
fixed assignment cancels the common variance term. This proves the exact
ranking criterion.

\paragraph{What a permutation changes after projection.}
Set $r_*=r_0+Jv_*$. Although all permutations satisfy
$\|t_P\|=\|t_{P'}\|$, in general they do not satisfy
$t_P^\top W_\alpha t_P=t_{P'}^\top W_\alpha t_{P'}$. Indeed,
\begin{align}
 \frac{\mathcal E_P-\mathcal E_{P'}}{\alpha^2}
 &=t_P^\top W_\alpha t_P-t_{P'}^\top W_\alpha t_{P'}
 -2r_*^\top W_\alpha(t_P-t_{P'}).
 \label{eq:weighted-donor-ranking}
\end{align}
The projection need not preserve the equal-energy cancellation present
in the unweighted Gram loss. $W_\alpha$ has rank at most
$\min\{\operatorname{rank}(J),\operatorname{rank}(Q)\}$.
For $d=t_P-t_{P'}$, polarization also gives the stability inequality
\begin{equation}
 |\mathcal E_P-\mathcal E_{P'}|
 \le\alpha^2\|W_\alpha^{1/2}d\|
 \big(\|W_\alpha^{1/2}\delta_P\|
      +\|W_\alpha^{1/2}\delta_{P'}\|\big).
 \label{eq:risk-donor-stability}
\end{equation}
If $V^\top d=0$, the two solutions in
\cref{eq:whitened-solution} agree for every noise realization, not just
in expectation. If $V^\top\delta_D=0$, D has no bias term and no other
assignment at the same weight can have smaller risk. This is a condition
on the teacher's projected mismatch, not a statement that the empirical
MiniMol teacher is unbiased.

\paragraph{Proof of Corollary~\ref{cor:weak-guidance}.}
Since $S_0=I$ and $S'_0=-K$, differentiating the variance term gives
$-2\sigma^2\tr(MK)$. The derivative of the squared-bias term is zero at
the origin. Continuity gives strict improvement for sufficiently small
positive weights when this trace is positive. For any finite positive
weight, subtracting $\mathcal E_P(0)=\sigma^2\tr M$ proves
\cref{eq:benefit-condition}. The assertion holds for each fixed donor
and, because the permutation family is finite, for a sufficiently small
common interval across that family. It is not a statement about a
target chosen adaptively from noisy labels.

\paragraph{An explicit sufficient interval.}
Let $a=\tr(MK)>0$, $k=\|K\|_{\rm op}>0$, and
$d_P=\|M\|_{\rm op}\|V^\top\delta_P\|^2$. Functional calculus for the
positive-semidefinite matrix $K$ gives
\[
 I-S_\alpha^2=(2\alpha K+\alpha^2K^2)S_\alpha^2
 \succeq\frac{2\alpha K}{(1+\alpha k)^2},\qquad
 \delta_P^\top W_\alpha\delta_P\le d_P.
\]
Therefore $\alpha(1+\alpha k)^2d_P<2\sigma^2a$ is sufficient for strict
improvement. If $d_P>0$, one convenient interval is
\[
 0<\alpha<\min\{1/k,\ \sigma^2a/(2d_P)\}.
\]
If $d_P=0$, the bias is zero and every finite $\alpha>0$ strictly reduces
the variance whenever $\sigma^2a>0$. Replacing $d_P$ by its maximum over
the finite donor family gives a common sufficient interval.

\paragraph{Modewise tradeoff and sample size.}
For $M=I$ and a thin singular-value decomposition
$V=L\operatorname{diag}(\sqrt{\kappa_1},\ldots,
\sqrt{\kappa_r})R^\top$, set $\eta_j=(L^\top\delta_P)_j$. Then
\begin{equation}
 \mathcal E_P(\alpha)=\sigma^2(p-r)+
 \sum_{j=1}^r\frac{\sigma^2+\alpha^2\kappa_j\eta_j^2}
 {(1+\alpha\kappa_j)^2}.
 \label{eq:modewise-risk}
\end{equation}
Each guided summand has derivative
$2\kappa_j(\alpha\eta_j^2-\sigma^2)/(1+\alpha\kappa_j)^3$.
For nonzero $\eta_j$, its unique minimum is at
$\alpha_j^*=\sigma^2/\eta_j^2$; for zero mismatch it decreases to zero.
There need not be one scalar weight that minimizes every direction.
In the least-squares instance above, $\sigma^2=\tau^2/N$, so a biased
teacher's modewise optimal weight shrinks with sample size when the
other quantities remain fixed. This describes a conditional sequence
of models, not a claimed scaling law for the molecular experiments.

\paragraph{The ranking itself can move with the weight.}
\Cref{thm:risk} ranks assignments at a \emph{given} $\alpha$, and
$W_\alpha=VS_\alpha MS_\alpha V^\top$ moves with $\alpha$, so two fixed
mismatch vectors need not keep their order as the guidance weight changes.
When $\delta_{P'}=c\,\delta_P$ the ordering is weight-free, since
$W_\alpha\succeq0$ scales both sides alike; in general it is not. Take
$H=Q=I$ and $K=\diag(1,10)$, one assignment placing its whole mismatch in
the soft mode and the other in the stiff one. The variance term is common
to both, and the two bias terms cross at $\alpha=1/\sqrt{10}$: below that
weight the soft-mode assignment has the lower risk and above it the
stiff-mode one does, because $S_\alpha$ shrinks the stiff mode harder as
the weight grows. A weight-indexed family of rankings is therefore what
the theorem delivers. That one assignment dominates another at
\emph{every} weight is an additional assumption about mismatch geometry,
not a consequence of \cref{eq:risk-law}.

\paragraph{Why the noise assumption matters.}
For arbitrary $\Gamma=\operatorname{Cov}(H^{-1/2}\xi)$, the variance is
$\tr(MS_\alpha\Gamma S_\alpha)$, whose derivative at zero is
$-\tr\{M(K\Gamma+\Gamma K)\}$. This quantity need not be negative.
For example, take $H=I$, $J=(1,0)$, $Q=\mathbf1\mathbf1^\top$,
$v_*=0$, $b=0$, and $\xi=(Z,-2Z)$ with $\E Z=0$, $\E Z^2=1$.
The teacher is exactly correct, but
\[
 \mathcal E(\alpha)=\left(2-\frac1{1+\alpha}\right)^2
 >1=\mathcal E(0)\qquad (\alpha>0).
\]
Here shrinkage removes a beneficial noise cancellation between the two
coordinates. Multitask weighting, model misspecification, data-dependent
local matrices and teacher/label-noise dependence also require separate
analysis; they cannot be silently covered by \cref{thm:risk}.

\subsection{Observable score differences and finite-family selection}
\label{app:selection}
The results here concern a common weight $\alpha$ and fixed
$H,J,Q,\{b_P:P\in\mathcal P\}$. They do not justify optimizing teacher
parameters, generating additional targets from the same labels, or
searching over weights using the uncorrected score in
\cref{eq:donor-score}.

\paragraph{Selection rule and guarantee.}
The risk criterion contains the unknown $v_*$. However, its differences
admit an observable score. Let $\widehat v_0$ be the ordinary estimate,
$\widehat\delta_P=b_P-J\widehat v_0$, and fix $\alpha>0$.
For a fixed finite family $\mathcal P$ of $N_\pi\ge2$ targets, use
\begin{equation}
 s_P=\alpha^2\widehat\delta_P^\top W_\alpha\widehat\delta_P,
 \qquad \widehat P\in\argmin_{P\in\mathcal P}s_P.
 \label{eq:donor-score}
\end{equation}
This specializes unbiased risk estimation \citep{stein1981risk} to targets
with a common estimation operator. It uses training responses and the
fixed prediction metric $Q$, without query labels.

\begin{theorem}[Finite-family selection guarantee]
\label{thm:selection}
Under \cref{thm:risk}, score differences are unbiased:
$\E(s_P-s_{P'})=\mathcal E_P-\mathcal E_{P'}$.
Additionally suppose $q=H^{-1/2}\xi$ is $\nu$-sub-Gaussian.
Choose $P_0\in\mathcal P$ and set
$B_\alpha=\max_{P\in\mathcal P}
\|MS_\alpha V^\top(b_P-b_{P_0})\|$.
For $0<\eta<1$, with probability at least $1-\eta$,
\begin{equation}
 L_{\widehat P}(\xi)\le\min_{P\in\mathcal P}L_P(\xi)
 +4\alpha\nu B_\alpha\sqrt{2\log\frac{2(N_\pi-1)}\eta},
 \label{eq:selection-oracle}
\end{equation}
where $L_P(\xi)=\|\widehat v_P-v_*\|_Q^2$ is the prediction loss for
that realized training noise.
\end{theorem}

The bound permits selection and fitting with the same observation noise;
its proof controls all pairwise contrasts simultaneously. It does not
assert that the selected score remains unbiased. The family, matrices and
weight must be fixed before that noise. This theoretical selection rule
was not used in M52 or M53; evaluating its operators at molecular scale
is a separate experimental question.

\paragraph{Unbiased comparison.}
The ordinary estimate satisfies
$\widehat v_0=v_*+H^{-1/2}q$, so
$\widehat\delta_P=\delta_P-Vq$. Expanding its score gives
\[
 s_P=\alpha^2\delta_P^\top W_\alpha\delta_P
 -2\alpha^2q^\top V^\top W_\alpha\delta_P
 +\alpha^2q^\top V^\top W_\alpha Vq.
\]
The last term is common across targets. Taking a difference and expectation
proves the first assertion of \cref{thm:selection}. More precisely,
\begin{align}
 (s_P-s_{P'})-(\mathcal E_P-\mathcal E_{P'})
 &=-2\alpha^2q^\top V^\top W_\alpha(b_P-b_{P'}),\\
 \operatorname{Var}(s_P-s_{P'})
 &=4\alpha^4\sigma^2
 \|V^\top W_\alpha(b_P-b_{P'})\|^2.
 \label{eq:score-difference-variance}
\end{align}
The variance contains only known target differences and the noise scale,
not the unknown supervised truth. A fully unbiased risk estimate for each
fixed target is
\begin{equation}
 \widehat{\mathcal E}_P=
 \sigma^2\tr(MS_\alpha^2)+s_P
 -\alpha^2\sigma^2\tr(W_\alpha VV^\top).
 \label{eq:unbiased-risk}
\end{equation}
The correction is common only at fixed $\alpha$ and fixed operators.
Unbiasedness for fixed candidates does not establish unbiasedness after
selecting a candidate.

\paragraph{A pathwise identity.}
With the \emph{same} $q$ used for all fitted candidates, expanding their
actual losses yields
\[
 L_P(q)-L_{P_0}(q)=\mathcal E_P-\mathcal E_{P_0}
 +2\alpha q^\top S_\alpha MS_\alpha V^\top(b_P-b_{P_0}).
\]
Using $\alpha V^\top W_\alpha+S_\alpha MS_\alpha V^\top
=(\alpha K+I)S_\alpha MS_\alpha V^\top
=MS_\alpha V^\top$ gives
\begin{equation}
 (s_P-s_{P_0})-(L_P(q)-L_{P_0}(q))
 =-2\alpha q^\top MS_\alpha V^\top(b_P-b_{P_0}).
 \label{eq:selection-pathwise}
\end{equation}
Thus selection can be analyzed without confusing fixed-candidate expected
risk with the loss of an adaptively selected fitted estimator.

\paragraph{Proof of the probability bound.}
The assumption $q$ is $\nu$-sub-Gaussian means
$\E\exp(h^\top q)\le\exp(\nu^2\|h\|^2/2)$ for every vector $h$.
For Gaussian $q\sim\mathcal N(0,\sigma^2I)$ one can take $\nu=\sigma$.
The standard Chernoff argument applied to each linear form in
\cref{eq:selection-pathwise}, followed by a union bound over $N_\pi-1$
nonreference candidates, shows that with probability at least $1-\eta$
all these contrasts have absolute error at most
\[
 \epsilon_\eta=2\alpha\nu B_\alpha
 \sqrt{2\log\{2(N_\pi-1)/\eta\}}.
\]
If $B_\alpha=0$, every contrast is exact and the conclusion holds with
zero error. On this event, let $P^*$ minimize the realized $L_P(q)$.
Since $s_{\widehat P}\le s_{P^*}$,
\[
 L_{\widehat P}-L_{P_0}\le s_{\widehat P}-s_{P_0}+\epsilon_\eta
 \le s_{P^*}-s_{P_0}+\epsilon_\eta
 \le L_{P^*}-L_{P_0}+2\epsilon_\eta.
\]
This proves \cref{eq:selection-oracle}. It is a conditional guarantee for
the local estimator family, including selection on the same noise used
for fitting. It neither certifies the nonlinear TabPFN pipeline nor
licenses use of test labels to estimate $Q$ or construct candidates.

\subsection{Nonlinear sensitivity and approximation error}
\label{app:nonlinear}
\begin{theorem}[Local response to donor reassignment]
\label{thm:nonlinear}
Suppose $S,r$ are $C^3$ near a supervised stationary point $\theta_0$,
with $H_0=\nabla^2S(\theta_0)\succ0$ and $J_0=Dr(\theta_0)$.
Fix $t_P$ and define
$F_P(\theta,\alpha)=S(\theta)+\alpha\|r(\theta)-t_P\|^2/2$.
For $\alpha$ near zero, $F_P$ has a local branch of strict minima
$\theta_P(\alpha)$ satisfying
\begin{equation}
 \theta_P(\alpha)=\theta_0+
 \alpha H_0^{-1}J_0^\top(t_P-r(\theta_0))+O(\alpha^2).
 \label{eq:local-response}
\end{equation}
For any $C^2$ prediction-risk functional $\mathcal R$, the donor-dependent
first-order term is $\alpha c^\top t_P$, where
$c=J_0H_0^{-1}\nabla\mathcal R(\theta_0)$.
\end{theorem}

\paragraph{Proof of Theorem~\ref{thm:nonlinear}.}
Define
$\Psi_P(\theta,\alpha)=\nabla S(\theta)+
\alpha Dr(\theta)^\top(r(\theta)-t_P)$.
At $(\theta_0,0)$ this vector is zero and its derivative in $\theta$ is
$H_0\succ0$. The implicit-function theorem gives a $C^2$ stationary
branch for small $\alpha$. By continuity its Hessian remains positive
definite, so it consists of strict local minima. Differentiating
$\Psi_P(\theta_P(\alpha),\alpha)=0$ at zero gives
\[
 H_0\theta'_P(0)+J_0^\top(r(\theta_0)-t_P)=0.
\]
Taylor expansion proves \cref{eq:local-response}. Applying the chain
rule to a $C^2$ risk $\mathcal R$ gives
\begin{equation}
 \mathcal R(\theta_P(\alpha))=
 \mathcal R(\theta_0)-\alpha c^\top r(\theta_0)
 +\alpha c^\top t_P+O(\alpha^2),\quad
 c=J_0H_0^{-1}\nabla\mathcal R(\theta_0).
 \label{eq:nonlinear-risk-influence}
\end{equation}
The pair weights are $C_{ij}=c_{ij}/\sqrt{n(n-1)}$, so the
donor-dependent term is
$\sum_{i\ne j}C_{ij}u_{\pi(i)}^\top u_{\pi(j)}$.
This is a quadratic assignment expression in the permutation, involving
pairs of donor choices. The implemented linear assignment instead
optimizes the sum of individual structural similarities. The theorem
does not say that the latter solves the former. A validation-based
approximation to the influence weights would be a different algorithm,
requiring a separately specified experiment.

The statistical reference in \cref{thm:risk} is fixed before drawing
noise, whereas $\theta_0$ here is a stationary point of one realized
supervised objective. The two theorems have different conditioning.
Using a label-fitted $H_0$ inside the statistical theorem without checking
its noise assumptions would be invalid. Likewise, the branch describes
converged local minima; it is not a claim about the finite-epoch AdamW
trajectory used in M52 or M53.

\begin{theorem}[A quantitative local approximation bound]
\label{thm:remainder}
Fix a reference $\theta_c$, a target $t$ and $\alpha\ge0$.
On a convex neighborhood containing $\theta_c$,
suppose $\nabla^2S$ is $L_S$-Lipschitz, $Dr$ is $L_r$-Lipschitz, and
$F=S+\alpha\|r-t\|^2/2$ is $\mu$-strongly convex.
Let $g_c=\nabla S(\theta_c)$, $H_c=\nabla^2S(\theta_c)$ and
$J_c=Dr(\theta_c)$. Let $v_L$ minimize
\[
 g_c^\top v+\tfrac12v^\top H_cv+
 \tfrac\alpha2\|r(\theta_c)+J_cv-t\|^2,
\]
with $H_c+\alpha J_c^\top J_c\succ0$. Assume both $\theta_c+v_L$ and
an interior stationary point $\theta_N$ of $F$ lie in the neighborhood.
Writing $d=\|v_L\|$ and $e_L=r(\theta_c)+J_cv_L-t$,
\begin{equation}
 \|\theta_N-(\theta_c+v_L)\|
 \le\frac1\mu\left[
 \frac{L_Sd^2}{2}
 +\alpha L_r d\|e_L\|
 +\frac{\alpha L_r d^2}{2}(\|J_c\|_{\rm op}+L_rd)
 \right].
 \label{eq:remainder-bound}
\end{equation}
\end{theorem}

\begin{proof}
Taylor's theorem gives
$\|\nabla S(\theta_c+v_L)-g_c-H_cv_L\|\le L_Sd^2/2$ and
$\|r(\theta_c+v_L)-r(\theta_c)-J_cv_L\|\le L_rd^2/2$.
Also $\|Dr(\theta_c+v_L)-J_c\|\le L_rd$.
Subtract the vanishing gradient of the local quadratic model from
$\nabla F(\theta_c+v_L)$. Bound the guidance difference as
\[
 \|(Dr-J_c)^\top e_L+
 Dr^\top\{r-r(\theta_c)-J_cv_L\}\|
 \le L_rd\|e_L\|+(\|J_c\|+L_rd)L_rd^2/2.
\]
Strong monotonicity of $\nabla F$ and $\nabla F(\theta_N)=0$ imply
$\mu\|\theta_N-(\theta_c+v_L)\|\le
\|\nabla F(\theta_c+v_L)\|$, proving the result.
\end{proof}

If the supervised reference is stationary, its Hessian is positive
definite and the target is fixed, then $d=O(\alpha)$; the bound is
$O(\alpha^2)$ under uniform local constants. A risk functional with
local Lipschitz constant $L_{\mathcal R}$ inherits at most
$L_{\mathcal R}$ times the parameter discrepancy. None of these constants
has been estimated for the molecular pipeline. Large residuals,
activation changes, weak curvature or departure from the neighborhood
can make the bound uninformative.

\subsection{A limit of cosine-Gram guarantees}
\label{app:gram-identification}
\begin{proposition}[Identical normalized geometry, different prediction risk]
\label{prop:gram-insufficiency}
There are two raw-feature representations with identical normalized
Gram matrices on the entire population, for which the optimal squared
prediction risks differ, even after context-wise feature standardization.
\end{proposition}
\begin{proof}
Let three states have equal probability and deterministic labels
$(0,-1,1)$. In one dimension set the raw student representations to
$f_0=(-1,1,1)$ and $f_1=(-1,1,2)$. With a fixed encoder-training
normalization of zero mean and unit scale, neither is clipped and both
have normalized rows $a=(-1,1,1)$. A teacher bank with raw rows
$(-2,\tfrac12,\tfrac32)$ is already mean-centered; feature standardization
followed by row normalization yields the same $a$. Both students therefore
have zero off-diagonal Gram mismatch to this teacher on the full population.
For $f_0$, the last two labels are indistinguishable. Their optimal common
prediction is zero, giving squared risk $2/3$. For $f_1$, all states are
distinct and an unrestricted predictor has zero risk. The raw teacher
features likewise permit zero risk. Context-wise standardization is an
invertible affine transformation when the feature variance is nonzero,
so it preserves both the collision in $f_0$ and the distinction in $f_1$.
The fixed encoder-training scaler can have been fitted at a different
initialization, as in the implemented procedure.
\end{proof}
This construction concerns the information controlled by the loss, not
a measured failure of TabPFN. Normalized Gram equality constrains neither
state-dependent radii nor a coordinate-dependent predictor. It precludes
a distribution-free downstream guarantee based solely on cosine-Gram
matching. A useful prediction theorem must additionally control the
learning operator or the feature-to-prediction map, as the assumptions
in \cref{thm:risk,thm:nonlinear} do.

\subsection{Checkable implications and illustrative verification}
\label{app:theory-checks}
The analysis yields concrete diagnostics. The variance term is common
across donor targets only when the local matrices and noise model are
shared; nonlinear trajectory-dependent curvature can break this
separation. Relative donor quality depends on projected mismatch, so
mean fingerprint similarity is insufficient to establish it. A correct
same-molecule target cannot be improved by reassignment in the fixed
local model. Finally, the useful weight depends on teacher bias and
observation noise. These are conditional predictions to test, not
quantities inferred from the benchmark task-win counts.

\begin{figure}[ht]
\centering
\includegraphics[width=0.95\textwidth]{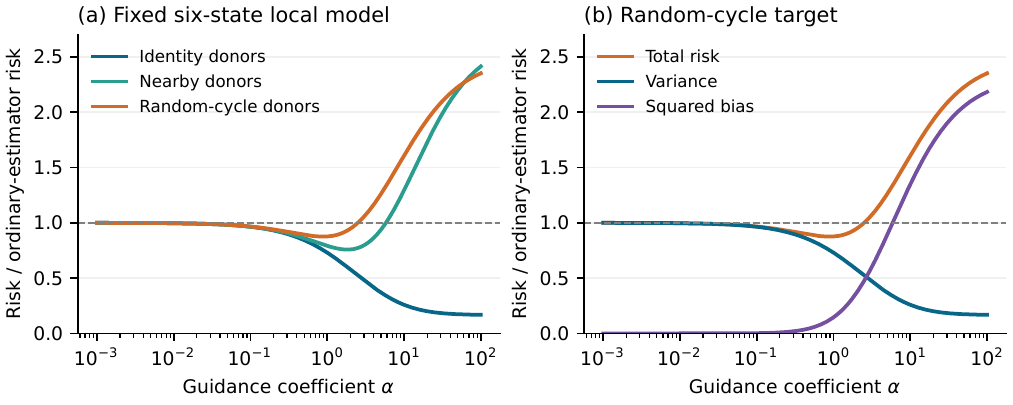}
\caption{Illustrative local model, not molecular benchmark results.
Left, exact risk for identical, nearby and random-cycle donor targets in
a fixed six-state cosine model. The ordinary estimator has risk ratio one.
Right, decomposition for the random-cycle target into variance and squared
bias. Weak guidance can reduce risk even for this target, while larger
weights can make its mismatch dominate. All curves use fixed inputs and
the analytic formula in \cref{thm:risk}; an exact second-moment quadrature
independently reproduces the displayed values.}
\label{fig:theory-risk}
\end{figure}

The accompanying numerical script checks the exact risk identity using
finite-support noise with covariance $\sigma^2I$, the ranking and
null-space identities, unbiased score contrasts and their exact variances,
the pathwise selection identity, derivatives, the correlated-noise
counterexample, the weight-dependent ranking and its crossing weight, and the nonlinear local approximation on a small smooth model. It also
generates \cref{fig:theory-risk} from a six-state cosine representation.
These are mathematical illustrations and implementation checks, separate
from the molecular experiments. The script never changes a benchmark
prediction or selects a molecular hyperparameter.

For the figure, unit-circle representations are
$a_i(\theta)=(\cos\theta_i,\sin\theta_i)$, with reference and noiseless
parameter $\theta_*=(-1.1,-0.9,0.1,0.3,1.5,1.8)$.
The relation vector contains $\cos(\theta_i-\theta_j)/\sqrt{30}$.
We fix its Jacobian at $\theta_*$, set $H=Q=I_6$ and $\sigma^2=0.02$,
and use teacher relations at $\theta_*$.
Nearby donors swap $(1,2)$, $(3,4)$ and $(5,6)$; the seeded random cycle
is $(1\ 3\ 6\ 2\ 4\ 5)$. The ordinary-estimator risk is $6\sigma^2=0.12$.
This parameter-risk illustration does not simulate TabPFN or fit molecules.

\FloatBarrier
\section{The Ranking Variable of \texorpdfstring{\cref{thm:risk}}{the risk theorem}, Measured}
\label{app:mismatch}
\Cref{thm:risk} states that donor assignments share one variance-reduction
term and are ordered only by teacher mismatch \emph{projected} through
supervised curvature and the prediction metric. That is a statement about a
specific quantity, so we measure it on the executed banks rather than only
observing its predicted consequence. We report two statistics: the raw
mismatch, which ignores the projection, and a projected mismatch that forms
the relation Jacobian exactly. Neither reads a label, a split, a validation
row, a test row or a score; both use only adapted and frozen encoder
features, the standardized teacher bank and the stored donor permutations.

\paragraph{Raw mismatch.}
Let $A\in\R^{n\times2048}$ hold the row-normalized student features of a
reference solution over a seed's $n$ fit states, after the same
standardization and clipping the guidance loss applies, and let
$T_\pi\in\R^{n\times512}$ hold the row-normalized teacher rows under
assignment $\pi$. The full-bank guidance loss
\begin{equation}
 L(\pi)=\frac{1}{m}\sum_{i\ne j}
 \big(a_i^\top a_j-u_{\pi(i)}^\top u_{\pi(j)}\big)^2,
 \qquad m=n(n-1),
 \label{eq:mismatch-definition}
\end{equation}
is the empirical analogue of $\|\delta_P\|^2$ at that reference. Both Grams
have unit diagonal, which is also why no assignment drives $L$ to zero: the
teacher Gram's off-diagonal spectrum is fixed and a 2,048-dimensional student
Gram cannot reproduce a 512-dimensional one exactly. That unit diagonal also
makes the residual
$\Delta_\pi=AA^\top-T_\pi T_\pi^\top$ hollow---exactly so unless a row is
held off zero by the $10^{-6}$ floor of \cref{sec:method}, which no row on
the executed banks is---so the trace identities give
\begin{equation}
 L(\pi)=\frac{\|A^\top A\|_F^2-2\|A^\top T_\pi\|_F^2+\|T^\top T\|_F^2}{m}.
 \label{eq:mismatch-exact}
\end{equation}
Two of those three terms cannot depend on the assignment: every $\pi$
reorders one fixed teacher bank, so $\|T^\top T\|_F^2$ is invariant, and the
student term does not involve $\pi$ at all. The entire raw ordering is
therefore carried by the cross-alignment $\|A^\top T_\pi\|_F^2$.

\paragraph{Projected mismatch.}
Write $r$ as a function of the features and let
$J_A=\partial r/\partial A$ be the Jacobian of the relation map in the
features, so that for the encoder $J=J_AE$ with $E=\partial A/\partial\theta$.
The assignment enters \cref{thm:risk} only through
$V^\top\delta_P=H^{-1/2}E^\top g_P$ with
\begin{equation}
 g_P=J_A^\top\delta_P=-\tfrac{2}{m}\,\Delta_\pi A,
 \qquad
 \|g_P\|^2=\frac{4\|\Delta_\pi A\|_F^2}{m^2},
 \label{eq:projected-definition}
\end{equation}
and the same trace identities evaluate this in $O(nd^2+d^3)$ as
\begin{equation}
 \|g_P\|^2=\frac{4\{\tr(P^3)-2\tr(PXX^\top)+\tr(XSX^\top)\}}{m^2},
 \label{eq:projected-exact}
\end{equation}
with $P=A^\top A$, $X=A^\top T_\pi$ and $S=T^\top T$. Only $S$ is invariant
here, so the projected ordering is not a relabelling of the raw one. If $H$
is the Gauss--Newton curvature $E^\top E$ of a supervised loss written in the
features and the prediction metric $Q$ equals $H$, then $M=I$ and, as
$\alpha\to0$,
\begin{equation}
 \delta_P^\top W_\alpha\delta_P
 \longrightarrow
 \|\Pi_{\operatorname{range}E}\,g_P\|^2\le\|g_P\|^2 ,
 \label{eq:projected-identification}
\end{equation}
so \cref{eq:projected-definition} is the ranking variable of
\cref{thm:risk} with the encoder's reachable subspace relaxed away. What the
raw mismatch omits and this does not is exactly $J_A$: components of
$\delta_P$ that no feature perturbation can realize are counted by
\cref{eq:mismatch-definition} and discarded by
\cref{eq:projected-definition}, and the theorem says they cannot affect risk.

\Cref{eq:mismatch-exact,eq:projected-exact} are algebraic identities rather
than approximations, and \texttt{scripts/verify\_mismatch\_identity.py}
confirms both against the materialized $n\times n$ definitions: every arm on
a 2{,}500-state subsample, and the projected form on a full bank for the seed
whose D and C values are closest, where the two agree to $10^{-16}$ relative
error and the three traces of \cref{eq:projected-exact} do not nearly
cancel ($\tr(P^3)$ exceeds the numerator by a factor of $1.01$).

That script needs the banks.
\texttt{scripts/verify\_mismatch\_closed\_form.py} needs nothing beyond the
delivered package: it checks the same two identities on random
row-normalized inputs over eight shape and assignment cases, covering
wider-student and wider-teacher geometries as well as the identity and
permuted assignments, and agrees to better than $10^{-15}$ relative error
throughout. A reader without the run directories can therefore still verify
the algebra of \cref{eq:mismatch-exact,eq:projected-exact}, though not the
measurement made with it.

\paragraph{Result.}
\Cref{tab:mismatch} reports the mean over the five seeds at two references:
ordinary adaptation at the guided rate (F3), which is the supervised solution
the decomposition expands around, and the frozen foundation (C0), which is
not. Both statistics give the ascending order $D<C<R\approx S$ at both
references, and both put C below R in all five seeds. What the projection
changes is the \emph{spacing}. At F3 the raw mismatch separates D from C by
$17.63\%$ and C from R by a further $44.58\%$; the projected mismatch
separates D from C by $0.25\%$ and C from R by $1.71\%$, and the sign of the
D--C difference is no longer stable, with C below D in two of the five seeds.
The projection shrinks $(C-D)/(R-C)$ from $0.336$ to $0.144$.

\begin{table}[h]
\centering
\caption{Mismatch per off-diagonal pair at two reference solutions, averaged
over the five seeds. \emph{Raw} is \cref{eq:mismatch-definition};
\emph{projected} is \cref{eq:projected-definition} in units of $10^{-7}$.
Lower is the condition \cref{thm:risk} ranks by.}
\label{tab:mismatch}
\small
\begin{tabular}{@{}lrrrr@{}}
\toprule
& \multicolumn{2}{c}{At ordinary adaptation F3}& \multicolumn{2}{c}{At frozen CheMeleon C0} \\
\cmidrule(lr){2-3}\cmidrule(lr){4-5}
Assignment & Raw & Projected & Raw & Projected \\
\midrule
D (same molecule) & 0.01965 & 2.0757 & 0.01385 & 1.1446 \\
C (structure-assigned) & 0.02311 & 2.0809 & 0.01981 & 1.5350 \\
S (random single cycle) & 0.03342 & 2.1167 & 0.03838 & 2.9733 \\
R (cycle-matched random) & 0.03342 & 2.1164 & 0.03838 & 2.9729 \\
\bottomrule
\end{tabular}

\end{table}

\paragraph{Reading.}
First, the quantity the theory names reproduces the measured arm ordering of
\cref{sec:q1,sec:q2} without observing any score, in both its raw and its
projected form. Second, and more sharply, the projection reproduces which
contrasts the experiment can separate and which it cannot. It collapses D
against C to a quarter of a percent with an unstable sign---and the measured
C$-$D transfer gain is $+0.00094$ nMAE with a crossed interval
$[-0.00846,+0.01054]$ that straddles zero. It leaves C a clear and
sign-stable margin below R---and the measured C$-$R gain is $+0.01952$ with
$[+0.00693,+0.03245]$, which excludes zero. The raw mismatch gets the
ordering right but over-separates the pair the data cannot distinguish; the
projected mismatch, which is what \cref{thm:risk}'s ranking variable reduces
to under the identification above, gets
both the ordering and the separation structure right. Third, R and S differ
by $1.6\times10^{-4}$ in relative terms, far below the C--R gap, although one
is a single $n$-cycle and the other is near-involutive: the criterion is
blind to cycle type, as \cref{prop:cycle-class} implies and as the benchmark and
transfer outcomes for those two arms also were. Donor Tanimoto, by contrast,
separates C ($0.609$) from R ($0.116$) but is degenerate for D, so it cannot
rank the arm that in fact wins; one projected number orders all four.

\paragraph{It can be computed before training.}
The C0 column needs only the frozen foundation's features and the teacher
bank, so it exists before any adaptation has been run: no gradient step, no
label, no validation row, no score. On this machine, forming $P$ and
$\tr(P^3)$ for one seed takes $0.5$ s and each further donor map $0.3$ s, so
ranking all four costs $1.6$ s of CPU. Ranking them by training instead costs
four encoder fits per seed at $854$--$883$ s of GPU each. The ranking the
cheap statistic gives is $D<C<R\approx S$, and it asserts three things. Two
hold on every evaluation: C below R, which the benchmark (42 against 26 task
means improved) and both transfer scales agree with, and R indistinguishable
from S, which the benchmark agrees with (26 against 28 of 58). The third, D
below C, holds on the benchmark (45 against 42) and on the organizer transfer
scale and is reversed on the raw transfer scale by $0.08\%$---the one
contrast whose interval straddles zero. A correspondence can therefore be
screened before it is trained, which is what \cref{app:selection} assumes and
could not previously evaluate.

\paragraph{Limitation.}
\Cref{eq:projected-identification} relaxes away the encoder Jacobian, and
identifies the supervised curvature with a Gauss--Newton form and the
prediction metric with that same curvature. Neither $E$, nor $H$, nor $Q$ is
formed, and the limit is taken at small $\alpha$ rather than at the executed
weight. The agreement reported above is therefore evidence that the
identified mechanism is the operative one, and that forming the relation
Jacobian moves the diagnostic toward the measurement; it is not a
verification of the full projection or of the local model's assumptions. The
C0 column is a secondary check and behaves differently---there the projection
leaves the D--C separation at $34.11\%$---which is consistent with C0 not
being a supervised stationary point, the reference the expansion assumes. The
screening comparison above is retrospective on four candidates in one study,
chosen before any of this was measured but evaluated on the same data; it
shows the statistic would have ordered them, not that it ranks correspondences
in general, and nothing here extends it to another teacher or student.

\FloatBarrier
\section{Extended Literature Review and Objective-Level Positioning}
\label{app:related}
This section locates the implemented method within prior work and identifies
which comparisons the present experiments support. It is a literature
comparison, not an additional performance leaderboard. None of the methods
in \cref{tab:literature} was newly trained for this manuscript revision.

\subsection{The closest methods and their correspondence assumptions}
\begingroup
\small
\setlength{\tabcolsep}{5pt}
\renewcommand{\arraystretch}{1.15}
\begin{longtable}{@{}>{\raggedright\arraybackslash}p{0.23\textwidth}>{\raggedright\arraybackslash}p{0.22\textwidth}>{\raggedright\arraybackslash}p{0.20\textwidth}>{\raggedright\arraybackslash}p{0.27\textwidth}@{}}
\caption{Closest methodological connections. Correspondence describes how
examples or entities are paired, not a claim that every cited paper uses
the same experimental protocol. The final column identifies the distinction
that must be preserved when interpreting our results. No method in this
table was implemented, trained or run as a baseline for this work: the rows
compare published descriptions, not measured scores.}
\label{tab:literature}\\
\toprule
Prior work & Transferred object & Correspondence & Present distinction\\
\midrule
\endfirsthead
\toprule
Prior work & Transferred object & Correspondence & Present distinction\\
\midrule
\endhead
\bottomrule
\endfoot
KD / FitNets \citep{hinton2015distilling,romero2015fitnets}
& Predictions / intermediate features
& Paired teacher--student inputs
& Relations allow different feature dimensions without a learned coordinate map.\\
PKT \citep{passalis2018pkt}
& Probability distributions derived from pairwise similarities
& Corresponding examples
& We use squared cosine-Gram errors and explicitly vary donor identity.\\
RKD \citep{park2019rkd}
& Inter-example distances and triplet angles
& Corresponding examples
& Our target is a pairwise cosine matrix with a fixed donor permutation.\\
CCKD \citep{peng2019cckd}
& Instance-correlation matrices, with a kernel expansion
& Corresponding examples
& The correlation target is the teacher's own; we replace whose vector supplies it.\\
IRG \citep{liu2019irg}
& Instance features, their pairwise edges, and layer transformations
& Corresponding examples
& Our graph has the same vertices and a permuted edge set, which no prior row varies.\\
SPKD \citep{tung2019similarity}
& Row-normalized activation Gram matrices
& Corresponding examples
& Our normalization acts on feature rows before the Gram; these objectives differ.\\
CRD / ReSSL \citep{tian2020crd,zheng2021ressl}
& Contrastive representations / similarity distributions
& Paired representations / augmented views
& Our frozen teacher and donor mapping remain fixed during supervised adaptation.\\
MolCLR / iMolCLR \citep{wang2022molclr,wang2022imolclr}
& Augmentation-based molecular relations; chemically informed negative weights
& Molecular views and contrasting examples
& Chemical similarity selects a bijection here, rather than weighting negative pairs.\\
GraphMVP / 3D Infomax / GeomGCL
\citep{liu2022graphmvp,stark2022infomax,li2022geomgcl}
& Relations between 2D and 3D molecular views
& Views of the same molecule
& The executed guidance uses frozen MiniMol vectors and 2D donor similarity.\\
MMFRL \citep{zhou2025mmfrl}
& Relative-similarity distributions from auxiliary modalities
& Molecules represented across modalities
& We isolate permutations of a single teacher bank under a common downstream predictor.\\
GLACIER \citep{nguyen2026glacier}
& Fixed MiniMol and MolFormer embeddings, projected contrastive loss
& Matching molecules across a fused multimodal student and teachers
& We vary donor correspondence in a cosine-Gram objective; MiniMol distillation itself is prior art.\\
ARK \citep{lim2026ark}
& Interatomic relational vectors for potential models
& Atomic interactions within structures
& Our relations are between whole-molecule representations for assay prediction.\\
Molecular TFMs / Monroe
\citep{benhicham2026tfm,banaszewski2026monroe}
& Molecular representations used by an in-context predictor
& Labeled context and query molecules
& The encoder-plus-TabPFN design is prior art; our intervention is adaptation.\\
MolPAIR \citep{lee2026molpair}
& Pairwise residual information at inference
& Query--reference molecular pairs
& Guidance changes encoder weights during training; MolPAIR changes the prediction procedure.\\
Molecular KD scalability \citep{sheshanarayana2025kdscalability}
& Teacher predictions and representations for molecular property models
& Paired teacher--student molecules
& Its gains are measured against training without distillation; our contrast holds the penalty fixed and varies only which molecule donates each target.\\
Present study
& Frozen teacher cosine relations
& Structure assignment, random cycle, or identity
& Exact donor-control analysis and conditional risk criteria, with matched readouts.\\
\end{longtable}
\endgroup

GLACIER also makes a fixed molecular teacher bank an established design
\citep{nguyen2026glacier}. Its student fuses graph, SMILES and descriptor
representations, with learned projection heads and a contrastive objective.
Our study retains the CheMeleon architecture and varies whole-molecule
correspondence under a cosine-Gram loss and a matched TabPFN readout.
GLACIER was not run as a baseline, and the reason is the design of this
study rather than an omission: running it would mean implementing its
multimodal student and its inputs, which changes the architecture, the
teacher set and the objective at once---the confound these controls exist
to remove. The present results therefore establish neither
superiority to its system nor the novelty of MiniMol-to-student transfer.
Its auxiliary modalities include Morgan fingerprints, so arm B---Tanimoto
similarities used directly as targets---has the closest published
antecedent of any arm here, differing in the loss and in that B's targets
replace the teacher's relations rather than supplementing them.

\subsection{Feature, Gram, and probability normalization are different}
Let $Z$ and $V$ collect student and teacher features. Write
$\mathcal N_\epsilon(Z)_i=z_i/\max(\|z_i\|_2,\epsilon)$.
The executed similarity target uses
\[
 K_{\cos}(Z)=\mathcal N_\epsilon(Z)\mathcal N_\epsilon(Z)^\top.
\]
SPKD constructs an activation Gram first and then normalizes its rows
\citep{tung2019similarity}. In the same notation its matrix operation is
$\mathcal N_\epsilon(ZZ^\top)$, where row normalization now acts on
an $n\times n$ matrix. These operations need not commute:
\[
 \mathcal N_\epsilon(ZZ^\top)
 \ne \mathcal N_\epsilon(Z)\mathcal N_\epsilon(Z)^\top.
\]
They also induce different derivatives and scale sensitivities.
For example, with $Z=\left[\begin{smallmatrix}1&0\\1&1\end{smallmatrix}\right]$
and inactive norm floors,
\[
 K_{\cos}(Z)=
 \begin{bmatrix}1&1/\sqrt2\\1/\sqrt2&1\end{bmatrix},\qquad
 \mathcal N_\epsilon(ZZ^\top)=
 \begin{bmatrix}1/\sqrt2&1/\sqrt2\\1/\sqrt5&2/\sqrt5\end{bmatrix}.
\]
The second matrix is not even symmetric in general.
Accordingly, D is our same-molecule cosine-guidance control, not an
implementation of every published similarity-preserving loss.

Probabilistic transfer and relation-distribution objectives
\citep{passalis2018pkt,zheng2021ressl,zhou2025mmfrl} introduce another
choice: a distribution over neighbors. For eligible neighbors
$\mathcal N_i$, a common form is
\[
 q_\tau(K)_{ij}=
 \frac{\exp(K_{ij}/\tau)}
 {\sum_{k\in\mathcal N_i}\exp(K_{ik}/\tau)},\qquad j\in\mathcal N_i.
\]
Temperature, diagonal masks and the loss applied to this distribution are
part of the method. PKT instead normalizes shifted cosine affinities
\citep{passalis2018pkt}; for unit rows and a positive denominator,
\[
 q_{\rm PKT}(K)_{ij}=\frac{1+K_{ij}}
 {\sum_{k\ne i}(1+K_{ik})},\qquad j\ne i,
\]
and minimizes teacher-to-student KL divergence. This differs from a
temperature-softmax parameterization. MMFRL uses cross-entropy between learned
and auxiliary-modality relative-similarity distributions. Our squared
cosine loss retains numerical similarity magnitudes and does not apply
this softmax transformation. A comparison that changes both the loss and
donor mapping cannot identify which change caused an improvement.
The proposed follow-up therefore crosses a small, validation-fixed set of
losses with identity and structure assignments.

Relation-based distillation is also being revised at the level of what the
relation encodes, rather than whether one is present. VRM reports that
relation-based objectives had fallen behind instance-matching ones, and
closes that gap by replacing pairwise sample affinities with a graph over
inter-sample, inter-class and inter-view correlations whose unreliable edges
are pruned \citep{zhang2025vrm}. We take no position on that comparison, and
its setting is not ours; what matters here is that a published result makes
the encoding of the relation, and not only its presence, a determinant of
what transfers. Our squared cosine target is accordingly one point in a space
of objectives and not a representative of it, which is why the cross above
varies the loss form against the assignment rather than either alone, and why
an assignment ordering measured under one relational loss is in the first
instance evidence about that loss.

\subsection{Why the Morgan assignment is a surrogate for relation matching}
The connection to graph matching can be made exact without a new
optimization claim. For a fixed student, put
$K=\off(AA^\top)$ and $T=\off(UU^\top)$. Since every feasible permutation
preserves $\|PTP^\top\|_F$,
\begin{equation}
 \argmin_{P\in\mathcal P}\|K-PTP^\top\|_F^2
 =\argmax_{P\in\mathcal P}\tr(K^\top PTP^\top).
 \label{eq:qap-connection}
\end{equation}
Here $\mathcal P$ can enforce the no-self-donor constraint. Expanding the
trace shows that this objective couples two assignments:
\[
 \tr(K^\top PTP^\top)
 =\sum_{i,j,a,b}K_{ij}T_{ab}P_{ia}P_{jb}.
\]
It is the familiar quadratic graph-matching form
\citep{vogelstein2015faq}; Gromov--Wasserstein methods similarly compare
relations through a coupling \citep{xu2019gromov}.
The executed Morgan objective instead maximizes
$\sum_{i,a}s_{ia}P_{ia}$, up to its numerical tie perturbation. This is
a linear assignment based on chemistry, selected before student training.

Three optimization targets must therefore be distinguished: chemical
donor similarity, agreement with a fixed student's relations, and downstream
prediction risk. \Cref{eq:qap-connection} links only the middle target to
graph matching. \Cref{thm:risk} involves the additional
curvature- and task-weighted mismatch $\delta_P^\top W_\alpha\delta_P$.
Neither minimizing a Gram loss nor maximizing Morgan similarity is a
general solution of that statistical objective.
The fingerprint assignment is a transparent, label-free surrogate, with
the donor perturbation bound in \cref{eq:perturbation} stating the extra
teacher-smoothness assumption needed to bound deviation from identity
guidance. That bound does not identify the assignment minimizing
student--teacher mismatch.
We do not claim that a graph-matching or transport solver was executed.

Kernel alignment gives another useful connection
\citep{cortes2012alignment,kornblith2019cka}. Centered kernel alignment
normalizes an inner product of centered Gram matrices. Our loss uses an
uncentered, off-diagonal squared discrepancy after feature standardization,
clipping and row normalization. Those preprocessing steps do not make it
the same objective as centered kernel alignment. High representation
similarity also leaves the downstream predictor and label relationship to
be assessed separately.

\subsection{What regularization theory explains, and what it does not}
The interpretation of distillation as regularization has substantial
precedent. \citet{yuan2020smoothing} connect prediction distillation to label
smoothing. \citet{mobahi2020selfdistillation} analyze repeated distillation
through spectral regularization in a Hilbert space.
\citet{menon2021distillation} study teacher class probabilities and a
bias--variance tradeoff; \citet{das2023noise} analyze self-distillation with
label noise. Our conditional law specializes quadratic estimation to a
\emph{relational} Jacobian $J$, donor target $t_P$ and prediction metric
$Q$. The useful distinction is the projected donor mismatch: an unchanged
teacher spectrum does not fix its contribution to risk.
Student--teacher deviations can themselves be beneficial
\citep{nagarajan2023deviations}, reinforcing the need to measure
downstream prediction rather than alignment alone.

The S arm also differs from random-teacher distillation
\citep{sarnthein2023random}. S retains a trained MiniMol encoder and permutes
its output rows once, whereas that work studies untrained teacher
parameters and teacher--student training dynamics. This distinction
prevents a result about randomly initialized teachers from becoming
evidence that arbitrary molecular reassignment must help.

A second connection is geometric. Barlow Twins regularizes cross-view
feature correlations \citep{zbontar2021barlow}; VICReg explicitly controls
variance and covariance alongside view agreement \citep{bardes2022vicreg}.
Our permutation-averaged penalty instead has the frame term
$\|A^\top A\|_F^2$ and the centroid term
$-2\mu\|\sum_i a_i\|^2$ in \cref{eq:frame-potential}.
The sign of $\mu$ changes the centroid preference. This identity does not
by itself assert whitening, prevent collapse in the full training problem,
or equate the implemented single fixed cycle with a newly sampled
permutation at every update. These distinctions suggest train-only
covariance and gradient diagnostics, not additional empirical results.

\subsection{Molecular representations and the matched-readout estimand}
The student architecture inherits the message-passing framework
\citep{gilmer2017neural}, directed-bond representation learning
\citep{yang2019representations}, and the Chemprop implementation
\citep{heid2024chemprop}. The contribution is an adaptation objective
and its analysis, not the directed-bond update itself.
Pretraining choices can change transfer behavior
\citep{hu2020pretraining}; chemically informed pair construction
\citep{wang2022imolclr} is also established. Our comparison asks which
teacher molecule should supply each relation target while controlling the
downstream computation.

The 2D/3D literature provides a different use of molecular geometry
\citep{liu2022graphmvp,stark2022infomax,li2022geomgcl}.
In the executed experiments, structure guidance does not mean access to
three-dimensional coordinates at prediction time. MiniMol's learned
representation supplies the teacher signal; Morgan fingerprints define
the assignment. Activity cliffs further caution against identifying
structural similarity with property smoothness
\citep{vantilborg2022cliffs}. The method retains the student's own labels.

The estimand is improvement under the specified TabPFN recipe.
Results from another loss, model capacity, context size or predictor
would answer a different comparison. The molecular-TFM literature already
motivates strong frozen-representation baselines
\citep{benhicham2026tfm,banaszewski2026monroe}, the second of which reports
frozen MiniMol and frozen CheMeleon read by a prior-data-fitted predictor as
state-of-the-art variants in their own right---the design of our T and C0
arms, though not their exact configuration. The arm that finishes ahead of
every adapted student in \cref{sec:q3} is therefore a published pairing and
not a baseline of our choosing.
Our 58-task study includes frozen CheMeleon, and M54 adds frozen CheMeleon
and direct frozen MiniMol readouts on the transfer campaign
(\cref{sec:q3}). The literature motivated those comparisons; it does not
supply their scores, and the measured outcome---the frozen teacher ahead of
every adapted student---is reported whether or not it favors the method.

A tabular in-context evaluation on biomolecular endpoints bears on this
design twice over \citep{guan2026tabularicl}: such a predictor is reported
competitive on those endpoints only when the representation handed to it is
expressive, and its accuracy is reported to fall under holdouts that are not
random. The first is consistent with \cref{sec:q3}, where the frozen teacher
read directly finishes ahead of every adapted student, and it is why those
frozen readouts are reported as baselines a method must beat rather than as
weak controls. The second applies to every arm alike and so bounds the
absolute level rather than the paired contrasts; it is one reason the nested
scaffold subset is reported beside the primary cohort instead of pooled into
it.

\subsection{Evaluation units, chemical shift, and practical effect}
MoleculeNet and TDC organize molecular prediction tasks
\citep{wu2018moleculenet,huang2021tdc}; their endpoints need not be independent.
Across-dataset comparisons \citep{demsar2006comparisons} and training
variation \citep{bouthillier2021variance} address different uncertainty units.
Our win counts describe a related task panel; five fitted repetitions
are not five independent medicinal chemistry campaigns.

Temporal validation \citep{sheridan2013timesplit} and simulated project
evolution such as SIMPD \citep{landrum2023simpd} motivate testing under
changes in chemical series and data collection. ExpansionRx supplies one
released time split. Our nested scaffold subset adds a structural-overlap
restriction; it is neither a replacement temporal experiment nor an
independent new campaign.

The crossed resampling analysis follows the product-reweighting principle
for data arrays \citep{owen2007pigeonhole,owen2012arrays}.
Those works analyze particular statistics and assumptions; they do not
automatically establish coverage for our nonlinear normalized metrics,
missing labels and five observed fitted repetitions. We therefore report
the added intervals as post-hoc sensitivity ranges.
Practical comparisons also require decision-relevant effect sizes
\citep{ash2025comparison}. A future campaign should prespecify an assay-utility
threshold; this study establishes none.

\FloatBarrier
\section{Architecture and Executable Data Flow}
\label{app:architecture}
The intervention changes the training objective and donor correspondence,
while retaining the original CheMeleon architecture. There is no feature
concatenation with MiniMol, no cross-attention module, and no teacher at
inference. ``Structure'' refers to chirality-aware molecular graph
fingerprints used to assign donors; it does not mean that this pipeline
consumes three-dimensional coordinates.

\subsection{Directed bond encoder}
For a graph with atom attributes $x_v$ and directed bond attributes $e_{vw}$,
write the inherited message-passing block as
\begin{align}
 q_{vw}&=W_i[x_v\Vert e_{vw}],\\
 h_{vw}^{(0)}&=\tau(q_{vw}),\\
 m_{vw}^{(\ell)}&=\sum_{u\in\mathcal N(v)\setminus\{w\}}h_{uv}^{(\ell-1)},\\
 h_{vw}^{(\ell)}&=\tau\{q_{vw}+W_hm_{vw}^{(\ell)}\},\\
 h_v&=\tau\!\left(W_o[x_v\Vert\sum_{u\in\mathcal N(v)}h_{uv}^{(L-1)}]+b_o\right),\\
 f_\theta(x)&=|V(x)|^{-1}\sum_{v\in V(x)}h_v\in\mathbb R^{2048}.
 \label{eq:architecture-dmpnn}
\end{align}
Here $\tau$ is ReLU, reverse-edge exclusion prevents immediate backtracking,
and the incoming messages to $v$ are used before atom pooling. The bond
update reuses the \emph{preactivation} $q_{vw}$, not the activated
$h_{vw}^{(0)}$. The checkpoint supplies the depth and all architectural
hyperparameters; the source pretraining recipe specifies depth six and
hidden width 2,048. The adaptation code reconstructs
\texttt{BondMessagePassing} from the serialized hyperparameters, loads its
weights strictly, and asserts exactly 8,714,240 encoder parameters.
Pooling is \texttt{MeanAggregation}. The foundation checkpoint SHA-256 is
\begin{center}\small
\texttt{c376624d3407204e780a0ed13a9ac097cc9bb1c13ef89cdbc633c1715c183651}.
\end{center}
These are inherited model components
\citep{yang2019representations,heid2024chemprop,burns2025chemeleon}, not
architectural contributions of this study.

The temporary head has parameters
$W_1\in\mathbb R^{128\times2048}$ and
$W_2\in\mathbb R^{58\times128}$, with biases:
\[
 h_\phi(z)=W_2\operatorname{ReLU}(W_1z+b_1)+b_2.
\]
The guidance branch instead computes normalized rows of $z$ and the frozen
512-dimensional MiniMol vectors. Both produce a $b\times b$ Gram matrix;
no learned projection between their unequal feature widths is required.
Only off-diagonal entries enter the loss. Teacher rows are never optimized,
and teacher donors never replace the student's supervised labels.

\subsection{Three distinct normalizations}
Let $\mathcal B_r$ be repetition $r$'s eligible encoder-training bank and
$\mathcal C_t$ a downstream endpoint's context. The normalization stages are
\begin{align}
 z_i^{\rm train}&=\clip[(f_\theta(x_i)-\mu_{0,r})/s_{0,r},-6,6],
 &&(\mu_{0,r},s_{0,r})\text{ fixed from }f_{\theta_0}(\mathcal B_r),\\
 a_i&=z_i^{\rm train}/\max(\|z_i^{\rm train}\|,10^{-6}),
 &&\text{student cosine-guidance rows},\\
 \widetilde z_{at}(x)&=\clip[(f_{\theta_a}(x)-\mu_{at}^{\rm ctx})/
                       s_{at}^{\rm ctx},-6,6],
 &&(\mu_{at}^{\rm ctx},s_{at}^{\rm ctx})\text{ fitted on }\mathcal C_t.
\end{align}
MiniMol has its own training-bank feature scaler followed by clipping and
row normalization. At inference, the raw encoder output is freshly scaled
on each endpoint context. The prediction is
\[
 \widehat y_{at}(x)=\operatorname{TabPFN}_{\psi}
 \big(\{(\widetilde z_{at}(x_i),y_{it}):i\in\mathcal C_t\},
      \widetilde z_{at}(x)\big).
\]
The pretrained TabPFN weights $\psi$ and inference recipe are fixed across
arms. There is no gradient through this predictor during encoder
adaptation. ``Matched readout'' fixes the algorithm, not its numerical
predictions: changing the encoder changes the context and query features.

\begin{algorithm}[ht]
\caption{Executed guided encoder and matched readout}
\label{alg:executed}
\begin{algorithmic}[1]
\REQUIRE Foundation encoder $\theta_0$; eligible states $\mathcal B_r$;
eligible labels and measurement counts; frozen teacher bank; fixed arm $a$.
\STATE Fit training-bank normalization using $\theta_0$ and teacher rows.
\STATE Fix donors: structure assignment C, random single cycle S, or identity D.
\STATE Initialize $\theta\leftarrow\theta_0$ and the paired temporary head $\phi$.
\FOR{epochs $1,\ldots,20$}
\STATE Shuffle unique states with the paired encoder seed.
\FOR{state minibatches $I$}
\STATE Compute $z_I$, temporary predictions, and the count-weighted
loss in \cref{eq:supervision}.
\STATE Compute $\widehat{\mathcal L}_\pi$ from two normalized Gram matrices;
use Morgan targets for B and zero auxiliary loss for F1/F3.
\STATE Update $\theta,\phi$ by the specified AdamW step on
$\widehat{\mathcal L}_{\rm sup}+\lambda\widehat{\mathcal L}_\pi$.
\ENDFOR
\ENDFOR
\STATE Discard $\phi$; freeze the epoch-20 encoder and export native features.
\FOR{downstream endpoints $t$}
\STATE Fit a fresh context scaler; apply it to context and blind queries.
\STATE Fit/predict with the fixed eight-member TabPFN procedure.
\STATE Save predictions and provenance before scoring test targets.
\ENDFOR
\end{algorithmic}
\end{algorithm}

\subsection{Computational consequences}
Each minibatch guidance computation costs
$O(b^2(d_s+d_t))$ for $d_s=2048,d_t=512$, with $O(b^2)$ Gram storage.
It introduces no new trainable teacher or alignment parameters. The
structure assignment is less scalable: a dense $n\times n$ float32
similarity matrix requires $4n^2$ bytes, approximately 0.64 GB at
$n=12{,}600$, before solver and temporary-array overhead. Global assignment
also incurs a substantial preprocessing cost. The present study does not
show that this extra cost improves on identity donors. TabPFN dominates
the recorded fit/predict stage totals. These costs are part of the
comparison, even though the teacher is absent at inference.

\section{Detailed Protocol and Resources}
\label{app:protocol}

\subsection{Encoder conditions and paired repetitions}
\label{app:hyperparameters}
Table~\ref{tab:hyperparameters} records the shared encoder and downstream
settings. All adapted models retain CheMeleon's original bond-message-passing
architecture and its 8,714,240 encoder parameters. The same foundation weights
initialize every fit. Within a repetition, the initial temporary head and
state order are paired across arms. Split seeds $(42,117,709,1701,9001)$ are
paired in order with encoder seeds $(5201,5202,5203,5204,5205)$. Each pair
produces one model per arm. The held-out benchmark population is fixed across
these repetitions.

\begin{table}[h]
\centering
\caption{Executed shared-encoder and TabPFN settings for M52 and M53.
The two normalization stages have different fitting populations.}
\label{tab:hyperparameters}
\small
\begin{tabular}{p{0.34\textwidth}p{0.60\textwidth}}
\toprule
Component & Setting\\
\midrule
Student representation & Original CheMeleon, mean atom pooling, 2,048 exported features\\
Temporary supervised head & $2048\to128\to58$, ReLU, no additional head dropout\\
Supervision & Equal task-weighted normalized regression MSE or binary cross-entropy with logits, with missing-label masks and measurement counts\\
Encoder optimizer & AdamW, weight decay $10^{-5}$, gradient norm clipped at 5\\
Peak encoder/head rates & F1 uses $10^{-4}/3\cdot10^{-4}$; F3, C, S, B and D use $3\cdot10^{-4}/9\cdot10^{-4}$\\
Training duration & 20 epochs, batch size 64, reshuffle unique states each epoch\\
Rate schedule & Two warmup epochs, cosine horizon 30 epochs, minimum multiplier 0.1\\
Encoder input normalization & Initialization-derived mean/SD on eligible encoder fit states, SD floor $10^{-3}$, clip to $[-6,6]$\\
Teacher normalization & Per-feature mean/SD on the eligible fit bank, SD floor $10^{-3}$, clip to $[-6,6]$, row norm floor $10^{-6}$\\
Auxiliary objective & Off-diagonal cosine-Gram squared error, weight $\lambda=1$; ordinary arms use only the supervised objective\\
Structure assignment & Chirality-aware Morgan fingerprints, radius 2, 2,048 bits; nonself linear assignment with tie perturbation seed 4711\\
Downstream normalization & A fresh StandardScaler fitted to each task's TabPFN context, clip to $[-6,6]$, float32 output\\
Downstream model & TabPFN v3.5 checkpoint, package 9.1.0, eight members, predictor seed 2601\\
Readout inference & Balanced feature coverage, full context, query batches of 64, low-memory fitting, CUDA inference\\
\bottomrule
\end{tabular}
\end{table}

The learning-rate multiplier at epoch $e$ is
\[
 \gamma(e)=
 \begin{cases}
 e/2,&e\le2,\\
 0.1+0.45\{1+\cos[\pi(e-2)/28]\},&2<e\le20.
 \end{cases}
\]
The checkpoint at epoch 20 therefore retains the original 30-epoch decay
horizon. The short final state batch is retained. A batch with one state has
zero auxiliary loss. Student and teacher row-normalization use the same
$10^{-6}$ norm floor.

For the M52 ordinary reference, the mean normalized validation MSE or
binary cross-entropy over the five repetitions selects F1 or F3 separately
for each task. A tie selects F1. These choices and all prediction hashes are
frozen before M52 test scoring. The same-rate F3 contrast uses a fixed fitted
condition and involves no additional selection. In M53, F3, C and B reuse the
15 recorded M52 checkpoints. D adds five same-molecule fits with the same
eligible states, initialization, schedule, and minibatch order as C. M53's D
weight is 1; the earlier three-property M48 development study used 0.3 for
its aligned control.

\subsection{Encoder and readout populations}
\label{app:populations}
The M52 input inventory contains 62,119 canonical SMILES representatives.
For each repetition, the encoder eligibility rule blocks all molecular
states, connectivity parents, and scaffolds occurring in any task's
published test rows or that repetition's validation rows. If any canonical
alias of an InChIKey intersects a blocked population, the entire state is
blocked. The inventory contains 150 InChIKey groups with multiple canonical
SMILES aliases. Eligible repeated labels are aggregated by full InChIKey
with measurement counts. Each prediction row retains its own canonical
SMILES. This procedure makes no additional tautomer-equivalence assumption.

Table~\ref{tab:donor-populations} reports the resulting encoder populations
and recorded donor similarities. Both C and S have zero self assignments
and exactly one unique donor per eligible state. Teacher vectors are reused
from the checked M51 arrays. A state present in several task caches uses
the first occurrence in the fixed task order, with the choice bound by
provenance. Donor construction and normalization use the eligible fit bank.

\paragraph{Why the teacher arm is scored on transfer only.}
The teacher bank was exported over the eligible adaptation states, which is
all guidance needs: every donor target is a pair of training rows. A
benchmark readout needs features for each task's own context, validation
and query rows as well, and MiniMol was never run over those, so the
arrays that a frozen-teacher benchmark arm would need do not exist in this
study. The transfer evaluation is different: its endpoint molecules were
embedded for the released ExpansionRx cohort, so T is scored there under
the identical procedure, which is where \cref{sec:q3} reports it.
Nothing was dropped after seeing a score: the benchmark teacher arm was
never fitted, because the features it would read were never made.

\begin{table}[h]
\centering
\caption{Shared encoder fit populations and mean assigned-donor Tanimoto
similarities. Every row has zero recorded state, parent, and scaffold overlap
between encoder fit states and the globally excluded populations.}
\label{tab:donor-populations}
\small
\begin{tabular}{rrrrr}
\toprule
Paired split seed & Unique fit states & Fit measurements & C donor Tanimoto & S donor Tanimoto \\
\midrule
42 & 12,767 & 16,338 & 0.6115 & 0.1165 \\
117 & 12,597 & 16,005 & 0.6080 & 0.1166 \\
709 & 12,593 & 16,086 & 0.6114 & 0.1166 \\
1701 & 12,582 & 16,155 & 0.6079 & 0.1161 \\
9001 & 12,524 & 15,992 & 0.6083 & 0.1167 \\
\bottomrule
\end{tabular}

\end{table}

\paragraph{Saved donor-cycle audit.}
The original preparation receipts hash-bind all ten C/S donor arrays.
Reconstructing their cycle decompositions verifies that every S array is
one cycle, with lengths 12,767, 12,597, 12,593, 12,582, and 12,524 in
split-seed order. In C, the numbers of states in reciprocal pairs are
10,300, 10,172, 10,100, 10,094, and 10,062, respectively
(80.2--80.7\%). The remaining cycles have lengths three through seven.
Both arms remain nonself bijections and preserve full-bank teacher
spectra. They do not preserve permutation cycle structure relative to
each other, which is why C--S cannot isolate correspondence.

The R arm removes that confound. For each split seed we draw a uniform
relabeling $\sigma$ and set $\pi_R=\sigma\circ\pi_C\circ\sigma^{-1}$, a
uniform conjugate of that seed's C permutation, so cycle type is preserved
exactly while molecular assignment is randomized;
\cref{prop:cycle-class} characterizes its mean target. Each receipt in
\texttt{donors/SEED/} records the realized cycle decomposition, confirms
it matches C's, and reports donor-similarity diagnostics; similarity never
selects or redraws the assignment, and the randomization is written before
any encoder fit. Realized donor Tanimoto for R matches the random control
rather than C. The compact donor arrays, original
preparation receipts, and \texttt{audit\_m52\_donor\_cycles.py} permit
reproduction of the audit without the full teacher feature bank.

Each TabPFN fit uses that task's original fit context from the prepared
benchmark split. The encoder exclusion rule therefore applies to encoder
optimization, while the readout retains the published benchmark's overlap
properties. Original train/test partitions have exact-state overlaps in
three tasks and connectivity-parent overlaps in five tasks. The archived
identity audit records sums of three exact-state and 13 parent overlaps
across tasks. Across the actual five fit contexts, exact-state overlap occurs
in 12 task--seed pairs and parent overlap in 24 task--seed pairs. These
counts describe repeated benchmark populations and are shared across the
compared arms.

The historical audit also finds test states present in earlier
ESOL/FreeSolv/Lipophilicity development identities in 48 tasks, and parent
matches in 49 tasks. Their sums across tasks are 1,894 state and 2,031 parent
overlaps; these are task-specific counts and can count the same molecule
more than once. Earlier ChEMBL development and foundation-model pretraining
membership are incompletely audited. M51 scores on this suite had already
been examined before M52 was designed.

ExpansionRx has 5,326 released training rows and 2,282 test rows. Its test
states and connectivity parents have zero overlap with the M52 inventory.
The test-parent exclusion removes zero ExpansionRx training rows. All 2,282
rows enter the primary cohort, and 1,649 also have scaffolds absent from
both M52 and ExpansionRx training contexts. Endpoint contexts contain
222--5,128 observed training labels. All encoders remain fixed during
ExpansionRx prediction. This audit establishes the stated project-level
exclusions; foundation-model pretraining membership remains unknown.

\subsection{ExpansionRx aggregation and uncertainty}
\label{app:transfer-metric}
The endpoint definitions and units follow the released dataset
\citep{expansionrx2026}. LogD measures lipophilicity; its assay pH is not
specified in the checked release. KSOL denotes kinetic solubility
($\mu$M). HLM and MLM CLint measure intrinsic clearance in human and mouse
liver microsomes (mL/min/kg). Caco-2 Papp A$>$B measures apical-to-basolateral
permeability ($10^{-6}$ cm/s), and efflux is the directional permeability
ratio. MPPB, MBPB and MGMB denote mouse plasma protein, mouse brain protein,
and mouse gastrocnemius muscle binding; all three report percent unbound.

Let $o_{it}$ indicate an observed test label for row $i$ and endpoint $t$,
and let $s_t$ be the mean absolute deviation from the median of that
endpoint's observed training context. For arm $a$ and fitted repetition $r$,
\[
 E^{a}_{rt}=\frac{\sum_i o_{it}|\hat y^{a}_{rit}-y_{it}|}
 {s_t\sum_i o_{it}},\qquad
 \overline E^{a}=\frac{1}{5\cdot9}\sum_{r=1}^{5}\sum_{t=1}^{9}E^{a}_{rt}.
\]
The primary difference is $\Delta_{\mathrm{F3},C}=\overline E^{\mathrm{F3}}
-\overline E^C$, with relative reduction
$100\Delta_{\mathrm{F3},C}/\overline E^{\mathrm{F3}}$.
The mean of fitted-model errors is used, with no prediction ensembling.
This normalization uses the released numerical target values and provides
a comparison within this study. Endpoint reporting requires at least 20
observed test labels, a criterion satisfied for both reported populations.

For the paired interval, first average the normalized per-row error
difference across the five fitted models. Group these differences and
observed-label counts by exact Bemis--Murcko scaffold
\citep{bemis1996scaffolds} as computed by RDKit \citep{rdkit}. A resample
draws the original number of scaffold clusters with replacement and uses
the same cluster multiplicities for every endpoint. For each endpoint,
divide its resampled difference sum by its resampled observed-label count,
then average the nine endpoint means. Empty-scaffold strings constitute
one cluster. The 2.5th and 97.5th percentiles of 2,000 draws, with generator
seed 53001, define the reported interval. Secondary intervals are marginal and are
not adjusted for multiple comparisons. All 2,000 resamples have adequate
label support. The primary and strict populations contain 875 and 759
scaffold clusters respectively.

This resampling preserves paired predictions and cross-endpoint scaffold
membership. It conditions on the five fitted models and observed endpoint
support. The paired-seed values provide a separate description of training
variation. The strict cohort is nested within the primary cohort. Its
interval and scores are a diagnostic analysis of the same released test
population.

\subsection{Compute and verification scope}
\label{app:verification}
The runs used an NVIDIA L4. Summed recorded TabPFN fit-and-predict durations
are 75.55 hours for the 1,740 M52 fits and 47.19 hours for the 180 M53 fits.
Recorded encoder training-and-export durations sum to 5.99 hours for the
25 M52 fits and 1.10 hours for the five added M53 D fits. Preparation, graph
construction before timing, assignment, loading, other feature exports,
and integrity checks add overhead. The sums describe timed stages, rather
than elapsed experiment duration or billed accelerator use.

The M52 audit checks 25 encoder receipts, 1,740 prediction receipts, 1,740
official-score records, and the validation-only rate choices. Its test lock
matches the separately retained pre-scoring copy byte for byte. Offline
recalculation uses the saved official evaluator outputs for test metrics;
validation losses and aggregation are recomputed from available evidence.
For M53, verification rehashes all 180 prediction vectors and their lock,
checks 20 export manifests and five aligned-control curves, and scores
against the hash-pinned released CSV. An independent calculation agrees
with the endpoint and aggregate MAEs for both populations. Model weights
and complete embedding arrays are represented by their recorded hashes
in the compact reviews. Replaying their generation requires the original
GPU environments and retained large artifacts.

\FloatBarrier
\section{Complete Benchmark and Transfer Results}
\label{app:taskresults}

\paragraph{Arithmetic audit.}
Every table the paper builds from the result files is written by a script,
as is every figure, so neither can drift from the records. A few small
tables are typed by hand---\cref{tab:arms}, the protocol and coverage
summaries, and the per-comparator tables of this appendix and
\cref{app:sensitivity}---and those, like sentences, can drift. So
each numeric claim the abstract, introduction and results make is restated as
an assertion in \texttt{scripts/audit\_prose\_numbers.py}, which re-derives
it from \texttt{benchmark/method\_comparison.csv},
\texttt{benchmark/cliff\_comparison.csv} and
\texttt{transfer/M54\_transfer\_results.json} and fails if any disagrees.
That covers all 229 of them: the task-win counts, the MoleculeACE and
activity-cliff means and their relative gains, every transfer contrast,
percentage and crossed interval quoted in the text, the share of the teacher
gap each guided arm closes, the mismatch percentages of
\cref{app:mismatch}, the columns the readout offered each ensemble member in
\cref{app:coverage}, and the study's counts and descriptive statistics---fit
and encoder-fit totals, task, suite and seed counts, donor Tanimoto and
reciprocal-pair fractions, and the ExpansionRx test-row counts. Four body
numbers are not re-derivable from the delivered records, and the script names
them rather than passing over them: the encoder's parameter count, which is a
property of the CheMeleon checkpoint; the released ExpansionRx training-row
count and endpoint context sizes, which are organizer inputs; and the count
of unique new transfer fits, which the M54 run archive records. The audit also
pins every interval, count and adjudicated prediction of
\cref{app:task-variation,app:lambda}, including both of the registered
predictions \cref{app:lambda} reports as failing and the four
standard-error ratios it rests that reading on, so neither appendix can
drift from the record its pre-registered script wrote, and the counts in this paragraph itself: how
many records the replay re-derives, how many pages the clean rebuild
compared, and how many claims the audit makes. The sentence saying five
records agreed outlived the arrival of a sixth, which is why those are
pinned too. The delivered \texttt{README.md} restates the headline
numbers for a reader who never opens the PDF, so they are read back out of
it and checked against the same records; its page structure is checked the
same way by \texttt{check\_package.py}, which caught it describing a
42-page document. The script also fixes the conventions behind those
figures, which the prose does not repeat each time: a relative gain is
$(\text{reference}-\text{candidate})/\text{reference}$ with the reference
the second arm named, a task win compares five-repetition means in that
task's own metric direction, and the share of the teacher gap is
$(\mathrm{F3}-\text{arm})/(\mathrm{F3}-\mathrm{T})$ on the macro score.

\paragraph{What the supplement lets a reader check.}
The benchmark and transfer records every number above comes from are
delivered under \texttt{data/m54/}, together with the test locks written
before any score was computed. From those records alone,
\texttt{build\_m54\_tables.py}, \texttt{build\_m54\_longtable.py} and
\texttt{build\_m54\_figure.py} reproduce every delivered table and
\cref{fig:results} byte for byte, and the prose audit above runs with no
other input. The archived verification records---the exhaustive
single-cycle checks, the donor cycle-type audit, the numerical theory
checks, the crossed resampling, the task-level resampling of
\cref{app:task-variation} and the metric sensitivity---are re-derived
and compared rather than hash-matched, by
\texttt{scripts/replay\_records.py}: their contents are error magnitudes
that should all be zero, and a re-derivation on a different numerical
library lands a few last bits away, which a digest cannot distinguish from
a changed result. All six agree, the crossed draws across
$481{,}959$ values to $2.7\times10^{-13}$. A seventh script,
\texttt{clean\_rebuild\_check.py}, copies the delivered files into an empty
directory, compiles there, and compares the result with the delivered PDF
page by page on extracted text; every page agrees. What the supplement cannot
replay is the fitting itself: the encoder feature banks and teacher banks
run to tens of gigabytes, so the mismatch diagnostic of
\cref{app:mismatch} needs the original run directories.

\subsection{All 58 benchmark tasks}
\Cref{tab:m52-all} reports the native metrics and paired-repetition
variability for each condition, including the two arms added in M54:
same-molecule guidance D, re-exported from the five M53 checkpoints onto
the original task contexts, and the cycle-matched random control R. F
denotes the F1/F3 choice fixed using validation losses and inherited
unchanged from M52. A task win compares seed-averaged scores in its
official metric direction. The M52-only arms B and S are omitted from the
printed table for width; their scores are unchanged in the archived
record and in \texttt{benchmark/method\_comparison.csv}.

\begingroup
\setlength{\tabcolsep}{1.2pt}
\renewcommand{\arraystretch}{1.25}
\footnotesize
\begin{longtable}{p{0.98in}lrrrrrr}
\caption{All 58 benchmark tasks with the M54 arms. Each cell is the mean $\pm$ sample SD over five paired repetitions. F is the validation-selected F1/F3 baseline, R the cycle-matched random control, D same-molecule guidance. Bold marks the best arm in the row. The M52-only arms B and S are omitted for width and remain in the archived record. Task populations overlap, so row-wise bests are descriptive.}\label{tab:m52-all}\\
\toprule
Task & Metric & Frozen & F & F3 & R & C & D \\
\midrule
\endfirsthead
\multicolumn{8}{l}{\textit{Table~\ref{tab:m52-all} continued}}\\
\toprule
Task & Metric & Frozen & F & F3 & R & C & D \\
\midrule
\endhead
\bottomrule
\endfoot
CHEMBL1862\_\allowbreak Ki & RMSE $\downarrow$ & $0.710\,{\scriptstyle\pm}\,0.014$ & $0.693\,{\scriptstyle\pm}\,0.013$ & $0.693\,{\scriptstyle\pm}\,0.013$ & $0.703\,{\scriptstyle\pm}\,0.012$ & $0.696\,{\scriptstyle\pm}\,0.013$ & $\mathbf{0.691\,{\scriptstyle\pm}\,0.011}$ \\
CHEMBL1871\_\allowbreak Ki & RMSE $\downarrow$ & $0.640\,{\scriptstyle\pm}\,0.013$ & $0.628\,{\scriptstyle\pm}\,0.015$ & $0.630\,{\scriptstyle\pm}\,0.011$ & $0.634\,{\scriptstyle\pm}\,0.016$ & $0.628\,{\scriptstyle\pm}\,0.014$ & $\mathbf{0.624\,{\scriptstyle\pm}\,0.020}$ \\
CHEMBL2034\_\allowbreak Ki & RMSE $\downarrow$ & $0.658\,{\scriptstyle\pm}\,0.027$ & $0.646\,{\scriptstyle\pm}\,0.025$ & $0.640\,{\scriptstyle\pm}\,0.022$ & $0.648\,{\scriptstyle\pm}\,0.025$ & $\mathbf{0.634\,{\scriptstyle\pm}\,0.030}$ & $0.643\,{\scriptstyle\pm}\,0.031$ \\
CHEMBL2047\_\allowbreak EC50 & RMSE $\downarrow$ & $0.598\,{\scriptstyle\pm}\,0.009$ & $0.594\,{\scriptstyle\pm}\,0.015$ & $0.594\,{\scriptstyle\pm}\,0.015$ & $0.603\,{\scriptstyle\pm}\,0.007$ & $0.604\,{\scriptstyle\pm}\,0.009$ & $\mathbf{0.594\,{\scriptstyle\pm}\,0.015}$ \\
CHEMBL204\_\allowbreak Ki & RMSE $\downarrow$ & $0.703\,{\scriptstyle\pm}\,0.007$ & $0.699\,{\scriptstyle\pm}\,0.011$ & $0.699\,{\scriptstyle\pm}\,0.011$ & $0.703\,{\scriptstyle\pm}\,0.012$ & $0.696\,{\scriptstyle\pm}\,0.008$ & $\mathbf{0.694\,{\scriptstyle\pm}\,0.009}$ \\
CHEMBL2147\_\allowbreak Ki & RMSE $\downarrow$ & $0.552\,{\scriptstyle\pm}\,0.013$ & $0.544\,{\scriptstyle\pm}\,0.014$ & $0.544\,{\scriptstyle\pm}\,0.014$ & $0.546\,{\scriptstyle\pm}\,0.010$ & $\mathbf{0.541\,{\scriptstyle\pm}\,0.013}$ & $0.546\,{\scriptstyle\pm}\,0.016$ \\
CHEMBL214\_\allowbreak Ki & RMSE $\downarrow$ & $0.641\,{\scriptstyle\pm}\,0.011$ & $0.638\,{\scriptstyle\pm}\,0.005$ & $0.638\,{\scriptstyle\pm}\,0.005$ & $0.642\,{\scriptstyle\pm}\,0.009$ & $0.638\,{\scriptstyle\pm}\,0.013$ & $\mathbf{0.634\,{\scriptstyle\pm}\,0.011}$ \\
CHEMBL218\_\allowbreak EC50 & RMSE $\downarrow$ & $0.666\,{\scriptstyle\pm}\,0.013$ & $0.661\,{\scriptstyle\pm}\,0.012$ & $0.661\,{\scriptstyle\pm}\,0.012$ & $0.658\,{\scriptstyle\pm}\,0.017$ & $\mathbf{0.657\,{\scriptstyle\pm}\,0.016}$ & $0.658\,{\scriptstyle\pm}\,0.018$ \\
CHEMBL219\_\allowbreak Ki & RMSE $\downarrow$ & $0.671\,{\scriptstyle\pm}\,0.015$ & $0.673\,{\scriptstyle\pm}\,0.018$ & $0.672\,{\scriptstyle\pm}\,0.015$ & $0.673\,{\scriptstyle\pm}\,0.018$ & $0.669\,{\scriptstyle\pm}\,0.014$ & $\mathbf{0.666\,{\scriptstyle\pm}\,0.017}$ \\
CHEMBL228\_\allowbreak Ki & RMSE $\downarrow$ & $0.652\,{\scriptstyle\pm}\,0.011$ & $0.645\,{\scriptstyle\pm}\,0.005$ & $0.645\,{\scriptstyle\pm}\,0.005$ & $0.650\,{\scriptstyle\pm}\,0.006$ & $\mathbf{0.643\,{\scriptstyle\pm}\,0.012}$ & $0.645\,{\scriptstyle\pm}\,0.012$ \\
CHEMBL231\_\allowbreak Ki & RMSE $\downarrow$ & $0.644\,{\scriptstyle\pm}\,0.016$ & $0.640\,{\scriptstyle\pm}\,0.013$ & $0.640\,{\scriptstyle\pm}\,0.013$ & $0.640\,{\scriptstyle\pm}\,0.015$ & $0.641\,{\scriptstyle\pm}\,0.012$ & $\mathbf{0.634\,{\scriptstyle\pm}\,0.005}$ \\
CHEMBL233\_\allowbreak Ki & RMSE $\downarrow$ & $0.733\,{\scriptstyle\pm}\,0.006$ & $0.734\,{\scriptstyle\pm}\,0.010$ & $0.734\,{\scriptstyle\pm}\,0.010$ & $0.735\,{\scriptstyle\pm}\,0.008$ & $0.732\,{\scriptstyle\pm}\,0.007$ & $\mathbf{0.729\,{\scriptstyle\pm}\,0.005}$ \\
CHEMBL234\_\allowbreak Ki & RMSE $\downarrow$ & $0.619\,{\scriptstyle\pm}\,0.005$ & $0.618\,{\scriptstyle\pm}\,0.006$ & $0.617\,{\scriptstyle\pm}\,0.005$ & $0.616\,{\scriptstyle\pm}\,0.006$ & $0.615\,{\scriptstyle\pm}\,0.007$ & $\mathbf{0.614\,{\scriptstyle\pm}\,0.006}$ \\
CHEMBL235\_\allowbreak EC50 & RMSE $\downarrow$ & $0.621\,{\scriptstyle\pm}\,0.007$ & $0.620\,{\scriptstyle\pm}\,0.007$ & $0.616\,{\scriptstyle\pm}\,0.008$ & $0.617\,{\scriptstyle\pm}\,0.007$ & $0.615\,{\scriptstyle\pm}\,0.008$ & $\mathbf{0.614\,{\scriptstyle\pm}\,0.008}$ \\
CHEMBL236\_\allowbreak Ki & RMSE $\downarrow$ & $0.708\,{\scriptstyle\pm}\,0.013$ & $0.705\,{\scriptstyle\pm}\,0.013$ & $0.699\,{\scriptstyle\pm}\,0.011$ & $\mathbf{0.697\,{\scriptstyle\pm}\,0.013}$ & $0.698\,{\scriptstyle\pm}\,0.010$ & $0.698\,{\scriptstyle\pm}\,0.011$ \\
CHEMBL237\_\allowbreak EC50 & RMSE $\downarrow$ & $0.726\,{\scriptstyle\pm}\,0.016$ & $0.721\,{\scriptstyle\pm}\,0.010$ & $0.722\,{\scriptstyle\pm}\,0.018$ & $0.730\,{\scriptstyle\pm}\,0.011$ & $0.720\,{\scriptstyle\pm}\,0.008$ & $\mathbf{0.716\,{\scriptstyle\pm}\,0.016}$ \\
CHEMBL237\_\allowbreak Ki & RMSE $\downarrow$ & $0.684\,{\scriptstyle\pm}\,0.013$ & $\mathbf{0.677\,{\scriptstyle\pm}\,0.012}$ & $\mathbf{0.677\,{\scriptstyle\pm}\,0.012}$ & $0.679\,{\scriptstyle\pm}\,0.012$ & $0.683\,{\scriptstyle\pm}\,0.014$ & $0.680\,{\scriptstyle\pm}\,0.015$ \\
CHEMBL238\_\allowbreak Ki & RMSE $\downarrow$ & $0.623\,{\scriptstyle\pm}\,0.006$ & $0.619\,{\scriptstyle\pm}\,0.009$ & $0.622\,{\scriptstyle\pm}\,0.009$ & $0.621\,{\scriptstyle\pm}\,0.011$ & $0.618\,{\scriptstyle\pm}\,0.016$ & $\mathbf{0.616\,{\scriptstyle\pm}\,0.010}$ \\
CHEMBL239\_\allowbreak EC50 & RMSE $\downarrow$ & $0.667\,{\scriptstyle\pm}\,0.016$ & $0.658\,{\scriptstyle\pm}\,0.017$ & $0.658\,{\scriptstyle\pm}\,0.017$ & $0.658\,{\scriptstyle\pm}\,0.024$ & $0.655\,{\scriptstyle\pm}\,0.020$ & $\mathbf{0.655\,{\scriptstyle\pm}\,0.018}$ \\
CHEMBL244\_\allowbreak Ki & RMSE $\downarrow$ & $0.691\,{\scriptstyle\pm}\,0.015$ & $0.683\,{\scriptstyle\pm}\,0.018$ & $0.683\,{\scriptstyle\pm}\,0.018$ & $\mathbf{0.677\,{\scriptstyle\pm}\,0.017}$ & $0.681\,{\scriptstyle\pm}\,0.016$ & $0.681\,{\scriptstyle\pm}\,0.015$ \\
CHEMBL262\_\allowbreak Ki & RMSE $\downarrow$ & $0.710\,{\scriptstyle\pm}\,0.011$ & $0.690\,{\scriptstyle\pm}\,0.007$ & $0.690\,{\scriptstyle\pm}\,0.007$ & $0.688\,{\scriptstyle\pm}\,0.011$ & $0.690\,{\scriptstyle\pm}\,0.009$ & $\mathbf{0.683\,{\scriptstyle\pm}\,0.019}$ \\
CHEMBL264\_\allowbreak Ki & RMSE $\downarrow$ & $0.555\,{\scriptstyle\pm}\,0.006$ & $0.557\,{\scriptstyle\pm}\,0.007$ & $0.557\,{\scriptstyle\pm}\,0.007$ & $0.557\,{\scriptstyle\pm}\,0.008$ & $\mathbf{0.553\,{\scriptstyle\pm}\,0.008}$ & $0.556\,{\scriptstyle\pm}\,0.007$ \\
CHEMBL2835\_\allowbreak Ki & RMSE $\downarrow$ & $0.422\,{\scriptstyle\pm}\,0.005$ & $0.407\,{\scriptstyle\pm}\,0.007$ & $0.407\,{\scriptstyle\pm}\,0.007$ & $0.409\,{\scriptstyle\pm}\,0.007$ & $0.406\,{\scriptstyle\pm}\,0.007$ & $\mathbf{0.400\,{\scriptstyle\pm}\,0.003}$ \\
CHEMBL287\_\allowbreak Ki & RMSE $\downarrow$ & $0.653\,{\scriptstyle\pm}\,0.015$ & $\mathbf{0.652\,{\scriptstyle\pm}\,0.017}$ & $0.660\,{\scriptstyle\pm}\,0.018$ & $0.659\,{\scriptstyle\pm}\,0.022$ & $0.657\,{\scriptstyle\pm}\,0.015$ & $0.653\,{\scriptstyle\pm}\,0.010$ \\
CHEMBL2971\_\allowbreak Ki & RMSE $\downarrow$ & $0.625\,{\scriptstyle\pm}\,0.009$ & $0.626\,{\scriptstyle\pm}\,0.014$ & $0.626\,{\scriptstyle\pm}\,0.014$ & $0.626\,{\scriptstyle\pm}\,0.018$ & $0.627\,{\scriptstyle\pm}\,0.018$ & $\mathbf{0.621\,{\scriptstyle\pm}\,0.012}$ \\
CHEMBL3979\_\allowbreak EC50 & RMSE $\downarrow$ & $0.606\,{\scriptstyle\pm}\,0.007$ & $0.602\,{\scriptstyle\pm}\,0.005$ & $0.602\,{\scriptstyle\pm}\,0.005$ & $0.599\,{\scriptstyle\pm}\,0.005$ & $0.601\,{\scriptstyle\pm}\,0.003$ & $\mathbf{0.598\,{\scriptstyle\pm}\,0.003}$ \\
CHEMBL4005\_\allowbreak Ki & RMSE $\downarrow$ & $0.630\,{\scriptstyle\pm}\,0.013$ & $0.632\,{\scriptstyle\pm}\,0.012$ & $0.629\,{\scriptstyle\pm}\,0.008$ & $0.632\,{\scriptstyle\pm}\,0.007$ & $0.631\,{\scriptstyle\pm}\,0.015$ & $\mathbf{0.626\,{\scriptstyle\pm}\,0.013}$ \\
CHEMBL4203\_\allowbreak Ki & RMSE $\downarrow$ & $0.874\,{\scriptstyle\pm}\,0.004$ & $0.866\,{\scriptstyle\pm}\,0.008$ & $0.866\,{\scriptstyle\pm}\,0.008$ & $\mathbf{0.855\,{\scriptstyle\pm}\,0.012}$ & $0.863\,{\scriptstyle\pm}\,0.016$ & $0.867\,{\scriptstyle\pm}\,0.016$ \\
CHEMBL4616\_\allowbreak EC50 & RMSE $\downarrow$ & $0.695\,{\scriptstyle\pm}\,0.017$ & $0.691\,{\scriptstyle\pm}\,0.027$ & $0.691\,{\scriptstyle\pm}\,0.027$ & $0.697\,{\scriptstyle\pm}\,0.025$ & $\mathbf{0.688\,{\scriptstyle\pm}\,0.019}$ & $0.693\,{\scriptstyle\pm}\,0.019$ \\
CHEMBL4792\_\allowbreak Ki & RMSE $\downarrow$ & $\mathbf{0.599\,{\scriptstyle\pm}\,0.005}$ & $0.608\,{\scriptstyle\pm}\,0.003$ & $0.606\,{\scriptstyle\pm}\,0.007$ & $0.605\,{\scriptstyle\pm}\,0.009$ & $0.600\,{\scriptstyle\pm}\,0.004$ & $0.601\,{\scriptstyle\pm}\,0.007$ \\
adme-\allowbreak fang-\allowbreak hclint-\allowbreak 1 & Pearson $\uparrow$ & $0.705\,{\scriptstyle\pm}\,0.006$ & $0.714\,{\scriptstyle\pm}\,0.012$ & $0.714\,{\scriptstyle\pm}\,0.012$ & $0.712\,{\scriptstyle\pm}\,0.007$ & $0.710\,{\scriptstyle\pm}\,0.007$ & $\mathbf{0.715\,{\scriptstyle\pm}\,0.011}$ \\
adme-\allowbreak fang-\allowbreak hppb-\allowbreak 1 & Pearson $\uparrow$ & $0.733\,{\scriptstyle\pm}\,0.024$ & $0.774\,{\scriptstyle\pm}\,0.021$ & $0.774\,{\scriptstyle\pm}\,0.021$ & $\mathbf{0.778\,{\scriptstyle\pm}\,0.009}$ & $0.751\,{\scriptstyle\pm}\,0.021$ & $0.755\,{\scriptstyle\pm}\,0.024$ \\
adme-\allowbreak fang-\allowbreak perm-\allowbreak 1 & Pearson $\uparrow$ & $0.780\,{\scriptstyle\pm}\,0.007$ & $0.778\,{\scriptstyle\pm}\,0.007$ & $0.781\,{\scriptstyle\pm}\,0.007$ & $0.777\,{\scriptstyle\pm}\,0.007$ & $0.778\,{\scriptstyle\pm}\,0.008$ & $\mathbf{0.786\,{\scriptstyle\pm}\,0.009}$ \\
adme-\allowbreak fang-\allowbreak rclint-\allowbreak 1 & Pearson $\uparrow$ & $0.697\,{\scriptstyle\pm}\,0.005$ & $0.707\,{\scriptstyle\pm}\,0.007$ & $0.707\,{\scriptstyle\pm}\,0.007$ & $0.706\,{\scriptstyle\pm}\,0.005$ & $\mathbf{0.708\,{\scriptstyle\pm}\,0.003}$ & $0.708\,{\scriptstyle\pm}\,0.006$ \\
adme-\allowbreak fang-\allowbreak rppb-\allowbreak 1 & Pearson $\uparrow$ & $0.773\,{\scriptstyle\pm}\,0.050$ & $0.792\,{\scriptstyle\pm}\,0.064$ & $0.792\,{\scriptstyle\pm}\,0.064$ & $0.779\,{\scriptstyle\pm}\,0.072$ & $\mathbf{0.794\,{\scriptstyle\pm}\,0.071}$ & $0.789\,{\scriptstyle\pm}\,0.047$ \\
adme-\allowbreak fang-\allowbreak solu-\allowbreak 1 & Pearson $\uparrow$ & $0.624\,{\scriptstyle\pm}\,0.013$ & $0.633\,{\scriptstyle\pm}\,0.017$ & $0.636\,{\scriptstyle\pm}\,0.014$ & $0.641\,{\scriptstyle\pm}\,0.022$ & $0.641\,{\scriptstyle\pm}\,0.010$ & $\mathbf{0.649\,{\scriptstyle\pm}\,0.012}$ \\
pkis2-\allowbreak egfr-\allowbreak wt-\allowbreak reg-\allowbreak v2 & MSE $\downarrow$ & $450.56\,{\scriptstyle\pm}\,9.87$ & $427.19\,{\scriptstyle\pm}\,17.81$ & $427.19\,{\scriptstyle\pm}\,17.81$ & $425.66\,{\scriptstyle\pm}\,13.48$ & $\mathbf{418.04\,{\scriptstyle\pm}\,11.53}$ & $424.79\,{\scriptstyle\pm}\,19.11$ \\
pkis2-\allowbreak kit-\allowbreak wt-\allowbreak cls-\allowbreak v2 & PR-AUC $\uparrow$ & $0.649\,{\scriptstyle\pm}\,0.035$ & $0.666\,{\scriptstyle\pm}\,0.039$ & $0.666\,{\scriptstyle\pm}\,0.039$ & $\mathbf{0.679\,{\scriptstyle\pm}\,0.043}$ & $0.667\,{\scriptstyle\pm}\,0.029$ & $0.677\,{\scriptstyle\pm}\,0.046$ \\
pkis2-\allowbreak kit-\allowbreak wt-\allowbreak reg-\allowbreak v2 & MSE $\downarrow$ & $\mathbf{773.70\,{\scriptstyle\pm}\,23.07}$ & $775.89\,{\scriptstyle\pm}\,30.05$ & $775.89\,{\scriptstyle\pm}\,30.05$ & $780.57\,{\scriptstyle\pm}\,16.27$ & $776.83\,{\scriptstyle\pm}\,14.43$ & $774.75\,{\scriptstyle\pm}\,19.96$ \\
pkis2-\allowbreak ret-\allowbreak wt-\allowbreak cls-\allowbreak v2 & PR-AUC $\uparrow$ & $0.785\,{\scriptstyle\pm}\,0.034$ & $0.785\,{\scriptstyle\pm}\,0.026$ & $0.773\,{\scriptstyle\pm}\,0.027$ & $0.797\,{\scriptstyle\pm}\,0.031$ & $0.804\,{\scriptstyle\pm}\,0.041$ & $\mathbf{0.807\,{\scriptstyle\pm}\,0.031}$ \\
pkis2-\allowbreak ret-\allowbreak wt-\allowbreak reg-\allowbreak v2 & MSE $\downarrow$ & $\mathbf{666.39\,{\scriptstyle\pm}\,45.87}$ & $673.70\,{\scriptstyle\pm}\,33.49$ & $705.13\,{\scriptstyle\pm}\,40.63$ & $692.69\,{\scriptstyle\pm}\,35.02$ & $679.28\,{\scriptstyle\pm}\,28.54$ & $683.11\,{\scriptstyle\pm}\,23.28$ \\
ames & ROC-AUC $\uparrow$ & $\mathbf{0.869\,{\scriptstyle\pm}\,0.004}$ & $0.865\,{\scriptstyle\pm}\,0.005$ & $0.865\,{\scriptstyle\pm}\,0.005$ & $0.865\,{\scriptstyle\pm}\,0.005$ & $0.865\,{\scriptstyle\pm}\,0.006$ & $0.864\,{\scriptstyle\pm}\,0.005$ \\
bbb-\allowbreak martins & ROC-AUC $\uparrow$ & $0.909\,{\scriptstyle\pm}\,0.012$ & $0.905\,{\scriptstyle\pm}\,0.009$ & $0.906\,{\scriptstyle\pm}\,0.010$ & $\mathbf{0.909\,{\scriptstyle\pm}\,0.010}$ & $0.901\,{\scriptstyle\pm}\,0.010$ & $0.900\,{\scriptstyle\pm}\,0.010$ \\
bioavailability-\allowbreak ma & ROC-AUC $\uparrow$ & $0.686\,{\scriptstyle\pm}\,0.018$ & $\mathbf{0.698\,{\scriptstyle\pm}\,0.026}$ & $0.693\,{\scriptstyle\pm}\,0.021$ & $0.690\,{\scriptstyle\pm}\,0.023$ & $0.688\,{\scriptstyle\pm}\,0.021$ & $0.690\,{\scriptstyle\pm}\,0.019$ \\
caco2-\allowbreak wang & MAE $\downarrow$ & $0.299\,{\scriptstyle\pm}\,0.008$ & $0.294\,{\scriptstyle\pm}\,0.008$ & $0.294\,{\scriptstyle\pm}\,0.008$ & $0.300\,{\scriptstyle\pm}\,0.016$ & $0.289\,{\scriptstyle\pm}\,0.008$ & $\mathbf{0.286\,{\scriptstyle\pm}\,0.007}$ \\
clearance-\allowbreak hepatocyte-\allowbreak az & Spearman $\uparrow$ & $0.433\,{\scriptstyle\pm}\,0.017$ & $0.438\,{\scriptstyle\pm}\,0.008$ & $0.438\,{\scriptstyle\pm}\,0.008$ & $\mathbf{0.440\,{\scriptstyle\pm}\,0.027}$ & $0.435\,{\scriptstyle\pm}\,0.022$ & $0.437\,{\scriptstyle\pm}\,0.014$ \\
clearance-\allowbreak microsome-\allowbreak az & Spearman $\uparrow$ & $0.590\,{\scriptstyle\pm}\,0.009$ & $0.590\,{\scriptstyle\pm}\,0.008$ & $\mathbf{0.608\,{\scriptstyle\pm}\,0.009}$ & $0.596\,{\scriptstyle\pm}\,0.012$ & $0.605\,{\scriptstyle\pm}\,0.014$ & $0.602\,{\scriptstyle\pm}\,0.015$ \\
cyp2c9-\allowbreak substrate-\allowbreak carbonmangels & PR-AUC $\uparrow$ & $\mathbf{0.428\,{\scriptstyle\pm}\,0.037}$ & $0.412\,{\scriptstyle\pm}\,0.013$ & $0.412\,{\scriptstyle\pm}\,0.013$ & $0.422\,{\scriptstyle\pm}\,0.028$ & $0.411\,{\scriptstyle\pm}\,0.018$ & $0.423\,{\scriptstyle\pm}\,0.018$ \\
cyp2d6-\allowbreak substrate-\allowbreak carbonmangels & PR-AUC $\uparrow$ & $0.678\,{\scriptstyle\pm}\,0.021$ & $0.678\,{\scriptstyle\pm}\,0.016$ & $0.678\,{\scriptstyle\pm}\,0.016$ & $0.681\,{\scriptstyle\pm}\,0.017$ & $\mathbf{0.682\,{\scriptstyle\pm}\,0.026}$ & $0.681\,{\scriptstyle\pm}\,0.019$ \\
cyp3a4-\allowbreak substrate-\allowbreak carbonmangels & ROC-AUC $\uparrow$ & $0.662\,{\scriptstyle\pm}\,0.012$ & $0.667\,{\scriptstyle\pm}\,0.007$ & $0.667\,{\scriptstyle\pm}\,0.007$ & $0.660\,{\scriptstyle\pm}\,0.008$ & $\mathbf{0.670\,{\scriptstyle\pm}\,0.007}$ & $0.667\,{\scriptstyle\pm}\,0.010$ \\
dili & ROC-AUC $\uparrow$ & $0.938\,{\scriptstyle\pm}\,0.009$ & $\mathbf{0.941\,{\scriptstyle\pm}\,0.012}$ & $\mathbf{0.941\,{\scriptstyle\pm}\,0.012}$ & $0.927\,{\scriptstyle\pm}\,0.018$ & $0.939\,{\scriptstyle\pm}\,0.019$ & $0.938\,{\scriptstyle\pm}\,0.012$ \\
half-\allowbreak life-\allowbreak obach & Spearman $\uparrow$ & $0.480\,{\scriptstyle\pm}\,0.029$ & $0.452\,{\scriptstyle\pm}\,0.033$ & $0.452\,{\scriptstyle\pm}\,0.033$ & $0.447\,{\scriptstyle\pm}\,0.030$ & $0.477\,{\scriptstyle\pm}\,0.032$ & $\mathbf{0.482\,{\scriptstyle\pm}\,0.018}$ \\
herg & ROC-AUC $\uparrow$ & $0.825\,{\scriptstyle\pm}\,0.008$ & $0.825\,{\scriptstyle\pm}\,0.007$ & $0.823\,{\scriptstyle\pm}\,0.022$ & $0.831\,{\scriptstyle\pm}\,0.017$ & $\mathbf{0.832\,{\scriptstyle\pm}\,0.015}$ & $0.828\,{\scriptstyle\pm}\,0.016$ \\
ld50-\allowbreak zhu & MAE $\downarrow$ & $\mathbf{0.576\,{\scriptstyle\pm}\,0.009}$ & $0.580\,{\scriptstyle\pm}\,0.008$ & $0.580\,{\scriptstyle\pm}\,0.008$ & $0.582\,{\scriptstyle\pm}\,0.007$ & $0.577\,{\scriptstyle\pm}\,0.009$ & $0.578\,{\scriptstyle\pm}\,0.009$ \\
lipophilicity-\allowbreak astrazeneca & MAE $\downarrow$ & $0.530\,{\scriptstyle\pm}\,0.006$ & $0.509\,{\scriptstyle\pm}\,0.009$ & $0.509\,{\scriptstyle\pm}\,0.009$ & $0.514\,{\scriptstyle\pm}\,0.008$ & $\mathbf{0.505\,{\scriptstyle\pm}\,0.006}$ & $0.507\,{\scriptstyle\pm}\,0.007$ \\
pgp-\allowbreak broccatelli & ROC-AUC $\uparrow$ & $0.936\,{\scriptstyle\pm}\,0.005$ & $0.941\,{\scriptstyle\pm}\,0.005$ & $0.945\,{\scriptstyle\pm}\,0.006$ & $\mathbf{0.947\,{\scriptstyle\pm}\,0.006}$ & $0.946\,{\scriptstyle\pm}\,0.004$ & $0.944\,{\scriptstyle\pm}\,0.005$ \\
ppbr-\allowbreak az & MAE $\downarrow$ & $\mathbf{7.615\,{\scriptstyle\pm}\,0.149}$ & $7.718\,{\scriptstyle\pm}\,0.184$ & $7.718\,{\scriptstyle\pm}\,0.184$ & $7.667\,{\scriptstyle\pm}\,0.120$ & $7.659\,{\scriptstyle\pm}\,0.119$ & $7.630\,{\scriptstyle\pm}\,0.184$ \\
vdss-\allowbreak lombardo & Spearman $\uparrow$ & $0.663\,{\scriptstyle\pm}\,0.020$ & $0.658\,{\scriptstyle\pm}\,0.026$ & $0.658\,{\scriptstyle\pm}\,0.026$ & $0.666\,{\scriptstyle\pm}\,0.023$ & $\mathbf{0.671\,{\scriptstyle\pm}\,0.020}$ & $0.668\,{\scriptstyle\pm}\,0.007$ \\
\end{longtable}
\endgroup

\subsection{Activity-cliff and subgroup summaries}
\begin{table}[h]
\centering
\caption{MoleculeACE means over 30 tasks and five repetitions. Gains are
relative reductions in the displayed mean RMSE. Overall and cliff task-win
counts use the corresponding per-task mean metric.}
\label{tab:cliff-detail}
\small
\begin{tabular}{lrrrrrr}
\toprule
Comparator & Overall RMSE & C RMSE & Gain (\%) & Cliff RMSE & C cliff RMSE & Gain (\%)\\
\midrule
F3, same rate & 0.647412 & 0.646114 & 0.201 & 0.754999 & 0.751698 & 0.437\\
F, selected rate & 0.647709 & 0.646114 & 0.246 & 0.755986 & 0.751698 & 0.567\\
C0, frozen & 0.652552 & 0.646114 & 0.987 & 0.764736 & 0.751698 & 1.705\\
S, random donors & 0.647091 & 0.646114 & 0.151 & 0.755630 & 0.751698 & 0.520\\
B, Morgan guidance & 0.648675 & 0.646114 & 0.395 & 0.755725 & 0.751698 & 0.533\\
\bottomrule
\end{tabular}
\end{table}

Against F3, C improves 23/30 MoleculeACE and 18/28 Polaris/TDC tasks,
comprising 34/47 regression and 7/11 classification tasks. Against selected
F, the corresponding counts are 23/30, 19/28, 35/47, and 7/11. Cliff RMSE
improves on 24/30 tasks against F3 and 25/30 against F. The five individual
paired repetitions improve 31, 35, 37, 37, and 31 overall task metrics
against F. These summaries describe this overlapping benchmark collection.

\begin{table}[h]
\centering
\caption{The three design contrasts, split by suite and by task type. MolACE
is the 30 MoleculeACE datasets; Reg.\ and Cls.\ are the 47 regression and 11
classification tasks, a cut that crosses both suites. F is the per-task
validation-selected ordinary arm.}
\label{tab:contrast-subgroups}
\small
\begin{tabular}{@{}llrrrr@{}}
\toprule
Question & Contrast & All & MolACE & Reg. & Cls. \\
\midrule
Guidance helps & D$-$F & 45/58 & 25/30 & 38/47 & 7/11 \\
 & C$-$F & 42/58 & 23/30 & 35/47 & 7/11 \\
Correspondence matters & C$-$R & 40/58 & 21/30 & 34/47 & 6/11 \\
 & R$-$F & 26/58 & 12/30 & 19/47 & 7/11 \\
Reassignment does not & C$-$D & 24/58 & 9/30 & 17/47 & 7/11 \\
Adaptation helps & C$-$C0 & 44/58 & 25/30 & 36/47 & 8/11 \\
\bottomrule
\end{tabular}

\end{table}

\paragraph{No single suite or task type carries the result.}
\Cref{tab:contrast-subgroups} splits each contrast two ways. Every direction
reported in \cref{sec:q1,sec:q2,sec:q3} is the same inside the MoleculeACE
suite and inside the 47 regression tasks as it is overall: guidance with a
real correspondence wins 25 of 30 MoleculeACE and 38 of 47 regression tasks
for D and 21 of 30 and 34 of 47 head to head against R for C, while
structural reassignment loses both cuts, 9 of 30 and 17 of 47. The
MoleculeACE suite is 30 of the 58 tasks, so this is the cut most able to
drive the aggregate, and it does not.

The 11 classification tasks are the loose subset. Every contrast sits nearer
one half there, and it is the one cut in which both C$-$D and R$-$F exceed
one half, each at 7 of 11. With eleven tasks and threshold metrics that is
three more wins than losses, well inside the task-resampling width of
\cref{app:task-variation}, and it should not be read as reassignment or the
random control winning: the aggregate and MoleculeACE cuts put C$-$D at 24 of
58 and 9 of 30. We report it because it is the only subgroup that points the
other way.

\subsection{ExpansionRx endpoint results}
\Cref{tab:transfer-endpoints} reports each endpoint in its released units
and \cref{tab:transfer-all-contrasts} the M53 macro contrasts on both
cohorts.

\begin{table}[h]
\centering
\caption{ExpansionRx primary-cohort MAE in the released numeric units,
averaged over the five fitted repetitions. Lower is better. Test-label
counts vary by endpoint. The final column is
$100(1-\mathrm{MAE}_C/\mathrm{MAE}_{\mathrm{F3}})$.}
\label{tab:transfer-endpoints}
\small
\begin{tabular}{lrrrrrr}
\toprule
Endpoint & Test labels & F3 & C & D & B & C gain vs F3 (\%) \\
\midrule
LogD & 2270 & 0.496 & 0.502 & 0.504 & 0.493 & -1.34 \\
KSOL & 2170 & 80.852 & 80.666 & 80.704 & 81.798 & +0.23 \\
HLM CLint & 782 & 21.104 & 21.053 & 20.746 & 21.418 & +0.24 \\
MLM CLint & 1170 & 216.621 & 214.396 & 208.915 & 220.580 & +1.03 \\
Caco-2 Papp A$>$B & 1616 & 5.485 & 5.427 & 5.122 & 5.622 & +1.05 \\
Caco-2 Efflux & 1616 & 16.558 & 16.384 & 16.281 & 16.634 & +1.05 \\
MPPB & 454 & 7.750 & 7.425 & 7.442 & 7.926 & +4.19 \\
MBPB & 451 & 2.929 & 2.978 & 3.059 & 2.921 & -1.69 \\
MGMB & 209 & 6.211 & 5.955 & 6.379 & 6.047 & +4.13 \\
\bottomrule
\end{tabular}

\end{table}

\begin{figure}[h]
\centering
\includegraphics[width=0.96\textwidth]{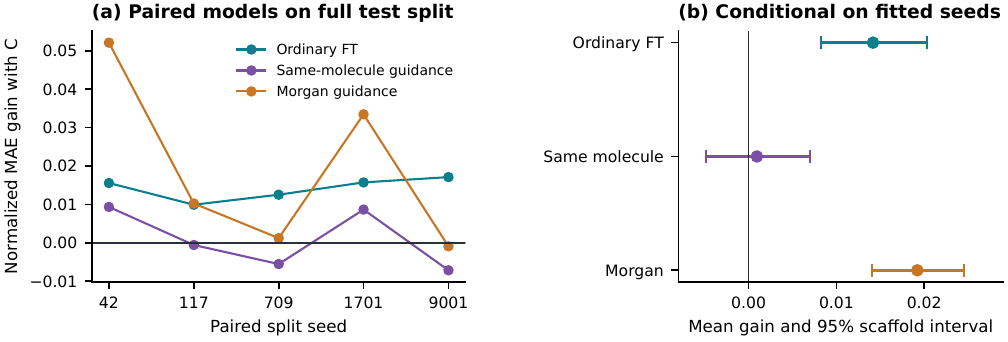}
\caption{Variation and uncertainty in the M53 primary population. Left,
paired macro nMAE gains for the five retained encoder repetitions. Right,
mean gains and 95\% paired scaffold-bootstrap intervals, conditional on
those fitted models. Positive values favor C. The C--D comparison crosses
zero under both summaries. The legend follows M53's own naming: ``Ordinary
FT'' is F3, ``Same molecule'' is D, and ``Morgan guidance'' is C, whose
donors are assigned by Morgan--Tanimoto similarity; it is not arm B, which
is absent here.}
\label{fig:transfer-uncertainty}
\end{figure}

C improves seven endpoints over F3, with changes ranging from a 1.69\%
worsening for MBPB to a 4.19\% reduction for MPPB. Efflux contributes about
50\% of C's normalized error sum because its test MAE is approximately five
times its training-context scale. MPPB and MGMB together contribute about
59\% of the net normalized gain over F3. These descriptive decompositions
explain why the raw endpoint table accompanies the prespecified macro
criterion. \Cref{fig:transfer-uncertainty} shows the same four-arm M53
population twice: the repetition-to-repetition spread on the left, and the
scaffold-only intervals it supports on the right.

\begin{table}[h]
\centering
\caption{M53 paired macro normalized-MAE differences. Positive values
favor C. The strict-scaffold cohort is nested within the primary cohort.
Intervals jointly resample scaffolds while holding fitted seeds fixed.}
\label{tab:transfer-all-contrasts}
\small
\begin{tabular}{llrrrr}
\toprule
Population & Comparator & C nMAE & Comparator nMAE & Gain & 95\% interval\\
\midrule
Primary, 2,282 rows & F3 & 1.112886 & 1.127055 & 0.014169 & [0.008281, 0.020345]\\
& D & 1.112886 & 1.113830 & 0.000944 & [$-$0.004865, 0.006992]\\
& B & 1.112886 & 1.132108 & 0.019222 & [0.014066, 0.024572]\\
\midrule
Strict, 1,649 rows & F3 & 1.304138 & 1.325484 & 0.021346 & [0.014817, 0.028250]\\
& D & 1.304138 & 1.308269 & 0.004131 & [$-$0.002765, 0.011158]\\
& B & 1.304138 & 1.329557 & 0.025419 & [0.019644, 0.031256]\\
\bottomrule
\end{tabular}
\end{table}

As an additional post-hoc control comparison computed during manuscript
revision, D improves primary macro nMAE by 1.17\% over F3. Its absolute gain
is 0.013226, with a conditional scaffold interval of [0.007511, 0.018861]
under the same resampling rule---the M54 recomputation's, as in
\cref{tab:crossed-full}; the superseded M53 run gave [0.007727,
0.018899]---and all five seedwise gains are positive.
This calculation further characterizes same-molecule guidance alongside
the prespecified C comparisons. A complete frozen-CheMeleon and direct
MiniMol readout comparison remains outside the four-arm M53 design.

\clearpage
\section{Post-Hoc Sensitivity to the Organizer's Endpoint Scale}
\label{app:sensitivity}

\paragraph{Status and scope.}
This analysis was added during manuscript revision, after the original M53
results had been inspected. It changes only the scoring of the same 180
locked prediction vectors. No encoder, readout, hyperparameter, prediction,
or population definition was changed. The originally specified raw-scale
nMAE remains the primary metric. The sensitivity uses the organizer's
endpoint transformation and relative absolute error (RAE) definition
\citep{openadmet2026scoring}, but our aggregation and uncertainty procedure
remain a within-study comparison rather than a recreation of the official
leaderboard. In particular, the organizer code summarizes endpointwise
row-bootstrap results; we report plug-in endpoint RAE averaged over fitted
repetitions and use a joint paired scaffold bootstrap.

\paragraph{Metric.}
Let $\mathcal{O}_t$ be the observed-label rows of endpoint $t$ in the analysis
population. For both predictions and targets, define
\begin{equation}
 h_t(v)=
 \begin{cases}
 v,&t=\text{LogD},\\
 \log_{10}(1+\max(v,0)),&\text{otherwise}.
 \end{cases}
\end{equation}
With $\bar z_t=|\mathcal{O}_t|^{-1}\sum_{i\in\mathcal{O}_t}h_t(y_{it})$,
the endpoint denominator and score for arm $a$, fitted repetition $s$, are
\begin{align}
 d_t^{\mathrm{test}}
 &=\frac{1}{|\mathcal{O}_t|}\sum_{i\in\mathcal{O}_t}
       |h_t(y_{it})-\bar z_t|,\\
 \mathrm{RAE}_{a,s,t}
 &=\frac{\sum_{i\in\mathcal{O}_t}|h_t(\hat y_{a,s,it})-h_t(y_{it})|}
 {|\mathcal{O}_t|d_t^{\mathrm{test}}},\qquad
 \overline{\mathrm{RAE}}_a=\frac{1}{45}\sum_{s=1}^{5}\sum_{t=1}^{9}
 \mathrm{RAE}_{a,s,t}.
\end{align}
Thus the denominator is computed from transformed \emph{test} values
about their mean, separately for the primary and strict populations. This
differs from the original training-context normalization about its median.
Missing target values are excluded endpointwise; predictions are available
for every query. The repetitions are averaged as scores, not ensembled as
predictions.

\begin{table}[h]
\centering
\caption{Post-hoc organizer-scale macro RAE of the unchanged M53 predictions.
Lower is better. The strict population is nested in the primary population.}
\label{tab:sensitivity-macro}
\small
\begin{tabular}{lrrrrr}
\toprule
Population & Rows & F3 & C & D & B\\
\midrule
Primary & 2,282 & 0.735233 & 0.729916 & \textbf{0.723493} & 0.742011\\
Strict scaffold & 1,649 & 0.829452 & 0.820262 & \textbf{0.814610} & 0.836077\\
\bottomrule
\end{tabular}
\end{table}

\paragraph{Conditional uncertainty.}
For each population, we draw its number of distinct scaffold clusters with
replacement, use the same cluster draw across all arms and endpoints, and
retain all rows of each sampled cluster with their multiplicities. There
are 875 primary and 759 strict clusters; an empty scaffold constitutes one
cluster. We use 2,000 draws and seed 53001. Each draw recomputes its observed
endpoint counts, transformed test means, and denominators
$d_t^{\mathrm{test}}$. All 2,000 draws have positive denominators and
endpoint support. Percentile intervals are conditional on the five fitted
repetitions per arm and the observed endpoint support, and are reported in
\cref{tab:sensitivity-contrasts}. These marginal secondary intervals have no
multiplicity adjustment.
They do not include model refitting or uncertainty over future training seeds.

\begin{table}[h]
\centering
\caption{Post-hoc paired organizer-scale RAE contrasts. For ``A vs B'',
the gain is $\overline{\mathrm{RAE}}_B-\overline{\mathrm{RAE}}_A$,
so positive favors A. Relative gain divides this difference by B's score.
Endpoint and seed wins compare their respective averaged scores.}
\label{tab:sensitivity-contrasts}
\small
\begin{tabular}{llrrrrr}
\toprule
Population & Contrast & Gain & Relative (\%) & 95\% interval & Endpoints & Seeds\\
\midrule
Primary & C vs F3 & 0.005317 & 0.723 & [0.001880, 0.009007] & 7/9 & 5/5\\
 & C vs D & $-$0.006422 & $-$0.888 & [$-$0.009598, $-$0.003012] & 3/9 & 2/5\\
 & C vs B & 0.012095 & 1.630 & [0.008626, 0.016055] & 7/9 & 4/5\\
 & D vs F3 & 0.011740 & 1.597 & [0.008089, 0.015751] & 6/9 & 5/5\\
\midrule
Strict & C vs F3 & 0.009190 & 1.108 & [0.004883, 0.013655] & 7/9 & 5/5\\
 & C vs D & $-$0.005652 & $-$0.694 & [$-$0.010158, $-$0.000881] & 4/9 & 2/5\\
 & C vs B & 0.015814 & 1.891 & [0.010960, 0.020636] & 7/9 & 4/5\\
 & D vs F3 & 0.014842 & 1.789 & [0.009704, 0.019837] & 5/9 & 4/5\\
\bottomrule
\end{tabular}
\end{table}

\paragraph{Interpretation.}
C retains an improvement over F3: 0.72\% on the primary cohort and 1.11\%
on the strict cohort, with positive differences in all five fitted
repetitions. However, D has lower organizer-scale RAE than C on both
populations, and both conditional C--D intervals favor D. This contrasts
with their near tie under the original raw-scale metric. The experiment
therefore supports a modest benefit of teacher guidance while providing
no consistent advantage for structural donor assignment over same-molecule
guidance. The sensitivity is evidence of dependence on the scoring scale,
not a replacement for the original primary analysis or a new confirmatory
experiment. These intervals condition on fitted repetitions. The later
crossed sensitivity in \cref{app:crossed} widens the primary C--F3 interval
and both C--D intervals to include zero. The fixed-repetition intervals
must therefore not be interpreted as accounting for all observed fitting
variation. \Cref{tab:sensitivity-macro} gives the macro scores these
contrasts are formed from and \cref{tab:sensitivity-endpoints} the
endpoint detail.

\begin{table}[h]
\centering
\caption{Primary-population organizer-scale endpoint RAE, averaged over
five repetitions. All endpoints use the transformation above; lower is
better. The relative-gain column compares C to F3 on the transformed scale.}
\label{tab:sensitivity-endpoints}
\small
\begin{tabular}{lrrrrrr}
\toprule
Endpoint & Observed & F3 & C & D & B & C/F3 gain (\%)\\
\midrule
LogD & 2,270 & 0.610698 & 0.618895 & 0.621174 & 0.607907 & -1.342\\
KSOL & 2,170 & 0.682882 & 0.681411 & 0.681071 & 0.687068 & 0.215\\
HLM CLint & 782 & 0.787699 & 0.783153 & 0.779232 & 0.800515 & 0.577\\
MLM CLint & 1,170 & 0.934675 & 0.930255 & 0.908891 & 0.947653 & 0.473\\
Caco-2 Papp A$>$B & 1,616 & 1.095616 & 1.087409 & 1.043171 & 1.113985 & 0.749\\
Caco-2 efflux & 1,616 & 0.770381 & 0.756266 & 0.746989 & 0.776855 & 1.832\\
MPPB & 454 & 0.661625 & 0.638417 & 0.637109 & 0.673527 & 3.508\\
MBPB & 451 & 0.465440 & 0.477946 & 0.480197 & 0.465871 & -2.687\\
MGMB & 209 & 0.608083 & 0.595492 & 0.613608 & 0.604722 & 2.071\\
\bottomrule
\end{tabular}
\end{table}

\paragraph{Recomputable evidence.}
An accompanying compressed evidence file contains all four arms, five
repetitions, nine endpoints, row identities, targets and missingness masks,
scaffold identifiers, strict-cohort membership, and the original public
CSV bytes. The scoring script checks the original lock/manifest hash chain
and reconstructs all 180 prediction files byte for byte before computing
either metric. It also checks exact ordered identity agreement with the
pinned test CSV. Recalculation reproduces the original raw-scale scores
and all six original paired confidence intervals to numerical precision.
An additional endpointwise implementation and explicit duplicated-row
bootstrap check agree with the vectorized sensitivity calculation.
These checks reproduce scoring from archived predictions; they do not
replay GPU training or inference.

\clearpage
\section{Post-Hoc Variation Across Fitted Repetitions and Scaffolds}
\label{app:crossed}
\subsection{Estimand and resampling design}
All analyses in this section were added after inspecting the original
results. They use the same 180 locked prediction vectors and no new model
fits. The original primary metric, cohort, and conditional scaffold
intervals remain unchanged. We ask how sensitive the average paired gain
is to the five observed fitted repetitions as well as the test scaffolds.
The repetitions combine the paired M52 data split and encoder seed;
they are not five independent medicinal chemistry campaigns.

Let $R=5$, $T=9$, $g(i)\in\{1,\ldots,K\}$ denote scaffold membership,
and $o_{it}$ indicate observed test labels. Draw independently
\[
 (w_1,\ldots,w_R)\sim\operatorname{Multinomial}(R;1/R,\ldots,1/R),
 \qquad (v_1,\ldots,v_K)\sim\operatorname{Multinomial}(K;1/K,\ldots,1/K).
\]
Use the same $w,v$ across all arms and endpoints. For transformed or raw
absolute errors $\epsilon^a_{rit}$, the resampled macro score is
\begin{equation}
 E_a^*(w,v)=\frac1{RT}\sum_{r,t}w_r
 \frac{\sum_i v_{g(i)}o_{it}\epsilon^a_{rit}}
 {s_t^*(v)\sum_i v_{g(i)}o_{it}}.
 \label{eq:crossed-bootstrap}
\end{equation}
For raw nMAE, $s_t^*(v)$ remains the fixed training-context scale.
For organizer-scale RAE, it is recomputed from the resampled transformed
test targets, using their resampled mean. Missingness is retained
endpointwise. Empty scaffolds form one cluster, as in the original audit.

The delivered four-arm replay
(\texttt{scripts/analyze\_m53\_crossed\_uncertainty.py}) computes 10,000
draws from one generator seeded 202653 and validates the estimator's
implementation. The intervals in \cref{tab:crossed-full} come from the M54
recomputation over the expanded arm set, which draws scaffolds with seed
54001 and fitted repetitions with seed 54002, also at 10,000 draws
(\texttt{data/m54/transfer/M54\_transfer\_results.json}). Setting $w_r=1$
gives a conditional scaffold calculation; setting $v_g=1$ gives
fitted-repetition-only resampling. These two restrictions help show which
variation source widens the interval. Independent factor resampling
follows the crossed-data bootstrap principle of
\citet{owen2007pigeonhole,owen2012arrays}.
The paper's theory for other statistics is not a coverage theorem for
these nonlinear ratio scores. With only five fitted repetitions, the
reported 2.5th--97.5th percentile ranges are uncertainty sensitivities,
not calibrated guarantees for new training populations or campaigns.
No multiplicity correction or new confirmatory rejection rule is used.

\subsection{Full uncertainty comparisons}

\Cref{tab:crossed-full} gives the six M54 contrasts on both cohorts and both
scoring scales; the C--B contrast is reported with conditional intervals in
\cref{app:taskresults,app:sensitivity}. M54 recomputed the resampling over
the expanded arm set with draws common to all arms and endpoints, so every
crossed interval quoted in \cref{sec:results}, in \cref{fig:results} and in
this table comes from that one bootstrap. Point estimates are identical to
the M53 report; interval endpoints differ from it in the fourth decimal as
Monte Carlo error from an independently seeded 10,000-draw run. The earlier
repetition-only column is not reproduced here.

\begin{table}[htbp]
\centering
\small
\caption{Post-hoc interval sensitivity over the full M54 arm set. A
positive gain in ``A vs B'' means lower error for A. Scaffold-only
intervals hold the five fitted encoders fixed; crossed intervals resample
those repetitions jointly with test scaffolds. All use 10,000 draws common
to every arm and endpoint. In the C--C0 and C--T rows the frozen arm has one
fit per endpoint reused across repetition slots, so only the guided arm's
repetitions vary.}
\label{tab:crossed-full}
\begin{tabular}{@{}llrcc@{}}
\toprule
Population / scale & Contrast & Gain & Scaffold only & Crossed \\
\midrule
Primary / raw nMAE & C vs R & +0.01952 & [+0.01368,\,+0.02548] & [+0.00693,\,+0.03245] \\
 & C vs C0 & +0.01515 & [+0.00544,\,+0.02516] & [+0.00292,\,+0.02788] \\
 & C vs T & -0.05844 & [-0.08618,\,-0.03139] & [-0.08760,\,-0.03056] \\
 & C vs F3 & +0.01417 & [+0.00799,\,+0.02031] & [+0.00648,\,+0.02249] \\
 & D vs F3 & +0.01323 & [+0.00751,\,+0.01886] & [+0.00374,\,+0.02291] \\
 & C vs D & +0.00094 & [-0.00494,\,+0.00671] & [-0.00846,\,+0.01054] \\
\midrule
Strict / raw nMAE & C vs R & +0.02755 & [+0.02095,\,+0.03421] & [+0.01213,\,+0.04285] \\
 & C vs C0 & +0.02289 & [+0.01168,\,+0.03427] & [+0.00815,\,+0.03761] \\
 & C vs T & -0.06182 & [-0.09554,\,-0.02850] & [-0.09700,\,-0.02734] \\
 & C vs F3 & +0.02135 & [+0.01436,\,+0.02805] & [+0.01204,\,+0.03121] \\
 & D vs F3 & +0.01722 & [+0.01029,\,+0.02399] & [+0.00552,\,+0.02870] \\
 & C vs D & +0.00413 & [-0.00286,\,+0.01096] & [-0.00658,\,+0.01512] \\
\midrule
Primary / organizer RAE & C vs R & +0.01729 & [+0.01294,\,+0.02191] & [+0.00897,\,+0.02491] \\
 & C vs C0 & +0.00420 & [-0.00137,\,+0.01022] & [-0.00364,\,+0.01208] \\
 & C vs T & -0.02472 & [-0.04125,\,-0.01005] & [-0.04195,\,-0.00911] \\
 & C vs F3 & +0.00532 & [+0.00163,\,+0.00894] & [-0.00077,\,+0.01185] \\
 & D vs F3 & +0.01174 & [+0.00788,\,+0.01562] & [+0.00335,\,+0.02008] \\
 & C vs D & -0.00642 & [-0.00973,\,-0.00298] & [-0.01488,\,+0.00089] \\
\midrule
Strict / organizer RAE & C vs R & +0.02407 & [+0.01864,\,+0.02992] & [+0.01466,\,+0.03299] \\
 & C vs C0 & +0.00784 & [+0.00093,\,+0.01531] & [-0.00268,\,+0.01759] \\
 & C vs T & -0.02467 & [-0.04629,\,-0.00489] & [-0.04727,\,-0.00363] \\
 & C vs F3 & +0.00919 & [+0.00457,\,+0.01371] & [+0.00068,\,+0.01799] \\
 & D vs F3 & +0.01484 & [+0.00963,\,+0.02002] & [+0.00414,\,+0.02504] \\
 & C vs D & -0.00565 & [-0.01013,\,-0.00075] & [-0.01706,\,+0.00453] \\
\bottomrule
\end{tabular}

\end{table}

The raw C--F3 and D--F3 intervals remain positive in both populations.
On the organizer scale, the primary C--F3 crossed interval contains zero,
despite its positive fixed-repetition interval, while the nested
strict-cohort interval stays positive by a margin no larger than the
run-to-run movement noted above. The primary D--F3 interval
remains positive. The C--D crossed intervals contain zero for both scales
and both populations, while the narrower scaffold-only C--D intervals
exclude zero on the organizer scale, favoring D. Thus the lower
transformed-scale D point estimate
does not establish that identity guidance is uniformly superior, just as
the small raw-scale C advantage does not establish structural superiority.
The C--R intervals exclude zero on every population and scale, and the
C--T intervals exclude zero in the opposite direction. The C--C0 intervals
exclude zero on the raw scale and contain it on the organizer scale.
The widening from the scaffold-only to the crossed column, largest where
both arms are refitted, is why a fixed-model bootstrap must not be read as
covering all sources of training variation.

\subsection{Dependence on endpoint inclusion}
\Cref{tab:omission} enumerates all nine leave-one-endpoint-out and all 36
leave-two-endpoint-out means. These are descriptive perturbations of the
fixed endpoint panel, not bootstrap draws from a population of independent
assays. The full nine-endpoint aggregate remains primary.

\begin{table}[htbp]
\centering
\small
\caption{Exhaustive endpoint-omission sensitivity. Counts report positive mean gains after omission. Ranges are the minimum and maximum remaining mean gain after removing two endpoints. No subset replaces the original panel.}
\label{tab:omission}
\begin{tabular}{llrrr}
\toprule
Population / scale & Contrast & Omit one: positive & Omit two: positive & Two-omission range\\
\midrule
Primary / Raw nMAE & C vs F3 & 9/9 & 36/36 & [0.00403, 0.02034]\\
 & D vs F3 & 9/9 & 35/36 & [-0.00106, 0.02427]\\
 & C vs D & 7/9 & 25/36 & [-0.01153, 0.01074]\\
\midrule
Strict / Raw nMAE & C vs F3 & 9/9 & 36/36 & [0.00821, 0.02921]\\
 & D vs F3 & 9/9 & 34/36 & [-0.00168, 0.03213]\\
 & C vs D & 8/9 & 28/36 & [-0.01326, 0.01780]\\
\midrule
Primary / Organizer RAE & C vs F3 & 9/9 & 36/36 & [0.00150, 0.00979]\\
 & D vs F3 & 9/9 & 36/36 & [0.00392, 0.01870]\\
 & C vs D & 0/9 & 1/36 & [-0.01117, 0.00111]\\
\midrule
Strict / Organizer RAE & C vs F3 & 9/9 & 36/36 & [0.00347, 0.01495]\\
 & D vs F3 & 9/9 & 36/36 & [0.00397, 0.02427]\\
 & C vs D & 1/9 & 5/36 & [-0.01285, 0.00451]\\
\bottomrule
\end{tabular}
\end{table}

C's point gain over ordinary F3 is positive after every one- or two-endpoint
omission, on both scales and both populations. Its near tie with D is
less stable. A score concentrated on a few endpoints can therefore still
have a stable aggregate direction against ordinary adaptation, while
failing to establish a stable ordering between teacher assignments.
Complete omission identities and values are provided in the JSON output;
no favorable subset was selected for the paper's primary result.

\subsection{Verification and reproducibility}
The checks below are those of the delivered four-arm replay, which
validates the estimator that the M54 recomputation then applies to the
expanded arm set.
\texttt{scripts/analyze\_m53\_crossed\_uncertainty.py} first verifies the
prediction, input, and preparation hash chain. All 16 arm/cohort/metric
macro scores must agree with the previous scoring analysis to $10^{-12}$.
For the first three draws of each metric/cohort, an independent calculation
explicitly duplicates actual test rows and fitted-repetition indices and
recomputes the score. All 48 arm-level checks agree with the efficient
grouped computation. The saved bootstrap contrasts are sufficient to
reproduce the reported percentiles and figures. These checks validate
the reanalysis implementation, not its asymptotic coverage assumptions.

\section{Resampling the Benchmark Task Collection}
\label{app:task-variation}
\subsection{Estimand and design}
The benchmark conclusions in \cref{sec:q1,sec:q2} are counts of tasks won,
and the main text says plainly that no benchmark contrast is a significance
test. A reader will still ask how much of a 45/58 against 26/58 gap survives
changing which tasks are in the collection and which five repetitions were
fitted. This section answers that from records already delivered with the
paper: no new fits, no test rows indexed, and nothing in the paper selected
with any number below. The design was registered in
\texttt{data/TASK\_VARIATION\_PLAN.json} before it ran, including the four
predictions adjudicated at the end of this section.

For arms $X,Y$ and task $t$ with five paired repetitions $s$, let
$d(t,s)=\varsigma_t\{\mathrm{score}_X(t,s)-\mathrm{score}_Y(t,s)\}$, where
$\varsigma_t=+1$ when the task metric is maximized and $-1$ when it is
minimized, so $d>0$ always means $X$ is better. The per-task mean is
$D(t)=\frac15\sum_sd(t,s)$ and the win indicator is $w(t)=\mathbf 1\{D(t)>0\}$;
the win fraction $\frac1{58}\sum_tw(t)$ is exactly the count the main text
quotes, divided by 58. Two resampling schemes, each with $B=10{,}000$ draws
seeded at 2601: \emph{tasks only} draws 58 tasks with replacement and keeps
all five repetitions; \emph{tasks $+$ repetitions} additionally draws each
sampled task's five repetitions with replacement and recomputes $D(t)$ from
them. Intervals are 2.5--97.5 percentiles.

Fourteen cross-checks tie the analysis to the shipped tables: every per-task
arm mean reproduces \texttt{method\_comparison.csv} and every per-task delta
reproduces its \texttt{*\_gain\_metric\_units} column, the largest
disagreement being $1.1\times10^{-13}$. The per-task validation-selected
ordinary arm (F1 on 20 tasks, F3 on 38) is read from that record, not chosen
here.

\begin{table}[t]
\centering
\caption{Win fractions under resampling, grouped by the question each
contrast answers. Intervals are 95\% percentile intervals on the fraction of
the 58 tasks won. F is the per-task validation-selected ordinary arm. The
\emph{Wins} column is the count \cref{tab:benchmark} and the main text
report.}
\label{tab:task-variation}
\small
\begin{tabular}{@{}llrcc@{}}
\toprule
Question & Contrast & Wins & Tasks only & Tasks $+$ reps. \\
\midrule
Guidance helps & D$-$F & 45/58 & [0.67, 0.88] & [0.59, 0.83] \\
 & C$-$F & 42/58 & [0.60, 0.84] & [0.52, 0.78] \\
Correspondence matters & C$-$R & 40/58 & [0.57, 0.81] & [0.52, 0.78] \\
 & R$-$F & 26/58 & [0.33, 0.57] & [0.33, 0.59] \\
Reassignment does not & C$-$D & 24/58 & [0.29, 0.53] & [0.28, 0.53] \\
 & D$-$C & 34/58 & [0.47, 0.71] & [0.47, 0.72] \\
Adaptation helps & C$-$C0 & 44/58 & [0.64, 0.86] & [0.64, 0.86] \\
\bottomrule
\end{tabular}

\end{table}

\subsection{What it shows}
\Cref{tab:task-variation} reports both schemes. Four of the seven contrasts
keep their side of one half under the stricter scheme: D$-$F
$[0.59,0.83]$, C$-$F and C$-$R both $[0.52,0.78]$, and C$-$C0
$[0.64,0.86]$. Three straddle one half: C$-$D $[0.28,0.53]$, its reverse
D$-$C $[0.47,0.72]$, and R$-$F $[0.33,0.59]$.

Two readings follow, and they cut in opposite directions. The direction of
Q1's benchmark answer survives resampling---C$-$R stays above one half---but
only barely, its lower bound being $0.517$, one task above the line. The
benchmark side of Q1 is therefore corroborative at this resolution, and the
strongest evidence remains the transfer crossed intervals of
\cref{app:crossed}, which exclude zero on both scales. Q2's answer is
unchanged and, if anything, better supported: C$-$D straddles one half from
below and D$-$C straddles it from above, which is what ``not better, not
equivalent'' looks like when it is measured rather than asserted.

Two properties of this statistic are worth stating because they are easy to
misread. First, a win is a threshold on a noisy mean, so resampling the
repetitions does not merely widen an interval---it pulls the win fraction
toward one half, because a task whose delta is small and positive loses about
half of its resampled copies. The interval is consequently not centered on the
observed count: D$-$F is observed at $0.776$ and has resampled median
$0.707$. Second, the statistic is lattice-valued in steps of $1/58$, so
interval widths are multiples of $0.017$ and ties between the two schemes are
expected rather than surprising.

\subsection{The four registered predictions}
\emph{(R1)} C$-$R excludes one half with a lower bound above $0.55$:
\textbf{half right}. It does exclude one half, which was the substantive
claim, but the lower bound is $0.517$, not above $0.55$; the registered
figure was too optimistic, and the margin it asked for was three tasks where
the data give one.
\emph{(R2)} C$-$D includes one half with a point estimate below it:
\textbf{confirmed} ($0.414$, $[0.28,0.53]$).
\emph{(R3)} D$-$F3 has a lower bound above one half: \textbf{confirmed}
($[0.57,0.81]$).
\emph{(R4)} The two-level interval is wider than the tasks-only interval for
every contrast: \textbf{not as stated}. Across all ten computed contrasts it
is never narrower and strictly wider in seven; the three ties are the $1/58$
lattice above, not a sign that repetition noise is absent.

\subsection{Scope}
These are percentile intervals on a descriptive summary, not a test, and the
share of resampled collections falling on one side of a half is not a
$p$-value. The 58 tasks are two fixed suites with chemical overlap, not
independent draws from a population of assays, so a task-resampled interval
says how much the reported count depends on which of \emph{these} tasks are
in it. The five repetitions combine a data split with an encoder seed and are
not five independent campaigns. Every score resampled here was locked and
inspected long before this analysis existed, which is why the design was
registered in advance and why the failed half of R1 is reported as such.
Contrast C$-$C0 was added after registration, because
\cref{sec:q3} quotes it; the record names it as an addition.

\section{Does the Ordering Survive a Different Readout?}
\label{app:readout}
\subsection{Question and design}
Every arm in this paper is scored by one TabPFN procedure, so the reported
ordering could in principle be a property of that readout rather than of the
adapted representations. This section replaces the readout and keeps
everything else. The design, the readout specification and the three
predictions below were registered in
\texttt{data/M57\_READOUT\_PLAN.json} before any of it ran.

For each of the eight encoder arms and each of the five paired repetitions,
a deterministic linear readout is fitted per task on the same context rows
TabPFN sees: \texttt{RidgeCV} over $\alpha\in\mathrm{logspace}(-2,6,17)$ with
leave-one-out generalized cross-validation for regression, and
\texttt{LogisticRegressionCV} over $C\in\mathrm{logspace}(-4,4,17)$ with
five-fold stratified cross-validation at the protocol predictor seed for
classification. The penalty is chosen on context rows only. That is 40
arm--seed cells, $2{,}320$ fits, and no GPU.

The metric is mean validation loss over the 58 tasks---context-sd-normalized
MSE for regression, binary cross-entropy for classification---because
\textbf{test rows are never indexed, standardized, predicted or scored here}.
This check cannot expose a held-out population however it turns out, and it
does not re-estimate any effect size the paper reports.

\begin{table}[t]
\centering
\caption{Mean validation loss over 58 tasks and five repetitions, lower
better. The TabPFN column is the archived receipts for the identical tasks,
seeds and context rows; the two columns are not comparable in level, only in
order. Bold marks each column's best arm.}
\label{tab:m57-readout}
\small
\begin{tabular}{@{}lrr@{}}
\toprule
Arm & TabPFN & Linear \\
\midrule
C0 \,frozen student & 0.3667 & 0.4245 \\
F1 \,ordinary, low rate & 0.3651 & 0.4158 \\
\textbf{F3 \,ordinary} & \textbf{0.3612} & 0.4146 \\
B \,Morgan targets & 0.3636 & 0.4163 \\
S \,single cycle & 0.3616 & 0.4139 \\
R \,cycle-matched & 0.3631 & 0.4163 \\
\textbf{C \,structure donor} & 0.3623 & \textbf{0.4133} \\
D \,same-molecule & 0.3622 & 0.4137 \\
\bottomrule
\end{tabular}

\end{table}

\subsection{The three registered predictions all hold}
Under the linear readout the arms order
C $<$ D $<$ S $<$ F3 $<$ F1 $<$ B $<$ R $<$ C0
(\cref{tab:m57-readout}).

\emph{(R1) C has lower validation loss than R.} It does, by $0.72\%$,
favoring C in 4 of 5 seeds and on 35 of 58 tasks. This is Q1's answer
reproduced on a readout with no in-context mechanism at all: a per-task
ridge or logistic fit sees the correspondence too. The margin, $0.0030$ in
loss, is about the size of the seed-to-seed spread of that same difference,
$0.0032$, so this is a consistency check and not an independent confirmation.

\emph{(R2) D is at least as good as C, with no clear margin for C.} C leads
by $0.08\%$, which is inside the $0.0023$ seed spread, and 33 of 58 tasks
favor D. The same ``not better, not equivalent'' shape as
\cref{sec:q2}, on a different readout.

\emph{(R3) The guided arms are at least as good as ordinary adaptation.}
C improves on F3 by $0.30\%$ (3 of 5 seeds, 34 of 58 tasks) and D by
$0.22\%$ (4 of 5 seeds, 31 of 58). This one was registered as exploratory,
because \cref{cor:weak-guidance} guarantees benefit only for small $\alpha$
and the readout has changed.

\subsection{Why the side-by-side column disagrees, and what that means}
The analysis also aggregates the archived TabPFN validation receipts over
the identical tasks, seeds and rows. Those agree with the linear readout on
the sign of only one of the four contrasts, C$-$R. Taken at face value that
would say the ordering is readout-specific, so it is worth saying exactly
what it does say.

On TabPFN \emph{validation} loss, F3 is the best arm and D loses to F3 in
5 of 5 seeds. On TabPFN \emph{test} scores---the measurements this paper
reports---D improves on the validation-selected ordinary arm on 45 of 58
tasks and attains the lowest task-averaged MoleculeACE RMSE of any arm. The
same readout, on the same encoders, therefore ranks these arms one way on
validation and the other way on test. The disagreement in the table is
mostly between validation loss and test score, not between readouts, and
the three-of-four flips cannot be read as evidence that the paper's ordering
is a TabPFN artefact. It does mean TabPFN validation loss is a poor proxy
for TabPFN test performance on these arms, which is worth knowing on its own
and which the paper's own protocol already implies: the ordinary baseline is
selected on validation and still loses on test.

\subsection{Scope}
Validation loss is not the paper's metric and these numbers are not
comparable with any reported score. A linear readout is not a recommendation
about what a practitioner should use; it is the simplest readout that could
have broken the ordering. What this establishes is narrow and worth having:
Q1's and Q2's answers are visible in the representations through a readout
that shares none of TabPFN's machinery, at margins comparable to the
seed-to-seed spread. The one arm excluded is T, which has no adapted encoder,
and the exclusion is recorded in the plan.

\section{Does the Random Control's Failure Depend on the Guidance Weight?}
\label{app:lambda}
\subsection{Question and design}
The benchmark and transfer studies run at one guidance weight,
$\lambda=1$, and \cref{cor:weak-guidance} guarantees benefit only for
sufficiently small $\alpha=2\lambda$. The cycle-matched random control R
finishing behind ordinary adaptation at $\lambda=1$ is therefore
compatible with R helping at a smaller weight, which would change what
\cref{sec:q1} may conclude. This section varies the weight and holds
everything else. The design, the cohort and the prediction below were
registered in \texttt{M55\_Lambda\_Sweep/PLAN.json} before any encoder in
the sweep was fitted.

For arms C and R, three split seeds (42, 117, 709) and
$\lambda\in\{0.1,0.3,3\}$, an encoder is adapted exactly as in M52/M54 ---
same architecture, initialization, temporary head, minibatch order,
optimizer, schedule and clipping --- with only the guidance weight and the
donor permutation varying, asserted against the stored C receipts. That is
18 new encoder fits. The weights $\lambda=0$ (ordinary adaptation F3) and
$\lambda=1$ (C from M52, R from M54) are not refitted; their archived
encoders supply those two columns.

The metric is mean validation loss over the cohort, paired within task and
seed: context-sd-normalized MSE for regression and binary cross-entropy for
classification, as \texttt{math\_m52.validation\_loss} computes it.
\textbf{No test feature is loaded, standardized, predicted or scored
anywhere in this study}; TabPFN queries validation rows only. The sweep
therefore cannot expose a held-out population and does not re-estimate any
effect size the paper reports.

\paragraph{The cohort is not blind, and two were rejected before it.}
A 42-task subset of the benchmark carries the readout, because 18 cells of
the full 58 tasks cost more than the question is worth. The subset was
chosen on already-computed $\lambda=1$ validation losses from M52 and M54,
under the criterion that it reproduce, on the sweep's own three seeds, all
three $\lambda=1$ validation orderings of the full benchmark: C below F3, R
above F3, and C below R. That calibration is a three-seed one and licenses
nothing about the remaining two.
Two cohorts failed that criterion first: a 40-second cost cap gave 30 tasks
and a 90-second cap gave 37, and both ranked ordinary adaptation ahead of
structure guidance, the opposite of the 58-task result, because cheap tasks
are small-context tasks and the guidance effect is smaller there. At 150
seconds all three orderings held. Both rejected cohorts, the criterion and
the cohort's $\lambda=1$ losses beside the full benchmark's are recorded in
the plan, which also carries an erratum, dated before any sweep result was
read, for a scope sentence left reading 30 after the cap was raised. This selection fixes the cohort's behavior at
$\lambda=1$ by construction and licenses nothing at any other weight, which
is the only place the sweep produces new information.

\paragraph{What was registered, and what the theorem actually gives.}
The plan registered two predictions, labelled here \emph{(S1)} and
\emph{(S2)} to keep them apart from the theory section's \emph{(P1)--(P3)}:
\emph{(S1)} every fixed donor target,
R included, improves on ordinary adaptation for sufficiently small
positive $\alpha$ (\cref{cor:weak-guidance}); \emph{(S2)} C outranks R at any
shared $\alpha$ (\cref{thm:risk}). The second is stronger than
\cref{thm:risk} supports, and we say so before reading the sweep. The
theorem ranks assignments at a \emph{given} $\alpha$ by
$\delta_P^\top W_\alpha\delta_P$ with
$W_\alpha=VS_\alpha MS_\alpha V^\top$, and $W_\alpha$ depends on $\alpha$
through $S_\alpha=(I+\alpha K)^{-1}$. Two fixed mismatch vectors can
therefore exchange order as the weight moves, unless they happen to be
collinear, in which case the ordering is weight-free. An $\alpha$-dependent
ranking is permitted by the risk law; it was not permitted by the
prediction as registered.

\begin{table}[ht]
\centering
\caption{Mean cohort validation loss over 42 benchmark tasks and three split
seeds, lower better. $\dagger$ marks the weight the paper executes, whose
encoders are reused rather than refitted. The last two columns count, out of
three seeds and out of 42 tasks, how often C's paired validation loss is below
R's; they are descriptive and were added after the means were read.}
\label{tab:lambda}
\small
\begin{tabular}{@{}lrrrrrr@{}}
\toprule
& \multicolumn{2}{c}{C (structure-assigned)}& \multicolumn{2}{c}{R (cycle-matched random)}& \multicolumn{2}{c}{C below R on} \\
\cmidrule(lr){2-3}\cmidrule(lr){4-5}\cmidrule(lr){6-7}
$\lambda$ & Val.\ loss & vs.\ F3 & Val.\ loss & vs.\ F3 & seeds & tasks \\
\midrule
0 (ordinary) & 0.37488 & --- & 0.37488 & --- & --- & --- \\
0.1 & 0.37590 & -0.00102 & 0.37496 & -0.00008 & 2 of 3 & 23 of 42 \\
0.3 & 0.37550 & -0.00062 & 0.37541 & -0.00053 & 1 of 3 & 20 of 42 \\
1$^{\dagger}$ & 0.37468 & +0.00020 & 0.37565 & -0.00077 & 2 of 3 & 26 of 42 \\
3 & 0.37410 & +0.00078 & 0.37722 & -0.00234 & 2 of 3 & 27 of 42 \\
\bottomrule
\end{tabular}

\end{table}

\paragraph{Result: both predictions fail, and nothing is resolved.}
\Cref{tab:lambda} gives the sweep.
R does not improve on ordinary adaptation at any weight tested, the
smallest included. Its mean cohort validation loss is above F3's at every
$\lambda$, on no seed at $\lambda\in\{0.3,1,3\}$ and on one of three at
$\lambda=0.1$. \emph{(S1)} fails. The mean paired C$-$R difference is negative at
$\lambda=0.1$ and $\lambda=0.3$ and positive at $\lambda=1$ and
$\lambda=3$, so C does not outrank R at every shared weight. \emph{(S2)}
fails as written.

The second failure is weaker than it looks, and saying so is a
qualification rather than a rescue, because it weakens the sweep and not
only the prediction. Over three seeds the paired C$-$R mean stands 0.47
standard errors from zero at $\lambda=0.1$ and 0.16 at $\lambda=0.3$: the
two weights that produce the sign change are the two this sweep resolves
least. At $\lambda=0.1$ the mean favors R while two of three seeds and
23 of 42 cohort tasks favor C, one seed's $-0.0050$ carrying the mean
against the other two. The positive means are not resolved either, at
1.50 and 1.85 standard errors. What the sweep establishes is therefore
not that the ranking flips with the weight, but that three seeds do not
settle C against R at any weight, the executed one included.

Two descriptive facts sit beside the verdict. C's cohort validation loss
is lowest at $\lambda=3$ rather than at the executed $\lambda=1$, and
those two weights are the only ones where C improves on ordinary
adaptation at all; R's is lowest at $\lambda=0.1$, still above F3's.
Neither is a registered comparison, neither is resolved by three seeds,
and neither licenses a recommendation about the weight.

\Cref{app:theory-checks} already records, from before any sweep result
was read, that $W_\alpha$ moves with $\alpha$ and that two fixed mismatch
vectors can exchange order as the weight changes unless they are
collinear. That is why \emph{(S2)} as registered asked for more than
\cref{thm:risk} gives. The sweep does not settle whether this ranking is
$\alpha$-dependent in fact; it does not have the resolution to settle it
either way, and the honest reading of \cref{sec:q1} is unchanged in its
own terms and unextended beyond them: the $\lambda=1$ ordering is a
statement at $\lambda=1$.

\paragraph{Scope.}
Five limits bound what this section can settle. It scores validation loss,
so it re-estimates no effect size the paper reports and moves no number in
\cref{sec:q1,sec:q2,sec:q3}. It runs three split seeds of five and 42 tasks
of 58, on a cohort whose $\lambda=1$ orderings were fixed by its own
selection. It samples four weights and says nothing between or beyond them;
in particular $\lambda\to0$ is approached, not reached, and
\cref{cor:weak-guidance} is a statement about a limit. It is a benchmark
study: no ExpansionRx endpoint is opened, so it cannot speak to the
transfer intervals, which are where \cref{sec:q1}'s strongest evidence
sits. And validation loss is the readout's own selection signal, not the
paper's metric, so an ordering here is evidence about the encoders, not a
prediction of test ranking---\cref{app:readout} shows the two can disagree.

\section{How Much of Each Representation One Readout Member Sees}
\label{app:coverage}
The fixed readout is an eight-member TabPFN ensemble with balanced feature
subsampling and a per-member budget of 768 columns. A representation
narrower than that budget fits inside one member; a wider one does not, and
the members divide it between them. The paper's arms sit on both sides of
that line: every adapted encoder exports 2,048 columns, and the frozen
teacher T exports 512. The executed backend recorded the realized selection
for each of the eight members at every fit, so this is measured rather than
inferred.

\begin{table}[ht]
\centering
\caption{Columns the fixed readout offered to each ensemble member, read back
from every prediction receipt of the control study. The union covers the full
width in each case; the backend aborts a fit whose eight members leave a
column unread, and none did.}
\label{tab:coverage}
\small
\begin{tabular}{@{}lcccc@{}}
\toprule
Representation & Width & Offered per member & Members reading a feature & Fits\\
\midrule
Adapted encoders & 2,048 & 768 & 2--4 of 8 & 670\\
Frozen teacher T & 512 & 512 & 8 of 8 & 45\\
\bottomrule
\end{tabular}
\end{table}

\Cref{tab:coverage} reports all 715 fits with a recorded selection, with no
exception at either width. Every one of the teacher's eight members reads its
representation whole, and every teacher feature is read eight times. Each
member of an adapted encoder's ensemble reads 768 of 2,048 columns, and each
student feature is read by two to four members.

\paragraph{What this changes, and where.}
The Q3 contrast is therefore not only 2,048 against 512 columns of
representation. The same fixed recipe also consumes the two representations
differently: it holds the teacher whole inside every member and splits the
student across members. Whatever part of the teacher's 5.5\% transfer lead
comes from that is a property of the readout's budget, not of what MiniMol
encodes, and this study cannot separate the two. An arm at the teacher's
width would; the paper does not have one, which is why \cref{sec:limits}
keeps the equal-width ablation among the things held fixed.

The same table is why Q1 and Q2 are untouched by this. C, D, R, S, B, F1, F3
and C0 all export 2,048 columns and therefore meet an identical readout, down
to the per-member budget and the appearance range; the contrasts that answer
those two questions compare arms on the same side of the line. Only T is on
the other side, and T enters only Q3.

\paragraph{Scope.}
A column offered to a member is not a column that moved a prediction: a
constant or transformed column need not. The counts say what the recipe made
available, not what it used, and they do not quantify any share of any
reported gap. \texttt{audit\_readout\_coverage.py} re-derives
\texttt{data/M54\_READOUT\_FEATURE\_COVERAGE.json} from the run directories
with \texttt{--m54}, and with no argument checks the delivered record against
the budget and the arithmetic the counts must satisfy, which is what a reader
without those directories can do. M53's receipts predate the recorder and are
not counted; its arms are all 2,048-wide.

\section{Development History}
\label{app:history}
The experiments below explain how the present matched-readout study
developed. They retain their original populations and selection rules.
The initial activity study used ChEMBL37/ChEMBL3D, with 50,432 repaired
molecular states and 300,772 conformers. Later studies introduced
original-training scaffold holdouts, a reserved auxiliary target screen,
and three physical-property datasets. Absolute errors across these
populations are distinct quantities. Repeated inspection informed later
method choices, so the history supplies development evidence. M52 and
M53 are reported separately in the main text and preceding appendices.

\subsection{Chirality, cliffs and spectral interventions}
\paragraph{Early structure controls through M18.}
The initial models combined frozen Uni-Mol2 \citep{ji2024unimol} and
zero-$\chi$ GCPNet \citep{morehead2024gcp} conformer features. On the selected single-run primary validation cohort,
Uni-Mol2 reached RMSE 0.896004, compared with 1.013749 for GCPNet and
0.938930 for their tested fusion. Explicit signed-volume features and
pairwise cliff losses then tested whether local structural sensitivity
would improve activity prediction. A pair-loss run achieved 98.88\%
training ordering, while validation ordering was 58.28\% and primary
rowwise error worsened. The 307 validation cliff pairs included only
three involving explicit R/S states, limiting stereochemical inference.

M17 fixed the Uni-Mol2 baseline and added a residual active only on
explicit-R/S molecules. Unsigned magnitude outperformed the old
rank-ordered sign. M18 replaced that sign by a chemically assigned
Cahn--Ingold--Prelog sign multiplied by permutation-invariant geometric
magnitude. On 493 explicit-R/S rows, selected validation RMSE was
0.936162 for the frozen base, 0.913666 for magnitude, 0.913392 for
conformer-level random signs, and 0.909627 for semantic CIP.
The 0.44\% improvement over magnitude was a single-seed development
finding. The residual was exactly zero on all other rows. This study
motivated explicit correspondence and feature controls, with limited
evidence about matched enantiomer activity.

\paragraph{M19--M20.}
M19 tested the upper tail of training pChEMBL values. Generalized-Pareto
shape estimates were negative at four pooled thresholds, so the data
did not support the proposed generic Pareto-tail label model.
The subsequent spectral study concerned representation covariance,
a separate object. An initial sampler deduplicated molecules within
supervision minibatches, which retained multiplicity-dependent inclusion
probabilities. The corrected protocol sampled unique training states
independently of activity rows and isolated its random-number stream.
Across five paired seeds, this intervention stabilized a mid-rank
covariance spectrum. On the later locked primary test cohort, mean RMSE
changed from 0.900334 to 0.895345, with four favorable seeds and a paired
95\% interval for candidate-minus-baseline error of
$[-0.011553,0.001575]$. Mean all-row error increased by 0.001834.
The geometric change was reproducible while predictive improvement
remained modest and cohort dependent.

\subsection{Strong graph baselines and representation correspondence}
\paragraph{M21--M23.}
Frozen CheMeleon features improved the earlier five-seed primary
validation mean to 0.819265 from the historical Uni-Mol2 mean of
0.883006, under the common data split and target/endpoint conditioning.
Model capacities differed. M22 evaluated frozen CheMeleon features on
30 MoleculeACE tasks and obtained task-mean test RMSE 0.697066 overall
and 0.800279 on cliff molecules. This exposed the importance of strong
graph baselines and separate cliff reporting.

Direct Uni-Mol2 concatenation worsened the tested CheMeleon model, so
M23 used a bounded residual and controlled its molecular correspondence.
The prospectively fixed 15-seed aligned-versus-shuffled comparison
reduced RMSE by 0.002625 on average, with 13 favorable seeds and a
paired 95\% interval $[0.001432,0.003818]$. A separate 15-seed
native-versus-affine-warped geometry comparison had mean reduction
0.000384 and interval $[-0.000091,0.000860]$. The alignment result
therefore established correspondence sensitivity within that residual
protocol, while the native-geometry mechanism remained unresolved.
The experiments used different source-model seeds, precluding a ranking
of their absolute errors as a geometry effect.

\paragraph{M24--M28.}
M24 fitted output corrections using scaffold-cross-fitted residuals
within the original training partition. Across three outer scaffold
folds and three optimizer seeds, CheMeleon alone retained the lowest
mean primary, strict and target-macro errors. M25C and M26C then
changed the predictor on frozen features. Across 46,557 supported
development measurements and 101 target--endpoint tasks, shared-MLP,
Ridge and TabPFN RMSEs were 0.951043, 0.903031 and 0.843788.
The large readout effect motivated the matched-TabPFN comparisons in
the present study. Full mean Uni-Mol2 fusion reached 0.849758 with
TabPFN, exceeding the graph-only error.

M27 prepared a $40{,}601\times6\times768$ individual-conformer tensor,
exactly reproducing the previously audited mean embeddings. M28 used
these features to test target-conditioned pooling on eight Ki tasks
and 2,507 original-training held-out measurements. Target pooling
reached RMSE 0.873437, compared with 0.873499 for uniform pooling and
0.871555 for graph-only TabPFN. The conditional interval for the
target-versus-uniform reduction included zero. The preparation and
pooling studies established a usable conformer comparison without an
additional predictive gain from the tested pooling mechanism.

\subsection{Fine-tuning and architectural adaptation under fixed readouts}
M29 and the initial M30 attempted a matched end-to-end comparator.
Graph-identity checks interrupted the initial attempt. The eventual
M30B comparison reproduced the frozen features on its selected states
and completed the same eight-task development cohort. Twelve
graph-versus-3D identifier discrepancies remained chemically unresolved,
including three selected fitting states and zero selected evaluation
states. The fixed TabPFN predictor reached RMSE 0.871555, versus
0.899151 for the tested end-to-end encoder with a neural head, winning
seven of eight tasks. The comparison changed the final predictor and
used one fine-tuning initialization.

M31 applied the same TabPFN recipe to the already fine-tuned encoder
features. RMSE was 0.875518, above the frozen-feature value of 0.871555,
with uncertainty spanning zero. M32 tested shared multitask,
feature-anchored and kernel-episode adaptation. All learned-versus-original
family intervals included zero. M33 selected checkpoints with the
intended TabPFN readout on 16 reserved auxiliary targets and extended
training to 60 epochs. Its three final encoder seeds averaged 0.871255,
with one seed improving on the original and a primary-family interval
for improvement of $[-0.009456,0.009010]$.

M34 appended pooled-vector, uniform-neighbor and learned atom/bond
attention modules. All added modules selected epoch zero on the
auxiliary screen. M35 instead inserted internal low-rank and nonlinear
adapters into message passing. Both adapters updated successfully and
had selected auxiliary improvements, but both lost to frozen CheMeleon
in all three final development seeds. Their mean TabPFN RMSEs were
0.876610 and 0.873927. Original-architecture full fine-tuning averaged
0.868423, a 0.36\% improvement over 0.871555, with its descriptive
interval including zero. These studies showed that active parameter
updates and selected auxiliary gains can fail to transfer to the final
predictor.

\subsection{Additional representations and objective screens}
M36--M38 and M41 shared the 16-target auxiliary screen, with 2,121
context measurements and 1,078 queries. This screen was drawn from
the original training partition and differs from the eight-task
development cohort above. \Cref{tab:history-screens} lists these screens
and what each returned.

\begin{table}[h]
\centering
\small
\caption{Additional development screens. The entries retain their own
predictor and population. Readiness outcomes have no accuracy score.}
\label{tab:history-screens}
\setlength{\tabcolsep}{5pt}
\begin{tabular}{@{}p{0.09\textwidth}p{0.30\textwidth}p{0.54\textwidth}@{}}
\toprule
Study & Intervention & Recorded outcome and lesson\\
\midrule
M36 & Convex mixtures of frozen depth-1, depth-3 and depth-6 features
& All five nontrivial mixtures worsened the declared TabPFN criterion.
Selection retained final-depth features.\\[3pt]
M37 & Chirality side blocks with matched augmented-width controls
& Semantic CIP/volume failed the declared gate. Its eligible-R/S RMSE
was 1.047458 versus 1.025811 for the original. A topology-CIP secondary
arm improved overall RMSE by 0.31\% while worsening R/S RMSE.\\[3pt]
M38/M38B & Ordinary, kernel and differentiable frozen-TabPFN objectives
& Initial MSE/kernel gains missed the continuation gates. All six
new-seed MSE/kernel runs worsened the original TabPFN score. The
TabPFN objective selected the original checkpoint.\\[3pt]
M39 & Uni-Mol2 teacher-eligibility check on 61 auxiliary targets
& Nested out-of-fold Ridge correction RMSE was 0.945927 versus
0.938988 for CheMeleon. The eligibility gate failed before encoder
training.\\[3pt]
M40/M41 & Monroe runtime checks and frozen-feature comparison
& Runtime readiness passed. Monroe reached pooled TabPFN RMSE
0.930363 versus 0.923680 for CheMeleon, failing the declared gate.
A small coordinate-centering probe had no activity evaluation.\\
\bottomrule
\end{tabular}
\end{table}

The M37 zero-side-block control changed TabPFN's feature allocation
despite adding no information, illustrating the need to hold input
width and feature allocation fixed. M36--M41 produced no new final
eight-task evaluation. Post-hoc blends from inspected query predictions
were exploratory and did not replace the declared outcomes.

\subsection{MiniMol and the matched learning-rate follow-up}
M42 checked MiniMol runtime and molecular identity readiness.
M43 compared frozen encoders on custom scaffold development splits
of ESOL, FreeSolv and Lipophilicity. Native MiniMol improved all three
dataset RMSEs, while the primary fusion candidate failed its gate.
M44 repeated the native-feature comparison with three new predictor
seeds. MiniMol improved all nine seed/dataset comparisons and reduced
mean normalized MSE by 10.39\%. These were repeated evaluations of the
same three development cohorts. The partial public-source audit found
some structure matches and left exact pretrained-checkpoint membership
unresolved.

M47 then compared guided and ordinary encoder adaptation on reused
inner cohorts. Across 60 training jobs and 723 predictor fits, the
tuned ordinary baseline achieved normalized MSE 0.226781. The
structure-guided and same-molecule variants at the original learning
rate gave 0.242270 and 0.246759. The guidance families therefore
failed to beat the tuned ordinary control, although structural guidance
improved over ordinary adaptation at its own original rate.

M48 tested the omitted learning-rate interaction. It fixed both
encoder/head peaks at $3\cdot10^{-4}/9\cdot10^{-4}$, retained the
30-epoch decay schedule, and evaluated epoch 20. Structure guidance
used weight 1.0 and same-molecule guidance used weight 0.3. Across
three paired encoder seeds and three properties, mean normalized MSE
was 0.213535 for structural guidance, 0.219121 for same-molecule
guidance, and 0.226781 for the reused ordinary control. The reductions
were 5.84\% and 3.38\%, respectively, with three favorable seedwise
averages for each. Both improved ESOL and FreeSolv and slightly
worsened Lipophilicity. These development results motivated the later
benchmark transfer. Their population, normalization and same-molecule
guidance weight differ from M53's fixed campaign-transfer evaluation.

\paragraph{Historical normalization and provenance.}
The M48 development nMSE divides each property's MSE by its inner-context
label variance and then averages equally over the three properties and
three seeds. The reported 5.84\% is the relative reduction of these
aggregates (ordinary 0.226780904; C 0.213534758), not a raw RMSE reduction.
These reused inner cohorts are distinct from earlier outer-development
panels. The source package retains the historical M48/M51 report digests;
this revision checks report arithmetic, not a replay of their original
prediction vectors. Primary M52/M53 evidence is audited separately above.

\end{document}